%% file: main.tex
\newif\ifregainappendix
\regainappendixtrue % Include the appendix and its in-text references in the arXiv PDF.
\ifdefined\standalonesupplement\regainappendixtrue\fi
\DeclareRobustCommand{\appendixtext}[1]{\ifregainappendix#1\fi}

\newif\ifshowdraftnotes
\showdraftnotesfalse

\ifdefined\standalonesupplement
\documentclass[conference,onecolumn]{IEEEtran}
\else
\documentclass[conference]{IEEEtran}
\fi
\usepackage{times}
\usepackage[numbers]{natbib}
\usepackage{graphicx}
\usepackage{amsmath}
\usepackage{amssymb}
\usepackage{booktabs}
\usepackage[dvipsnames]{xcolor}
\usepackage{capt-of}
\usepackage{transparent}
\usepackage{microtype}
\usepackage{array}
\usepackage{tabularx}
\usepackage{multirow}
\usepackage{makecell}
\usepackage{pifont}
\usepackage{ifthen}
\usepackage{colortbl}
\usepackage{tikz}
\usetikzlibrary{arrows.meta}
\usepackage[T1]{fontenc}
\usepackage[bookmarks=true,hidelinks]{hyperref}
\usepackage[capitalize,nameinlink]{cleveref}
\newcommand{\regaintitle}{REGAIN: Understanding Failure Handling in Robot Foundation Models}
\providecommand{\regainauthors}{%
\IEEEauthorblockN{%
Jiajun Liu$^{1,2,4,*}$, Yifan Chen$^{1,*}$, Mingkang Zhang$^{1,*}$, Yangming Xiong$^{2,*}$, Heyang Li$^1$,
Chenyu Zhang$^1$, \\Haozhe Lou$^1$, Weili Fu$^1$, Chuxi Xu$^1$, Liu Cao$^{1,4}$, Ruoqu Chen$^{1,4}$,
Sicheng He$^1$, Jinyi Bai$^2$, Caiyun Liu$^3$, \\Yiming Li$^{1,\dagger}$, Mengdi Xu$^{1,4,\dagger}$%
}%
\IEEEauthorblockA{%
$^1$ Tsinghua University \quad $^2$ Renmin University of China\quad $^3$ Peking University \quad $^4$ Shanghai Qizhi Institute \\ $^{*}$Equal contribution \quad $^{\dagger}$Equal advising.%
}%
}
\hypersetup{pdftitle={\regaintitle},pdfauthor={Jiajun Liu, Yifan Chen, Mingkang Zhang, Yangming Xiong, Heyang Li, Chenyu Zhang, Haozhe Lou, Weili Fu, Chuxi Xu, Liu Cao, Ruoqu Chen, Sicheng He, Jinyi Bai, Caiyun Liu, Yiming Li, Mengdi Xu},pdfsubject={Robot failure handling},pdfkeywords={robotics, failure detection, recovery, benchmark}}
\definecolor{draftgray}{gray}{0.55}
\definecolor{rgnavy}{HTML}{142D48}
\definecolor{rgblue}{HTML}{2C73B9}
\definecolor{rggreen}{HTML}{188A6B}
\definecolor{tablefocus}{HTML}{EAF2FA}
\definecolor{tablegroup}{HTML}{EFF3F7}
\newcommand{\benchyes}{\textcolor{rggreen}{\ding{51}}}
\newcommand{\benchno}{\textcolor{red!75!black}{\ding{55}}}
\ifdefined\standalonesupplement
\title{\regaintitle\\Supplementary Material}
\else
\title{REGAIN: Understanding Failure Handling \\in Robot Foundation Models}
\fi
\author{\regainauthors}
\ifdefined\standalonesupplement\else
\IEEEoverridecommandlockouts
\IEEEaftertitletext{%
\begin{minipage}{\textwidth}
\centering
\includegraphics[width=\textwidth]{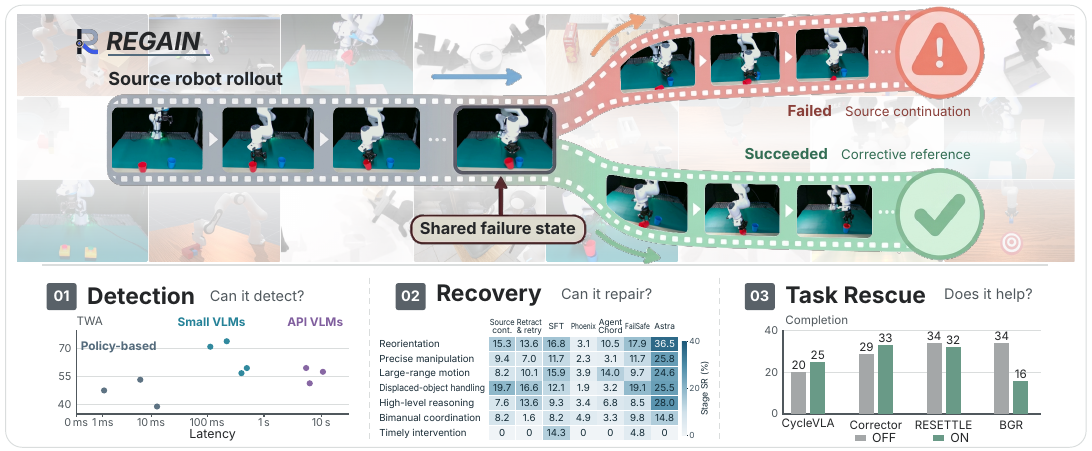}
\captionof{figure}{\textbf{REGAIN.} Each illustrated failure record links a shared history to the policy's failed continuation and a corrective reference. The three tracks evaluate detection during execution, local repair at a fixed state, and final task outcomes under online intervention.}
\label{fig:teaser}
\end{minipage}\par\medskip}
\fi
\begin{document}
\maketitle
\thispagestyle{plain}
\ifdefined\standalonesupplement\else

\input{sec/0_abstract}

\input{sec/1_introduction}

\input{sec/2_related}

\input{sec/3_benchmark}
\input{sec/4_protocol}
\input{sec/5_experiments}
\input{sec/6_conclusion}

% \section*{LLM Usage Statement}
% We used OpenAI Codex for literature search, manuscript polishing, and code implementation, and generative models for selected figure elements. %The authors verified all AI-assisted content and take full responsibility for the accuracy and integrity of this work.

\bibliographystyle{plainnat}
\bibliography{main}
\fi

\ifregainappendix
\appendices
\setcounter{topnumber}{4}
\setcounter{bottomnumber}{4}
\setcounter{totalnumber}{6}
\setcounter{dbltopnumber}{4}
\renewcommand{\topfraction}{0.92}
\renewcommand{\bottomfraction}{0.85}
\renewcommand{\dbltopfraction}{0.92}
\renewcommand{\textfraction}{0.07}
\renewcommand{\floatpagefraction}{0.75}
\renewcommand{\dblfloatpagefraction}{0.75}
\makeatletter
\setlength{\@fptop}{0pt}
\setlength{\@fpsep}{10pt}
\setlength{\@dblfptop}{0pt}
\setlength{\@dblfpsep}{10pt}
\makeatother
\counterwithin{table}{section}
\counterwithin{figure}{section}
\renewcommand{\thetable}{\thesection.\arabic{table}}
\renewcommand{\thefigure}{\thesection.\arabic{figure}}
\renewcommand{\theHtable}{App.\thesection.\arabic{table}}
\renewcommand{\theHfigure}{App.\thesection.\arabic{figure}}
\ifdefined\standalonesupplement\else
\clearpage
\twocolumn[{%
\begin{center}
  {\LARGE\bfseries Appendix\par}
  \vspace{0.35em}
  {\normalsize\itshape \regaintitle\par}
\end{center}
\vspace{0.4em}
\noindent\makebox[\textwidth][s]{\textbf{\ref{app:data}} Dataset\hfill
\textbf{\ref{app:detection-analysis}} Detection\hfill
\textbf{\ref{app:methods}} Recovery\hfill
\textbf{\ref{app:results}} Joint analysis\hfill
\textbf{\ref{app:real-robot}} Hardware\hfill
\textbf{\ref{app:platforms}} Tasks and policies}
\vspace{0.8em}
}]
\fi
\input{appendix}

\fi
\ifdefined\standalonesupplement
\clearpage
\bibliographystyle{plainnat}
\bibliography{main}
\fi
\end{document}

%% file: sec/0_abstract.tex
\begin{abstract}
Failure detection and correction are essential for reliable robot foundation models, yet how these capabilities jointly affect task completion remains insufficiently understood. Existing benchmarks evaluate recovery in isolation, rarely assess detection during execution, and often rely on injected rather than policy-induced failures. We introduce REGAIN, a unified framework built on 12,368 Y-shaped failure--recovery records from nine source policies across 38 manipulation tasks in four simulators. Each record pairs a failed continuation with a corrective trajectory from the same state. The annotations span 11 failure types and seven recovery capabilities. REGAIN evaluates the full failure-handling loop through streaming failure detection, state-conditioned stage recovery, and online task rescue. High episode-level accuracy does not ensure timely alarms, and recovery degrades under real-time constraints. GPT-6 Astra, the strongest recovery agent, repairs only 33.1\% of 750 failures. After handoff, the source policy completes only 37.8\% of the 193 tasks that still require action. In paired online trials, switching to a dedicated recovery policy can reduce overall task success by disrupting otherwise successful runs. Experiments on single- and dual-arm Franka robots show close agreement with simulation in monitor rankings and Astra's recovery capability profile, supporting replayable simulation as a sound proxy for studying failure handling. Project page: \href{https://regain-robotics.github.io/}{\textcolor{rgblue}{\texttt{https://regain-robotics.github.io/}}}.
\end{abstract}

%% file: sec/1_introduction.tex
\section{Introduction}
\label{sec:intro}
Robot foundation models (RFMs) have demonstrated increasingly general manipulation capabilities~\cite{pi05}. However, reliable deployment requires robots to monitor the outcomes of their actions, detect execution failures, and recover from the resulting states to resume task execution. A missed grasp, an unintended contact, or a dropped object can change the physical state of the environment, requiring the robot to adapt its subsequent behavior to complete the original task. Understanding how robots handle such execution failures is therefore essential to improving their reliability and autonomy.

\begin{table*}[t]
\begin{minipage}[t]{\columnwidth}
\vspace{0pt}
\centering
\caption{\textbf{Comparison of failure-handling benchmarks.}}
\label{tab:benchmark-capabilities}
\scriptsize
\setlength{\tabcolsep}{0.65pt}
\renewcommand{\arraystretch}{1.0}
\newcolumntype{Y}{>{\centering\arraybackslash}X}
\begin{tabular*}{\columnwidth}{@{\extracolsep{\fill}}l*{11}{c}@{}}
\toprule
 & \multicolumn{3}{c}{Coverage} & \multicolumn{3}{c}{Data} & \multicolumn{5}{c}{Evaluation} \\
\cmidrule(lr){2-4}\cmidrule(lr){5-7}\cmidrule(l){8-12}
Benchmark & {\tiny\shortstack{\# Sim.}} & {\tiny\shortstack{Arm}} & {\tiny\shortstack{Multi\\RFMs}} & {\tiny\shortstack{Policy\\fail.}} & {\tiny\shortstack{Onset\\labels}} & {\tiny\shortstack{Recov.\\trajs.}} & {\tiny\shortstack{Stream.\\det.}} & {\tiny\shortstack{Stage\\recov.}} & {\tiny\shortstack{Task\\compl.}} & {\tiny\shortstack{Online\\interv.}} & {\tiny\shortstack{Real\\robot}} \\
\midrule
FSR-Bench~\cite{care} & 1 & B & \benchno & \benchno & \benchno & \textemdash & \benchno & \benchyes & \benchno & \benchno & \benchno \\
FRBench~\cite{frbench} & 1 & B & \benchno & \benchno$^{\S}$ & \benchno & 6,392 & \benchno & \benchno & \benchyes & \benchno & \benchyes \\
RecoverBench~\cite{recoverbench} & 1 & S & \benchno & \benchno & \benchno & 10,598 & \benchno & \benchno & \benchyes & \benchno & \benchno \\
FailPoint-X~\cite{failpointx} & 1 & S & \benchno & \benchyes & \benchyes & 2,400 & \benchno & \benchno & \benchyes & \benchno & \benchno \\
RoboRecover~\cite{roborecover} & 2 & S+B & \benchyes & \benchyes & \benchno & \textemdash & \benchno & \benchno & \benchyes & \benchno & \benchno \\
LIBERO-RECOVER~\cite{liberorecover} & 1 & S & \benchyes & \benchyes & \benchyes & 3,184 & \benchno & \benchno & \benchyes & \benchno & \benchno \\
\midrule
\rowcolor{tablefocus}
\textbf{REGAIN (Ours)} & \textbf{4} & \textbf{S+B} & \benchyes & \benchyes & \benchyes & \textbf{12,368} & \benchyes & \benchyes & \benchyes & \benchyes & \benchyes \\
\bottomrule
\end{tabular*}
\par\smallskip
{\raggedright\tiny
S/B: single-arm/bimanual; \textemdash: no verified public count.
Multi RFMs: multiple source RFMs; Policy fail.: policy-rollout failures; Onset: first task-relevant deviation; trajs.: trajectories; det.: detection; interv.: intervention.  $\S$~Evaluation uses injected failures.\par}
\end{minipage}\hfill
\begin{minipage}[t]{\columnwidth}
\vspace{0pt}
\centering
\includegraphics[width=\linewidth]{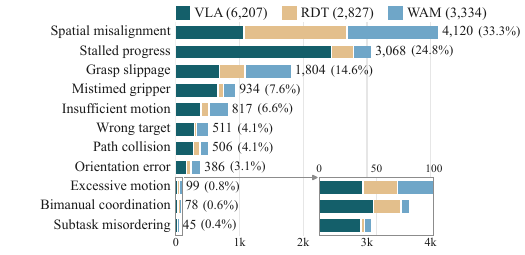}
\captionof{figure}{\textbf{Failure-type distribution} over all 12,368 REGAIN failure--recovery records. Bars show record counts, stacked by source-policy family. The inset enlarges the three rarest types on a 0--100 scale.}
\label{fig:dataset-composition}
\end{minipage}
\end{table*}

We examine failure handling through two composable capabilities. \textbf{Streaming failure detection} identifies execution errors as they emerge, while \textbf{local failure recovery} restores the physical conditions needed to continue the task. When an alarm triggers intervention, its timing shapes the state from which recovery begins. The recovery policy, in turn, determines the state from which the source policy must resume. Ultimately, the value of both capabilities depends on whether the robot completes its original task.

% Existing benchmarks measure recovery from policy failures, and online systems compare execution with and without intervention~\cite{liberorecover,roborecover,care,spotter}. REGAIN connects these settings through Y-shaped records. Each record links a reviewed
% failure onset and a replayable takeover state to the source policy’s original continuation and a corrective reference. 
Evaluating recovery from a given failure state~\cite{liberorecover,roborecover} leaves open whether the robot can detect the error in time and whether it would have completed the task without intervention. A systematic investigation requires observing failures as they occur, comparing corrective behaviors from matched failure states, and measuring the consequences of intervention over full executions. Policy-induced failures are difficult to reproduce on physical robots. Simulation lets us replay the same execution up to the point of failure and compare alternative responses. Real-robot experiments then test whether the resulting insights carry over to physical execution.

To this end, we introduce \textbf{REGAIN}, a unified experimental framework for studying failure handling in robot foundation models. Each Y-shaped record links a human-reviewed failure onset and a replayable failure state to both the original continuation and a corrective reference (Fig.~\ref{fig:teaser}). Building on these records, REGAIN evaluates streaming failure detection, state-conditioned stage recovery, and online task rescue. We conduct experiments across four simulators and eight physical manipulation tasks on single- and dual-arm Franka robots.

Our experiments show that the source policy can outperform a dedicated recovery policy yet struggle to resume after a successful repair. At the same 40 RoboTwin alarms, the source policy completes twice as many tasks as Recovery-SFT (22 vs.\ 11). In a separate study, the source policy fails to finish 120 of the 193 tasks that still require action after a successful Astra repair.

We make three contributions.
(i) We introduce REGAIN, a unified framework that evaluates streaming failure detection and local failure recovery individually and measures their joint contribution to task completion in paired online trials.
(ii) We release 12,368 Y-shaped failure--recovery records spanning nine source policies and 38 tasks, with human-reviewed failure onsets, replayable failure states, and corrective references.
(iii) We show how intervention and handoff affect task completion. Physical experiments confirm the monitor rankings and recovery patterns observed in simulation.

%% file: sec/2_related.tex
\section{Related Work}
\label{sec:related}
\noindent\textbf{Failure recovery benchmarks.}
FRBench~\cite{frbench} and RecoverBench~\cite{recoverbench} introduce controlled errors, whereas FailPoint-X~\cite{failpointx} and LIBERO-RECOVER~\cite{liberorecover} collect failures from policy rollouts. FSR-Bench~\cite{care} defines a recovery goal for each scenario, while RoboRecover~\cite{roborecover} evaluates task completion from replayed states. VLA-FixBench~\cite{vlafixbench} annotates manipulation faults and repair strategies, and RoboIntervene~\cite{zhang2026robointervene} pairs intervention points with tool-based corrections. REGAIN compares recovery across visual variants of the same failure and measures how often local repairs lead to task completion (Table~\ref{tab:benchmark-capabilities}).

\noindent\textbf{Failure detection and monitoring.}
Action consistency and policy features signal deviations during execution~\cite{stac,fiper,safe,hideandseek,actprobe,failurespot}, while visual monitors assess progress or describe errors~\cite{aha,robofac,failsafe,robodopamine,robometer}. VLA-FAIL~\cite{seligmann2026vla} evaluates detection time alongside precision and recall. REGAIN scores the first alarm by its proximity to the human-annotated failure onset and penalizes false alarms on successful runs.

\noindent\textbf{Recovery policies and online systems.}
Recovery draws on source-policy and failure-conditioned retries~\cite{bgr,roboretry}, learned corrective policies~\cite{care,failsafe,vlacorrector,cyclevla,recovla,resettle}, or motion refinement and task graphs~\cite{phoenix,agentchord}. Spotter~\cite{spotter} compares paired runs under a shared budget, and RESCUE~\cite{ahmedt2026rescue} compares responses to alarms from restored checkpoints. Agent on Guard~\cite{cui2026agent} learns when to intervene and return control. We trace task completion through both decisions across systems.

%% file: sec/3_benchmark.tex
\section{Benchmark Construction}
\label{sec:benchmark}
\subsection{Problem Setup and Y-Shaped Records}
\label{sec:problem}
A source policy $\pi_{\mathrm{src}}$ executes instruction $\ell$ from $s_0$ toward a task goal set $G_{\mathrm{task}} \subset \mathcal{S}$. In a failed rollout, $t^*$ marks the first observable task-relevant error. The recorded continuation from $s_{t^*}$ ends outside $G_{\mathrm{task}}$, but the same policy may still recover if queried again from that state.

For a causal monitor $D(o_{\le t}) \in \{0,1\}$, we timestamp the first alarm at $\hat{t} = \min\{t : D(o_{\le t}) = 1\}$, the time of its last input observation. The robot may continue moving during inference, so intervention can begin from a later state. A recovery policy $\pi_{\mathrm{rec}}$ aims to reach a local stage goal $g_{\mathrm{stage}} \subset \mathcal{S}$ and either complete the task or return control to $\pi_{\mathrm{src}}$.

\begin{figure*}[t]
\centering
\includegraphics[width=\linewidth]{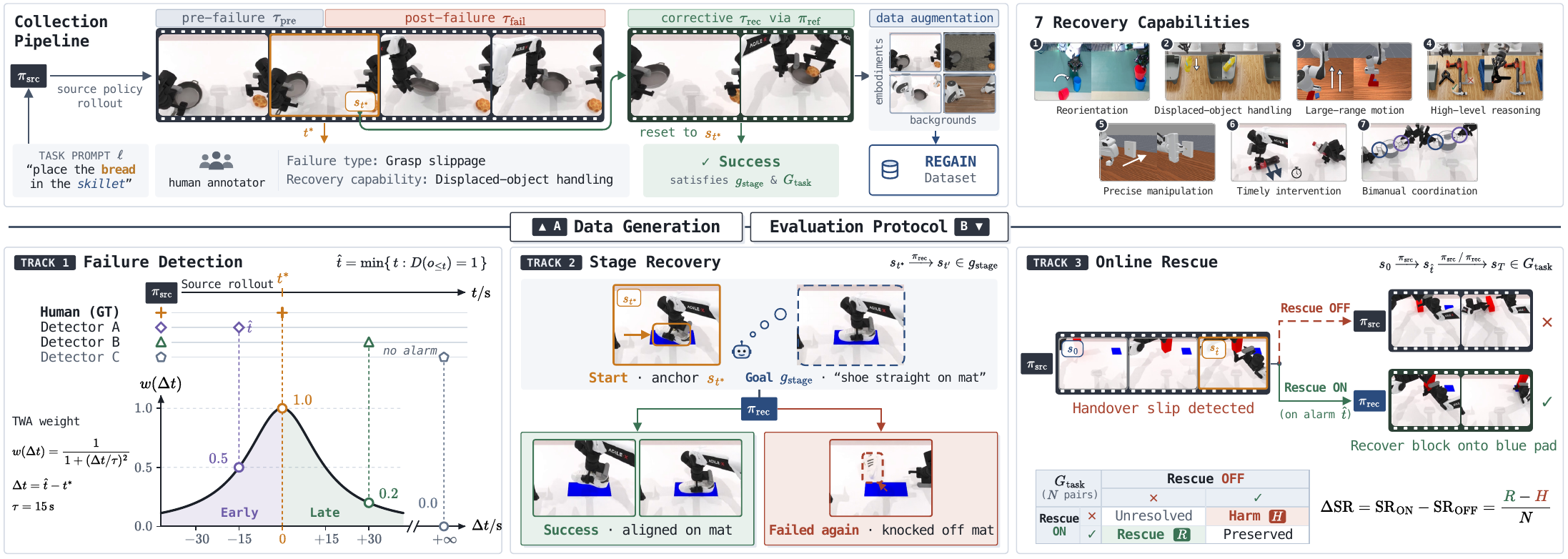}
\caption{\textbf{Overview of REGAIN.} \textbf{(A) Data generation.} Annotators label each policy failure with its onset, failure type, and required recovery capabilities. Replaying the failure state yields a Y-shaped record that pairs the failed continuation with a verified correction; records are then augmented with new embodiments and backgrounds. \textbf{(B) Evaluation protocol.} Three tracks evaluate streaming failure detection, stage recovery from the shared failure state, and online task rescue, respectively.}
\label{fig:regain-overview}
\end{figure*}

We represent each \textbf{Y-shaped failure record} as a counterfactual tuple $(\ell, s_{t^*}, \tau_{\mathrm{pre}}, \tau_{\mathrm{fail}}, \tau_{\mathrm{rec}})$ (\cref{fig:regain-overview}A).
\begin{equation}
\resizebox{0.88\linewidth}{!}{$\displaystyle
\underbrace{s_0 \xrightarrow{\pi_{\mathrm{src}}} s_{t^*}}_{\tau_{\mathrm{pre}}}
\begin{cases}
\overbrace{\xrightarrow{\pi_{\mathrm{src}}} \cdots \to s_T^{\mathrm{fail}}}^{\tau_{\mathrm{fail}}} \notin G_{\mathrm{task}}, \\[6pt]
\underbrace{\xrightarrow{\pi_{\mathrm{ref}}} \cdots \to (s_{t'} \in g_{\mathrm{stage}}) \to \cdots \to s_T^{\mathrm{rec}}}_{\tau_{\mathrm{rec}}} \in G_{\mathrm{task}}.
\end{cases}
$}
\label{eq:y-record}
\end{equation}
Both branches share the prefix $\tau_{\mathrm{pre}}$ up to $s_{t^*}$. In cup stacking, for example, the reference must both regrasp the displaced cup and complete the stack.

\subsection{Simulation Platforms and Source Policies}
We collect closed-loop rollouts across four simulators---ManiSkill~\cite{maniskill3}, RoboTwin~\cite{robotwin2}, RoboLab~\cite{robolab}, and RoboDojo~\cite{chen2026robodojo}---spanning VLA~\cite{pi0,fast,pi05,xvla}, RDT~\cite{rdt,hrdt}, and WAM~\cite{fastwam,lingbotva,cosmos3edge,openwam} source policies $\pi_{\mathrm{src}}$ and single-arm and bimanual embodiments to capture natural policy failures rather than injected perturbations. Each rollout archives instruction $\ell$, source checkpoint, scene seed, observations, and actions.\appendixtext{ Appendix~\ref{app:platforms} lists tasks and checkpoints per platform.}

\subsection{Failure Annotation and Paired Continuations}
Human annotators review all available views and robot states to identify $t^*$, the affected stage, and its local goal $g_{\mathrm{stage}}$. They assign one failure type and all applicable recovery capabilities.

We retain the source policy's failed continuation $\tau_{\mathrm{fail}}$ and replay the shared prefix to generate $\tau_{\mathrm{rec}}$ from $s_{t^*}$. The reference policy $\pi_{\mathrm{ref}}$ can be a controller, a task-specific RL policy, or a human teleoperator. We independently verify that each reference restores the local stage and completes the original task (\cref{eq:y-record}). Evaluated policies have no access to the reference controller's privileged inputs.

\subsection{Dataset Composition and Splits}
REGAIN covers 38 tasks across ManiSkill (9), RoboTwin (19), RoboLab (5), and RoboDojo (5). On the first three platforms, we generate 6,000 background variants, 1,000 embodiment variants, and 2,000 variants with both changes. Together with the 3,368 original trajectories, these variants yield 12,368 records spanning 11 failure types and seven recovery capabilities (Fig.~\ref{fig:dataset-composition}).

Each source trajectory, its continuations, and its variants form a family assigned to one split. The 750 Track~2 test cases comprise 500 original failures and 250 of their background variants. We exclude all 500 test families from recovery training and checkpoint selection.

%% file: sec/4_protocol.tex
\section{Evaluation Protocol}
\label{sec:protocol}
% The three tracks evaluate streaming failure detection, state-conditioned stage recovery, and online task rescue, respectively (\cref{fig:regain-overview}B).

\subsection{Track 1: Streaming Failure Detection}
Track~1 isolates the monitor $D(o_{\le t})$ from recovery control. As a trajectory unfolds from $s_0$, $D(o_{\le t})$ sees only observations $o_{\le t}$ and permitted policy signals up to query time $t$. Under a shared per-query image budget for vision-language monitors, prefix queries subsample the elapsed history, while window queries restrict $o_{\le t}$ to recent frames. We record the first-alarm timestamp $\hat{t}$ and query latency separately.

Our primary metric, time-weighted accuracy (TWA), rewards first alarms close to the reviewed onset $t_i^*$~\cite{fiper,hideandseek}. Let $\mathcal{P}$ and $\mathcal{N}$ denote failed and successful sequences, $\mathcal{TP}$ the failed sequences with an alarm, and $\mathcal{TN}$ the successful sequences with none. With first-alarm offset $\Delta t_i = \hat{t}_i - t_i^*$ and $\tau = 15$\,s,
\begin{equation}
\mathrm{TWA}=\lambda\frac{|\mathcal{TN}|}{|\mathcal N|} + \frac{1-\lambda}{|\mathcal P|}\sum_{i\in\mathcal{TP}}\frac{1}{1+(\Delta t_i/\tau)^2}.
\label{eq:detection-score}
\end{equation}
We set $\lambda=0.25$. A miss earns zero credit. An alarm 15\,s before or after onset earns half the credit of one at onset. Varying $\lambda$ from 0.2 to $1/3$ or $\tau$ from 10 to 20\,s, one at a time, preserves the same four leading monitors across all five settings (Kendall's $\tau_b\geq0.83$ relative to the main ranking\appendixtext{, Table~\ref{tab:twa-sensitivity}}). We also report balanced episode accuracy (bACC) and query latency.

\subsection{Track 2: State-Conditioned Stage Recovery}
To isolate recovery from detection timing, we start all methods at the same replayed state $s_{t^*}$ with the same control budget and their respective observation and action interfaces. An independent evaluator credits a repair when the case-specific goal $g_{\mathrm{stage}}$ holds continuously for 0.2\,s of simulation time. Stage success rate (Stage SR) is the fraction of the 750 cases repaired. We measure task completion after handoff separately.

We compare seven recovery conditions. Source continuation (Source cont.) queries $\pi_{\mathrm{src}}$ at $s_{t^*}$, while Retract-and-Retry first returns to a neutral pose. Recovery-SFT learns from corrective branches, and FailSafe~\cite{failsafe} starts at the reviewed onset. Phoenix~\cite{phoenix} predicts and corrects motions before acting. AgentChord~\cite{agentchord} executes generated motion programs in a graph-based loop from RGB-D observations. GPT-6 Astra~\cite{gpt6astra} uses calibrated camera views and motion tools\appendixtext{ (Appendix~\ref{app:methods})}.

\subsection{Track 3: Online Task Rescue}
Track~3 pairs each system with its own baseline (OFF) using the same initial state $s_0$ and policy seed. With intervention enabled (ON), recovery and retries count against the original task budget. If an alarm triggers intervention at $t_{\mathrm{act}}\geq\hat{t}$, the system can adjust the source policy's actions or transfer control at $s_{t_{\mathrm{act}}}$ to $\pi_{\mathrm{rec}}$, which can finish the task or return control to $\pi_{\mathrm{src}}$.

We evaluate seven published systems, including BGR~\cite{bgr}, VLA-Corrector~\cite{vlacorrector}, CARE~\cite{care}, CycleVLA~\cite{cyclevla}, ReCoVLA~\cite{recovla}, RESETTLE~\cite{resettle}, and Spotter~\cite{spotter} with GPT-6 Astra as its confirmation and repair agent.

A \emph{rescue} converts an OFF failure into an ON success. A \emph{harm} reverses an OFF success. For $R$ rescues and $H$ harms in $N$ valid pairs, the change in task success rate is
\begin{equation}
\Delta\mathrm{SR}
= \mathrm{SR}_{\mathrm{ON}}-\mathrm{SR}_{\mathrm{OFF}}
= \frac{R-H}{N}.
\label{eq:gain}
\end{equation}
We report $100\,\Delta\mathrm{SR}$ in percentage points alongside $R$ and $H$.

%% file: sec/5_experiments.tex
\section{Experiments}
\label{sec:experiments}
When does detecting and correcting an execution failure help a robot finish its task? We trace the full execution loop: how streaming queries shape monitor alarms (\cref{sec:analysis-detection}), what corrective behaviors repair from identical failure states (\cref{sec:analysis-recovery}), how alarm-state decisions, takeover timing, post-repair continuation, and online intervention affect final completion (\cref{sec:analysis}), and where these effects appear on physical robots (\cref{sec:real}).

\subsection{How Does Streaming Evaluation Change Failure Detection?}
\label{sec:analysis-detection}
\input{tab/detection}

\paragraph{Failure detection during execution}
\looseness=-1 Offline accuracy overstates online readiness: on 1,500 trajectories, Qwen3-VL-8B bACC drops from 64.07\% (full-video) to 55.07\% (prefix queries)\appendixtext{ (Table~\ref{tab:qwen-offline-streaming})}. We evaluate three monitor families (Fig.~\ref{fig:teaser}, panel 01): policy-signal monitors, local small visual models, and API monitors.

\paragraph{Results on clean and random sets}
\looseness=-1 Table~\ref{tab:detection} compares monitors on 1,000 clean trajectories and 500 background-randomized replays. We introduce background randomization to evaluate the out-of-distribution (OOD) generalization of learned failure detectors. Several policy-signal monitors respond within milliseconds but miss subtle slips and bumps, peaking at 52.96 $\mathrm{TWA}$. High episode accuracy does not imply timely alarms. With prefix queries, GPT~6.1~Sol leads in bACC (85.33\%) yet reaches only 60.08 $\mathrm{TWA}$ at 5.46\,s per query. Switching to window queries raises its false alarm rate on successful trajectories from 9.9\% to 89.3\%. Fine-tuned visual monitors lead in $\mathrm{TWA}$. FailSafe fine-tuning improves Qwen3.5-0.8B from 45.98 to 69.99 $\mathrm{TWA}$ at 114\,ms per query. However, these monitors remain sensitive to OOD backgrounds. LLaVA-OV-7B FailSafe drops from 74.16 on Clean to 66.79 on Random, whereas progress monitors such as Robo-Dopamine~\cite{robodopamine} and RoboMeter~\cite{robometer} change by less than two points.

\paragraph{Design implications}
Streaming evaluation exposes trade-offs among alarm timing, detection accuracy, query latency, and visual robustness. Multi-second API calls cannot support rapid closed-loop rescue, and task-tuned visual monitors remain sensitive to background shifts. General-purpose progress estimation offers a background-robust basis for onboard monitors, yet window results show that monitors must pair recent progress with task history to separate brief pauses from true failures.

\subsection{What Can Be Repaired from the Same Failure State?}
\label{sec:analysis-recovery}

\paragraph{The source policy can still recover}
\looseness=-1 From the reviewed failure states, $\pi_{\mathrm{src}}$ repairs 100 of 750 cases on its own, providing a baseline for when a separate recoverer helps. GPT-6 Astra fails to repair 39 of these 100 cases but repairs 187 cases that $\pi_{\mathrm{src}}$ misses. Track~3 tests this choice at online alarms over full task completion (Sec.~\ref{sec:analysis}).

\begin{figure}[t]
\centering
\includegraphics[width=\columnwidth]{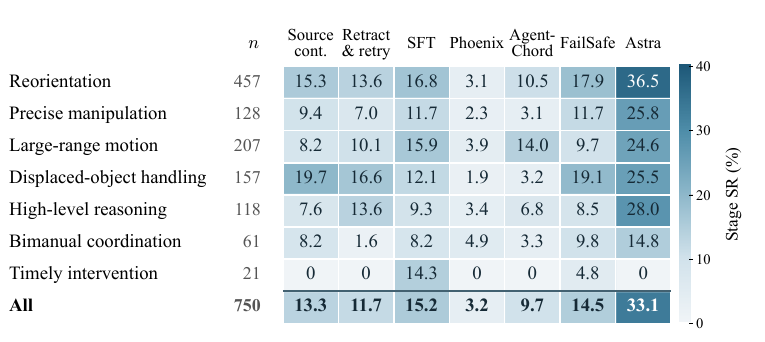}
\caption{\textbf{Stage recovery by required capability.} Repairs divided by $n$ assigned cases per row (500 clean + 250 background-randomized overall). For Astra, the timely-intervention cell reports the result with physics running during reasoning, while the overall score uses trials with physics paused during reasoning. FailSafe's denominator includes eight technical holds.}
\label{fig:recovery_boundary}
\end{figure}

\paragraph{Recovery methods have different strengths}
With calibrated views and motion tools, GPT-6 Astra~\cite{gpt6astra} repairs 248 of 750 cases (33.1\%) and leads in six of seven capability groups (Fig.~\ref{fig:recovery_boundary}). Phoenix~\cite{phoenix} and AgentChord~\cite{agentchord} trail both direct continuation and retract-and-retry overall. On large-range motion, however, AgentChord outperforms both baselines (14.0\% vs.\ 8.2\% and 10.1\%, respectively).

\paragraph{Time pressure and bimanual coordination}
Astra repairs none of the 21 time-sensitive cases when physics continues during reasoning, as its actions arrive too late. With physics paused during reasoning, Astra repairs eight of the same 21 cases. Even on bimanual coordination, where Astra leads all methods, it repairs only nine of 61 cases (14.8\%). Together, these results highlight the need for low-latency action and more effective dual-arm coordination.

\begin{figure*}[!t]
\centering
\input{fig/real-robot-panels}
\end{figure*}

\subsection{When Does Failure Handling Improve Task Completion?}
\label{sec:analysis}
\paragraph{Rescues and harms in online execution}
\looseness=-1 We adapt published recovery systems and run paired OFF/ON trials (Table~\ref{tab:online}). On RoboTwin, Spotter~\cite{spotter} with Astra completes four more tasks (eight rescues, four harms). \textbf{A system can improve net completion while still breaking runs that succeed without intervention.}

\begin{table}[h]
\centering\small
\setlength{\tabcolsep}{2.3pt}
\caption{\textbf{Local repair (\%) by takeover offset (s).} Per offset, Recovery-SFT uses 300 trials and Astra uses 150.}
\label{tab:takeover-timing}
\begin{tabular*}{\columnwidth}{@{\extracolsep{\fill}}l*{7}{c}@{}}
\toprule
Recoverer & $-2$ & $-1$ & $-0.5$ & Onset & $+0.5$ & $+1$ & $+2$ \\
\midrule
Recovery-SFT & 13.3 & 14.0 & \textbf{17.7} & 16.0 & 15.3 & 15.7 & 15.0 \\
Astra        & --   & 12.7 & 11.3 & \textbf{13.3} & 12.0 & 10.7 & -- \\
\bottomrule
\end{tabular*}
\end{table}

\paragraph{Moving the takeover point}
Varying takeover offset relative to onset, both recoverers peak near onset (Table~\ref{tab:takeover-timing}), and Recovery-SFT completes more tasks at onset than at $-2$\,s (37 vs.\ 31). \textbf{Lower repair rates at both $-1$\,s and $+1$\,s relative to onset support penalizing early and late alarms}, as TWA does (Eq.~\eqref{eq:detection-score}).

\input{tab/rescue}
\input{tab/real}

\paragraph{Responding to the same alarm}
At 40 matched BGR~\cite{bgr} alarms in RoboTwin, of four runs rescued by a separate recoverer, two also succeed when we truncate the current action chunk and re-query $\pi_{\mathrm{src}}$, overcoming stalls or undershoots. \textbf{A fresh action chunk can help without switching policies.}

\paragraph{Resuming after local repair}
Of the 248 cases successfully repaired by Astra, 55 are already complete at handoff. After resuming control, $\pi_{\mathrm{src}}$ completes \textbf{only 73 of the remaining 193 tasks (37.8\%)}. Overall, just 128 of the 248 local repairs (51.6\%) lead to task completion. Local repair can leave the robot in states unfamiliar to the source policy. \textbf{Training should extend through the handoff} so that the source policy learns to resume execution from these states and complete the task robustly.

\subsection{Physical-Robot Evaluation}
\label{sec:real}

\paragraph{Setup and task selection}
Four single-arm and four dual-arm Franka tasks (Fig.~\ref{fig:real-tasks}) cover all seven capabilities (Fig.~\ref{fig:recovery_boundary}\appendixtext{, Table~\ref{tab:real-failure-conditions}}). We reproduce failure states by restoring the recorded robot configuration and manually aligning task objects, using a projected reference for dual-arm tasks. Because physical resets can only approximate the original failure state, we first compare recovery policies in simulation, where each policy can start from the same failure state.

\paragraph{Monitoring and stage recovery}
Across 12 monitors and 100 Franka rollouts, \textbf{hardware monitor rankings agree with simulation} ($\rho=0.755$), with Qwen3.5-0.8B FailSafe first\appendixtext{ (Table~\ref{tab:real-detection})} vs.\ second in Table~\ref{tab:detection}. On stage recovery (Table~\ref{tab:real}), Astra gains more on single-arm than dual-arm tasks, and \textbf{its physical capability profile matches simulation} ($\rho=0.775$), strongest on reorientation and failing on timely intervention (Fig.~\ref{fig:real-radar}).\looseness=-1

\paragraph{Case studies and summary}
Fig.~\ref{fig:real-timing} contrasts successful puff retrieval~(a) with failures arising from bimanual coordination~(b), state misinterpretation~(c), and insufficient reaction time~(d), where the tennis ball leaves reach in just 0.6\,s. Hardware reproduces simulated rankings and failure limits, confirming \textbf{replayable simulation as a sound proxy for studying failure handling and guiding deployment.}

%% file: tab/detection.tex
% Pooled values are from the clean-1000 and random-500 alarm records at lambda=0.25 and tau=15 s.

\begin{table}[!htbp]
\centering\scriptsize
\setlength{\tabcolsep}{1.7pt}
\renewcommand{\arraystretch}{1.06}
\caption{\textbf{Track 1: streaming failure detection on REGAIN.}
Total pools 1,000 clean sequences and 500 background-randomized replays with $\tau=15$\,s and $\lambda=0.25$. FS denotes FailSafe~\cite{failsafe}. $\dagger$ marks our Qwen adaptations.}
\label{tab:detection}
\begin{tabularx}{\columnwidth}{@{}>{\raggedright\arraybackslash}Xrrrrr>{\columncolor{tablefocus}}rr@{}}
\toprule
& \multicolumn{2}{c}{Clean $\uparrow$} & \multicolumn{2}{c}{Random $\uparrow$}
& \multicolumn{2}{c}{Total $\uparrow$} & \multicolumn{1}{c@{}}{Latency} \\
\cmidrule(lr){2-3}\cmidrule(lr){4-5}\cmidrule(lr){6-7}
Monitor & bACC & $\mathrm{TWA}$ & bACC & $\mathrm{TWA}$ & bACC & $\mathrm{TWA}$
& \multicolumn{1}{c@{}}{(ms) $\downarrow$} \\
\midrule
\rowcolor{tablegroup}\multicolumn{8}{l}{\textit{Policy-Signal Monitors}} \\
Hide-and-Seek~\cite{hideandseek}
  & 74.40 & 53.41 & 70.00 & 52.05 & 72.93 & 52.96 & 6.31 \\
FailureSpot~\cite{failurespot}
  & 66.80 & 47.63 & 66.60 & 46.40 & 66.73 & 47.22 & \textbf{1.08} \\
ActProbe~\cite{actprobe}
  & 70.70 & 43.46 & 68.80 & 43.34 & 70.07 & 43.42 & \underline{1.37} \\
SAFE-LSTM~\cite{safe}
  & 62.80 & 38.97 & 60.80 & 37.99 & 62.13 & 38.65 & 12.91 \\
SAFE-MLP~\cite{safe}
  & 70.00 & 39.70 & 66.00 & 37.08 & 68.67 & 38.83 & 9.96 \\
STAC~\cite{stac}
  & 71.40 & 38.25 & 69.00 & 37.51 & 70.60 & 38.00 & 12728.80 \\
FIPER~\cite{fiper}
  & 66.90 & 43.27 & 60.60 & 43.11 & 64.80 & 43.22 & 17255.08 \\
STAC-Single~\cite{stac}
  & 60.30 & 36.98 & 59.40 & 35.84 & 60.00 & 36.60 & 1792.96 \\
LogpZO~\cite{faildetect}
  & 59.50 & 37.10 & 49.20 & 28.27 & 56.07 & 34.15 & 118.44 \\
\midrule
\rowcolor{tablegroup}\multicolumn{8}{l}{\textit{Local Visual Monitors}} \\
LLaVA-OV-7B~\cite{llavaonevision} FS
  & 81.40 & \textbf{74.16} & 70.60 & \underline{66.79} & 77.80 & \textbf{71.70} & 222.20 \\
Qwen3.5-0.8B FS$^{\dagger}$
  & 78.70 & 71.21 & 72.60 & \textbf{67.55} & 76.67 & \underline{69.99} & 114.25 \\
Qwen3.5-4B FS$^{\dagger}$
  & 77.60 & \underline{72.03} & 66.60 & 63.64 & 73.93 & 69.24 & 167.00 \\
Robo-Dopamine~\cite{robodopamine}
  & 75.30 & 59.70 & 75.20 & 59.37 & 75.27 & 59.59 & 500.37 \\
RoboMeter~\cite{robometer}
  & 70.00 & 56.95 & 70.00 & 58.19 & 70.00 & 57.37 & 402.40 \\
Qwen3.5-4B Base~\cite{qwen35}
  & 53.90 & 41.30 & 56.40 & 43.54 & 54.73 & 42.04 & 416.82 \\
Qwen3.5-0.8B Base~\cite{qwen35}
  & 58.80 & 45.43 & 57.00 & 47.07 & 58.20 & 45.98 & 472.35 \\
Qwen3-VL~\cite{qwen3vl}
  & 62.10 & 46.48 & 55.40 & 43.27 & 59.87 & 45.41 & 484.95 \\
\midrule
\rowcolor{tablegroup}\multicolumn{8}{l}{\textit{API Monitors}} \\
\multicolumn{8}{l}{\textit{+ Prefix-style}} \\
GPT 6.1 Sol~\cite{gpt61sol}
  & \textbf{85.50} & 59.73 & \textbf{85.00} & 60.80 & \textbf{85.33} & 60.08 & 5461.77 \\
GPT-6 Astra~\cite{gpt6astra}
  & \underline{84.80} & 57.69 & \underline{83.80} & 56.21 & \underline{84.47} & 57.20 & 10755.61 \\
Gemini 3.8 Flash~\cite{gemini38}
  & 77.10 & 67.22 & 76.40 & 65.31 & 76.87 & 66.58 & 41169.71 \\
DeepSeek V4.1 Flash~\cite{deepseekv41}
  & 79.40 & 51.48 & 81.00 & 52.04 & 79.93 & 51.67 & 6318.00 \\
\multicolumn{8}{l}{\textit{+ Window-style}} \\
GPT 6.1 Sol
  & 55.90 & 51.92 & 53.60 & 47.57 & 55.13 & 50.47 & 9811.25 \\
GPT-6 Astra
  & 55.70 & 50.24 & 54.60 & 47.54 & 55.33 & 49.34 & 19075.29 \\
Gemini 3.8 Flash
  & 50.20 & 42.78 & 50.80 & 41.09 & 50.40 & 42.21 & 84443.93 \\
DeepSeek V4.1 Flash
  & 51.90 & 38.73 & 51.60 & 39.27 & 51.80 & 38.91 & 5910.33 \\
\bottomrule
\end{tabularx}
\end{table}

%% file: fig/real-robot-panels.tex
% Task overview and four recovery examples share one caption.
\begingroup
\centering
\newcommand{\taskThumb}[2]{%
  \begin{minipage}[t]{.238\linewidth}\centering
  \begin{tikzpicture}[x=\linewidth,y=\linewidth]
    \path[use as bounding box] (0,0) rectangle (1,.75);
    \clip (0,0) rectangle (1,.75);
    \node[anchor=south west,inner sep=0pt,outer sep=0pt] at (0,0)
      {#1};
  \end{tikzpicture}\par\vspace{2.1pt}
  {\fontsize{6.1}{6.5}\selectfont\shortstack{#2}\par}\end{minipage}}
\newcommand{\caseCell}[3]{%
  \begin{minipage}[t]{.322\linewidth}\vspace{0pt}\raggedright
  {\fontsize{7.3}{8.2}\selectfont\bfseries #1\par}\vspace{.8pt}%
  #2\par\vspace{.6pt}#3\par\end{minipage}}
\newcommand{\caseFrame}[1]{\begin{minipage}[t]{.325\linewidth}#1\end{minipage}}
% The single-arm strip has four 320 x 240 frames separated by 8 px.
\newcommand{\singleFrame}[2]{\caseFrame{\begin{tikzpicture}[x=\linewidth,y=\linewidth]
  \path[use as bounding box] (0,0) rectangle (1,.75);\clip (0,0) rectangle (1,.75);
  \node[anchor=south west,inner sep=0pt,outer sep=0pt] at ({-1.025*(#2-1)},0)
    {#1};
  \end{tikzpicture}}}
\newcommand{\dualFrame}[1]{\caseFrame{\begin{tikzpicture}[x=\linewidth,y=\linewidth]
  \path[use as bounding box] (0,0) rectangle (1,.75);\clip (0,0) rectangle (1,.75);
  \node[anchor=center,inner sep=0pt,outer sep=0pt] at (.5,.375)
    {#1};
  \end{tikzpicture}}}
\newcommand{\frameTag}[2]{\begin{minipage}[t]{.325\linewidth}\fontsize{6.1}{6.5}\selectfont
  \centering\mbox{\textbf{#1\,s}\kern1.15pt\textperiodcentered\kern1.15pt#2}\par\end{minipage}}
\newcommand{\tags}[6]{\frameTag{#1}{#2}\hfill\frameTag{#3}{#4}\hfill\frameTag{#5}{#6}}
\noindent\begin{minipage}[t]{.659\linewidth}\vspace{0pt}\centering
\begin{minipage}[t]{.492\linewidth}\centering
{\scriptsize\bfseries Single-arm Franka\par}\vspace{2pt}
\taskThumb{\includegraphics[width=\linewidth]{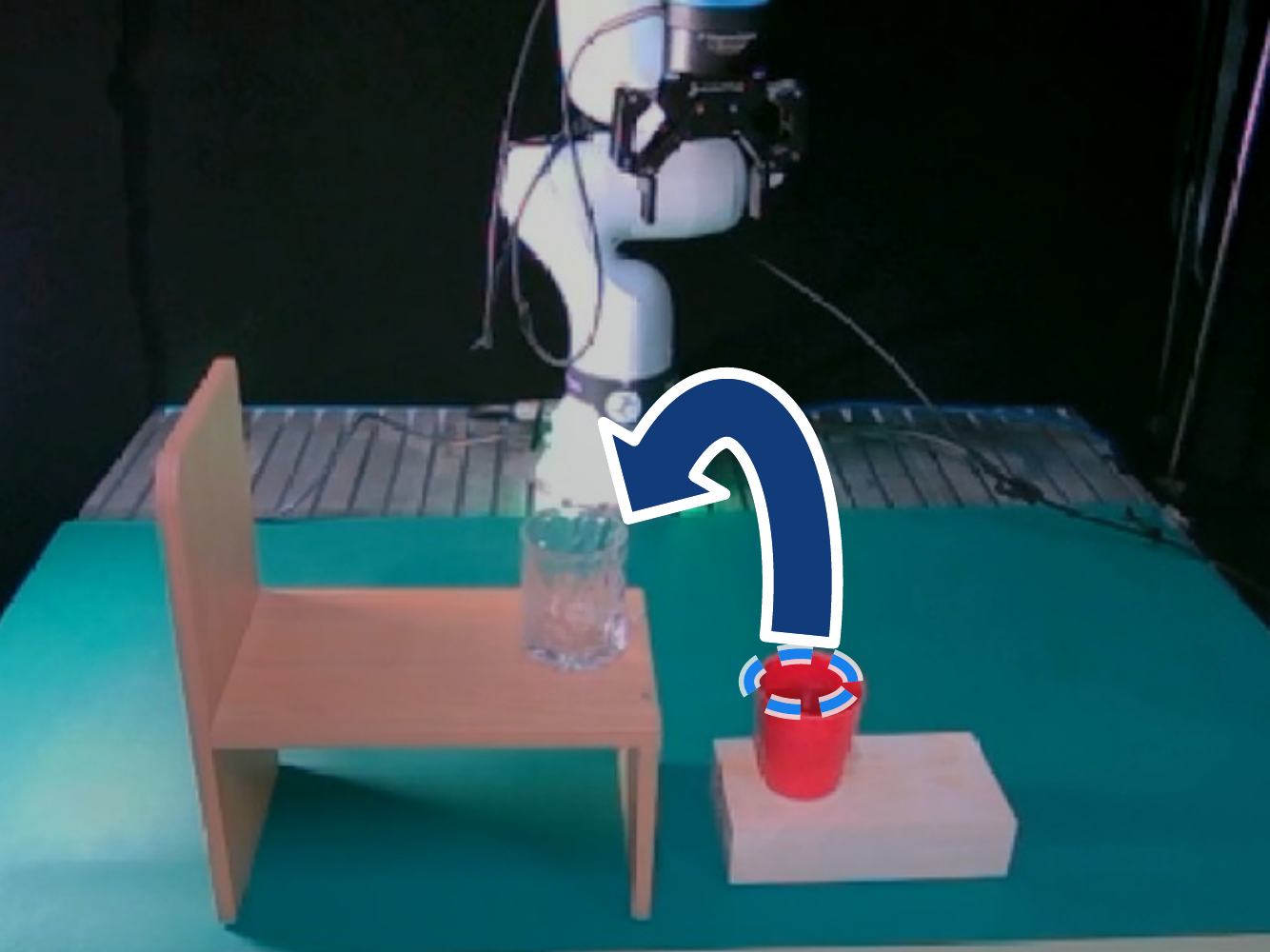}}{Pour\\juice}\hfill%
\taskThumb{\includegraphics[width=\linewidth]{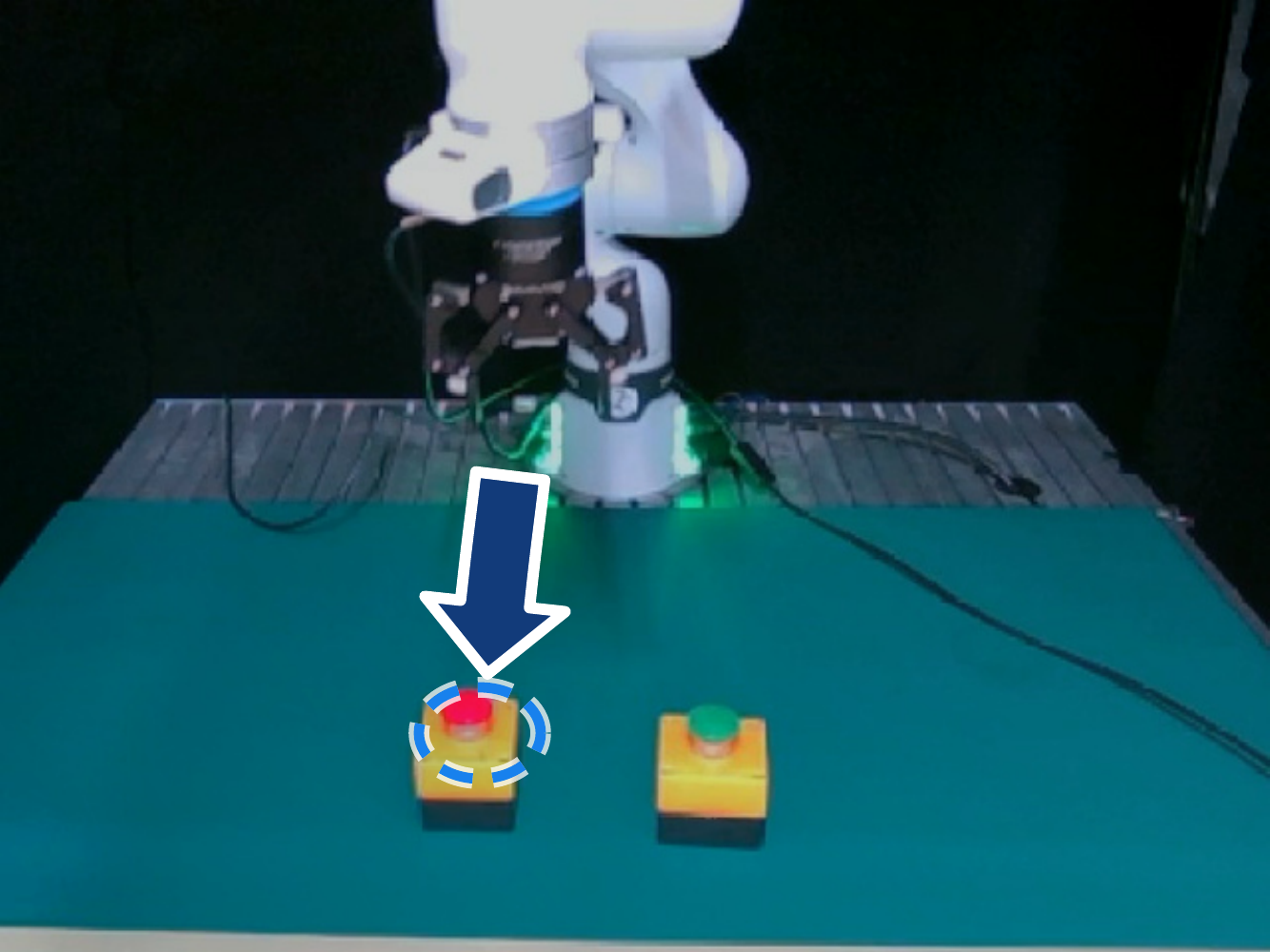}}{Press matching\\button}\hfill%
\taskThumb{\includegraphics[width=\linewidth]{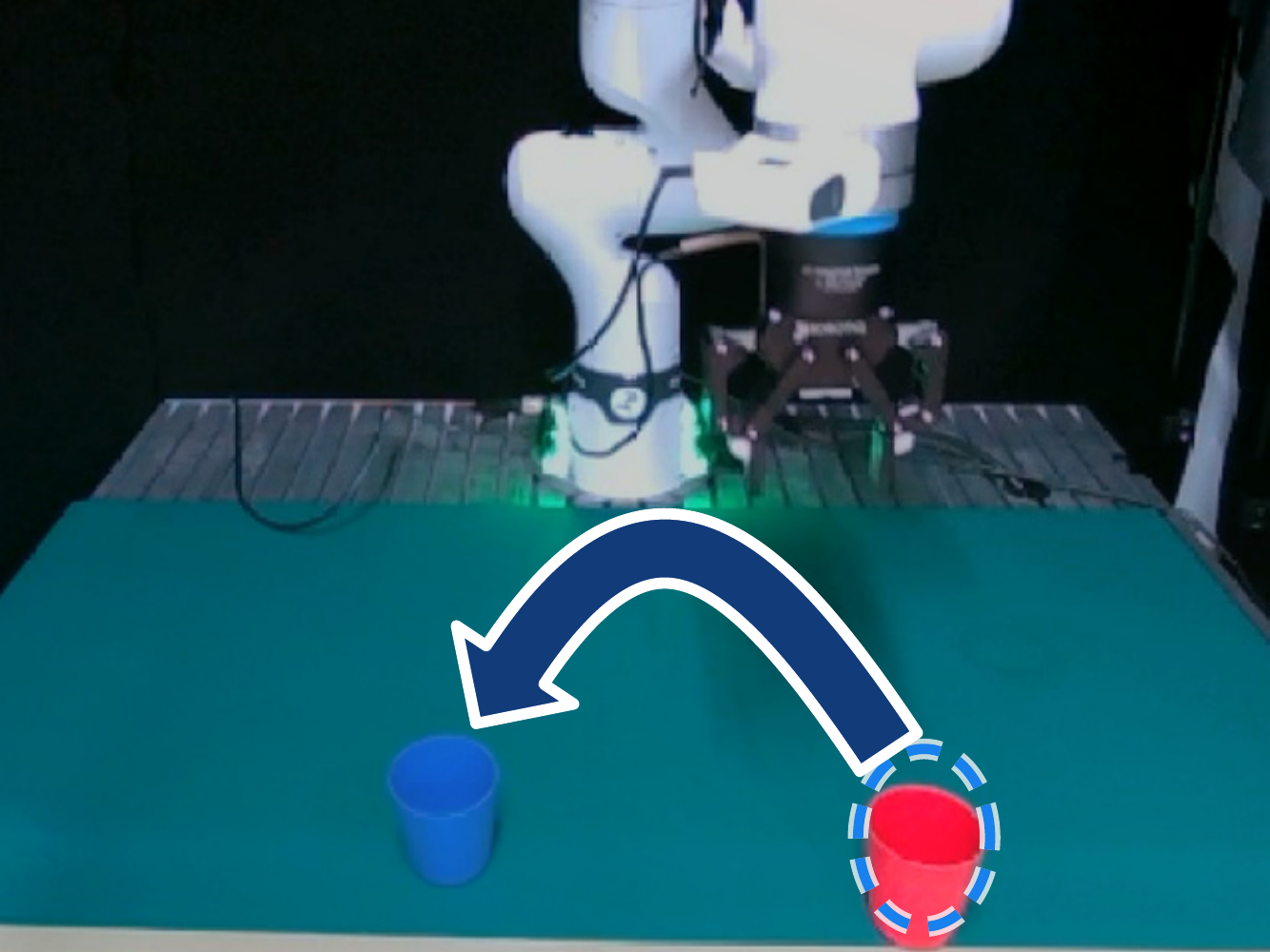}}{Stack\\cups}\hfill%
\taskThumb{\includegraphics[width=\linewidth]{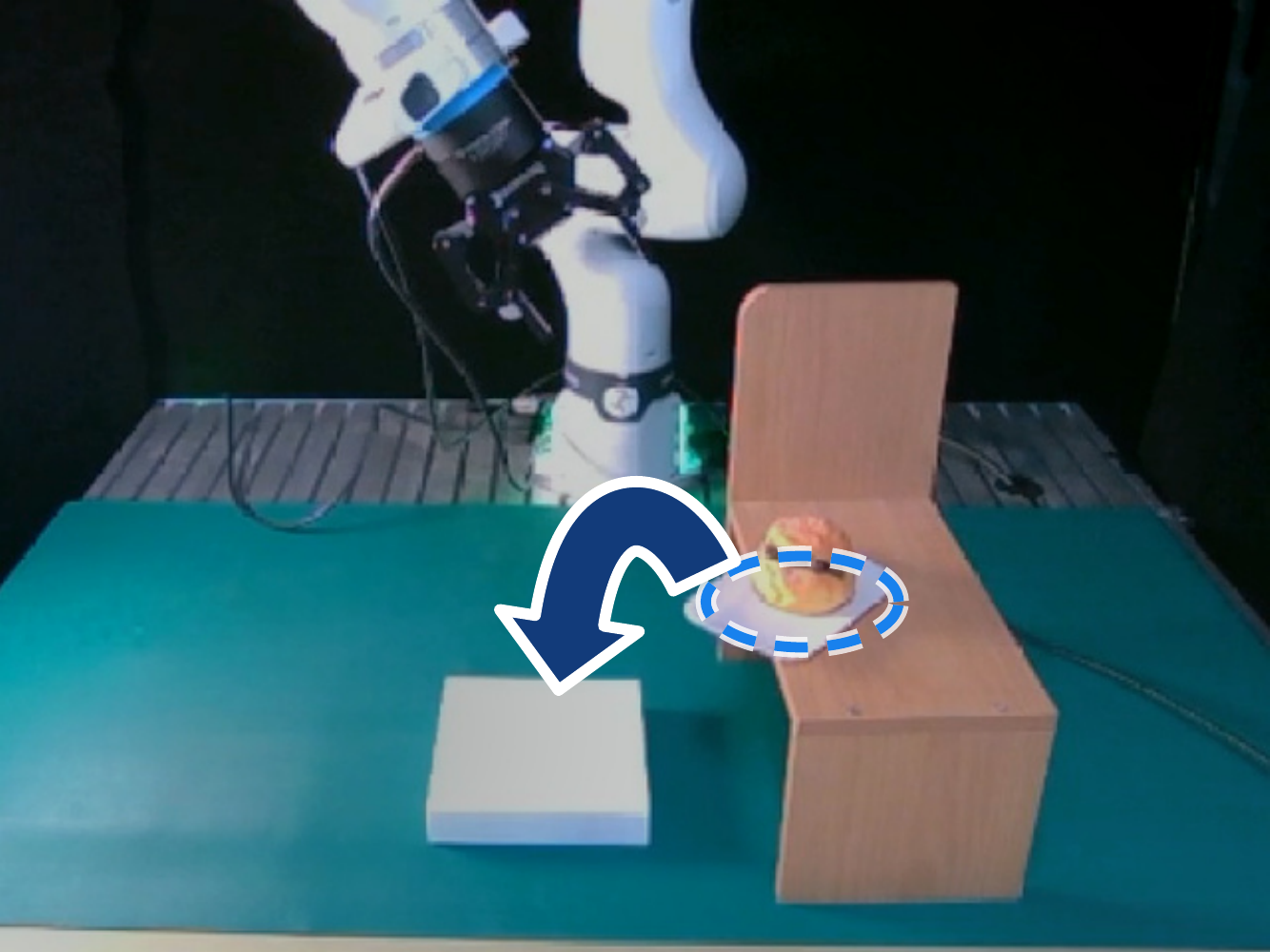}}{Move\\puff plate}
\end{minipage}\hfill%
\begin{minipage}[t]{.492\linewidth}\centering
{\scriptsize\bfseries Dual-arm Franka\par}\vspace{2pt}
\taskThumb{\includegraphics[width=\linewidth]{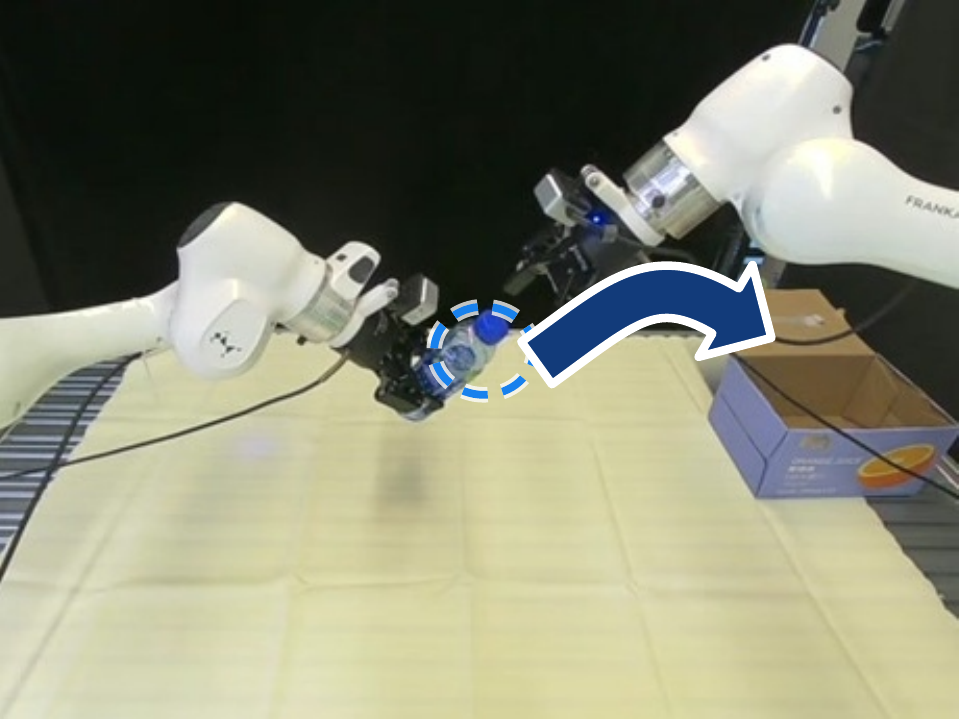}}{Bottle handoff\\into box}\hfill%
\taskThumb{\includegraphics[width=\linewidth]{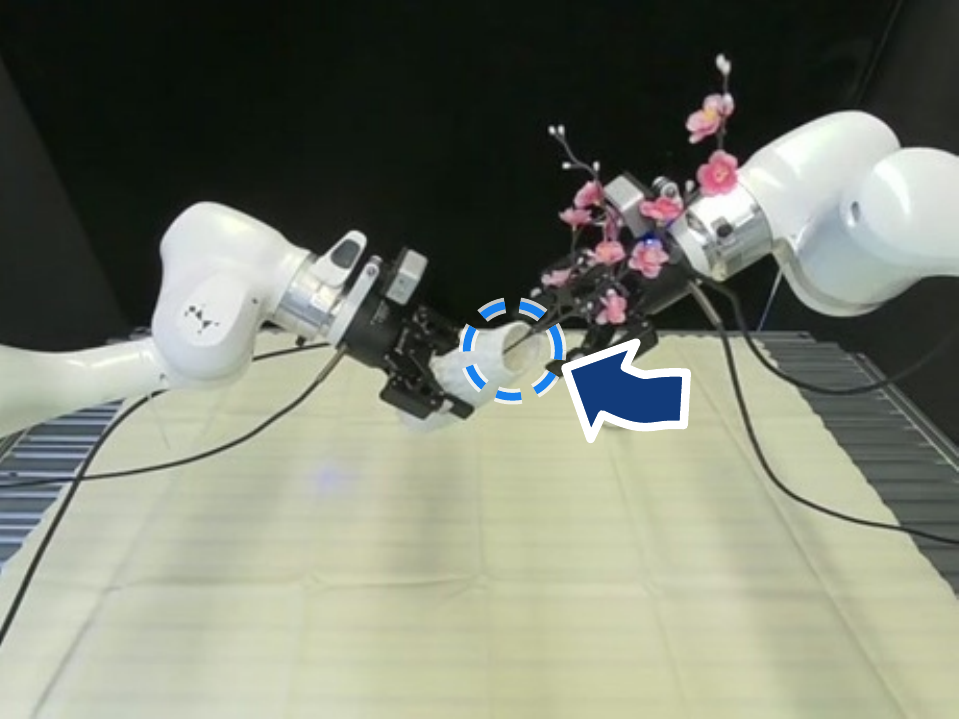}}{Arrange\\flowers}\hfill%
\taskThumb{\includegraphics[width=\linewidth]{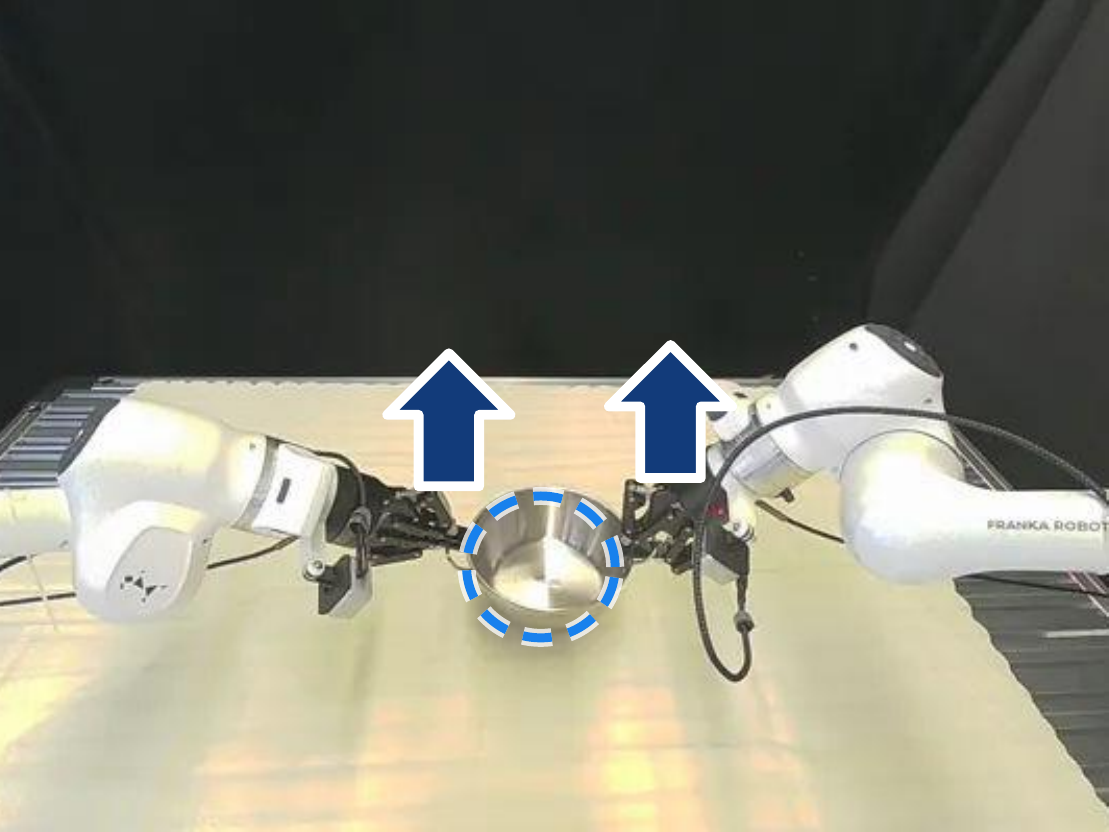}}{Lift\\pot}\hfill%
\taskThumb{\includegraphics[width=\linewidth]{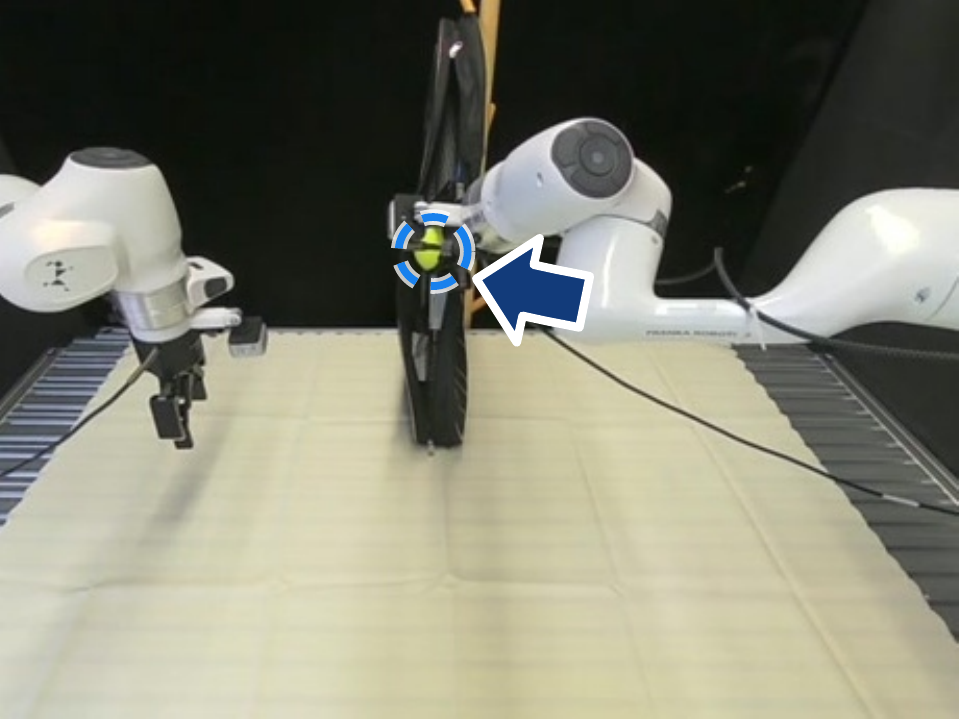}}{Ball into\\tennis bag}
\end{minipage}
\end{minipage}\hfill%
\caseCell{(a) Large-range motion -- retrieve puff}{\singleFrame{\includegraphics[width=4.075\linewidth]{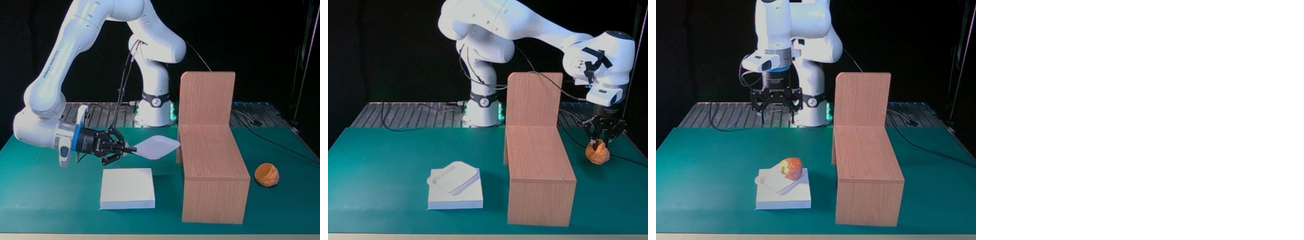}}{1}\hfill%
  \singleFrame{\includegraphics[width=4.075\linewidth]{fig/recovery-single-puff-right.jpg}}{2}\hfill%
  \singleFrame{\includegraphics[width=4.075\linewidth]{fig/recovery-single-puff-right.jpg}}{3}}{\tags{2}{Off shelf}{480}{Regrasp}{755}{On plate}}
\par\vspace{4pt}\noindent
\caseCell{(b) Bimanual coordination -- bottle handoff}{\dualFrame{\includegraphics[height=.75\linewidth]{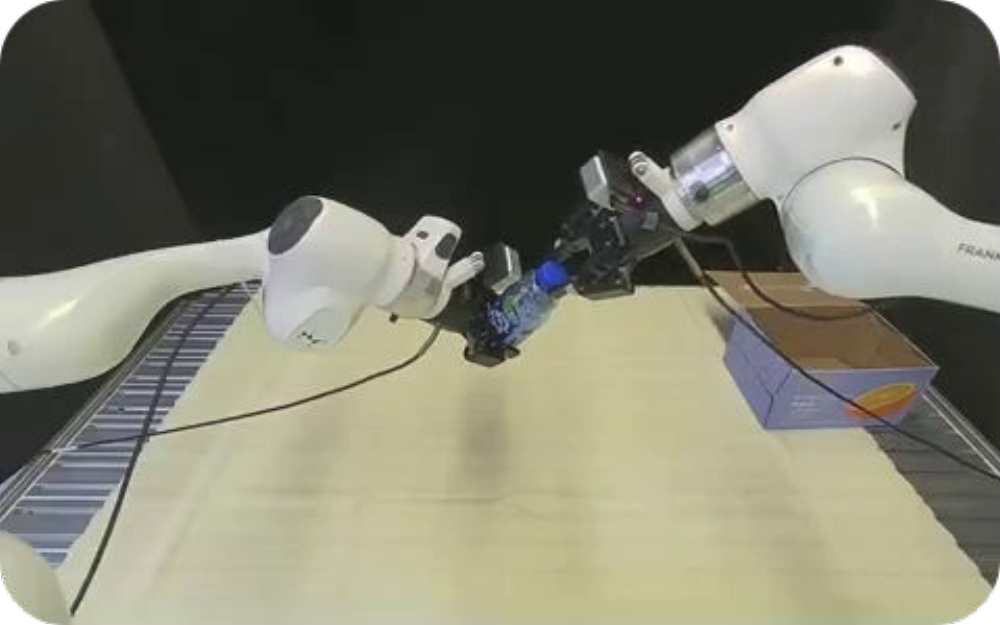}}\hfill%
  \dualFrame{\includegraphics[height=.75\linewidth]{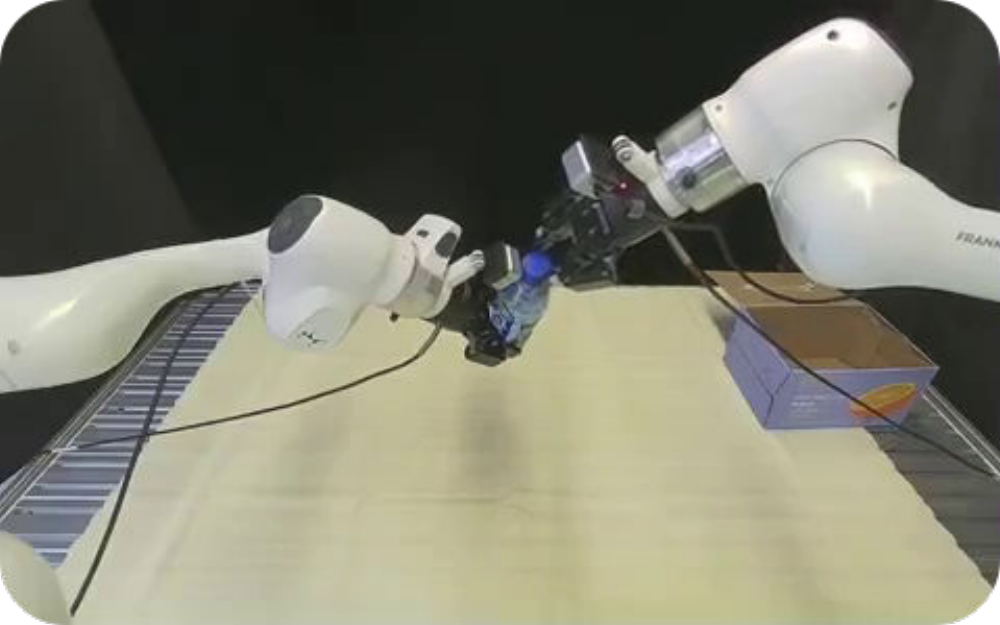}}\hfill%
  \dualFrame{\includegraphics[height=.75\linewidth]{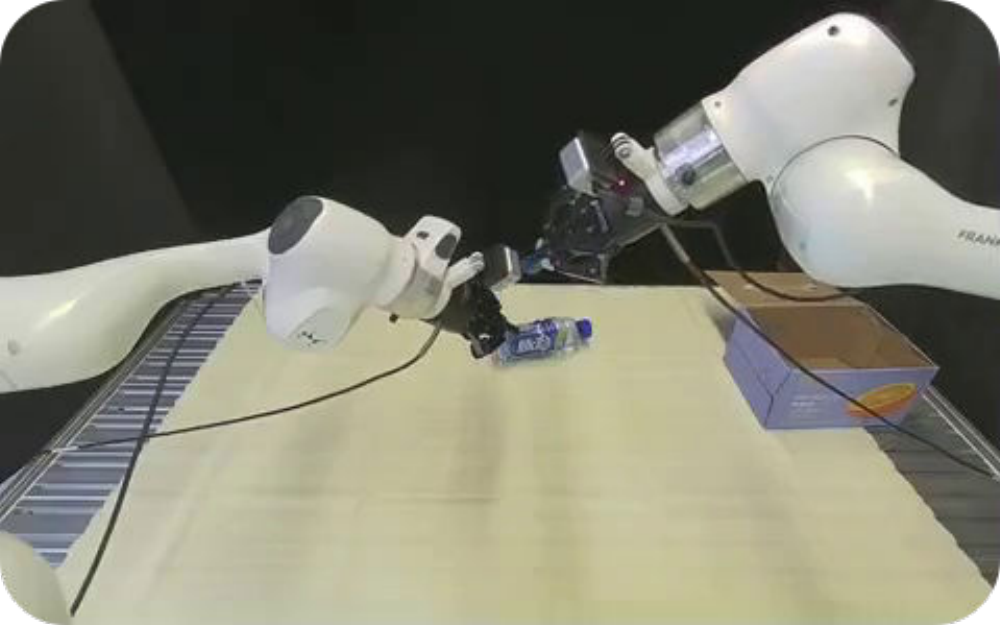}}}{\tags{30.1}{Left holds}{34.7}{Before drop}{43.7}{Dropped}}\hfill%
\caseCell{(c) High-level reasoning -- arrange flowers}{\dualFrame{\includegraphics[height=.75\linewidth]{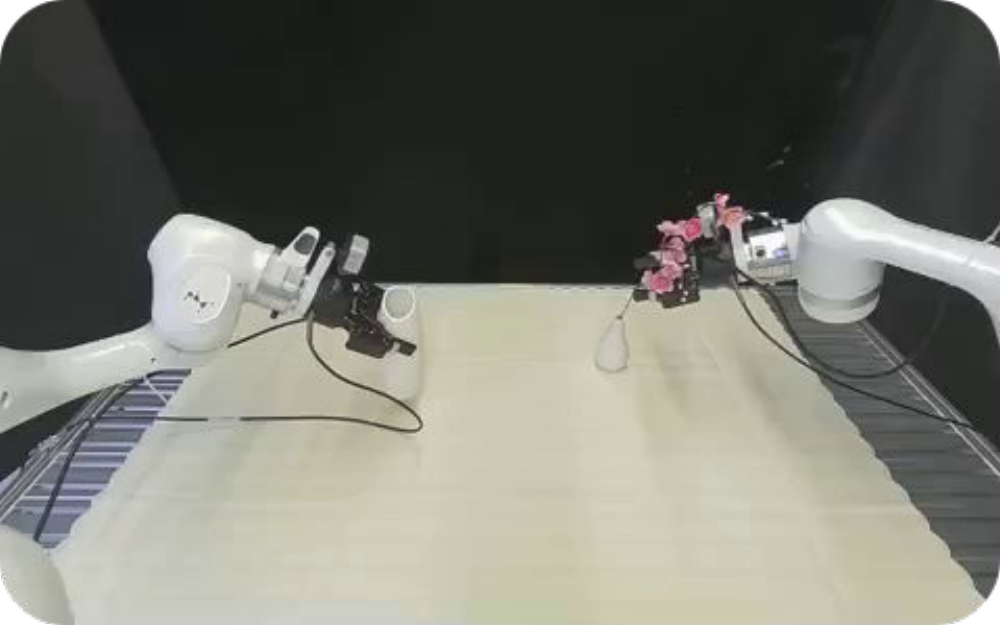}}\hfill%
  \dualFrame{\includegraphics[height=.75\linewidth]{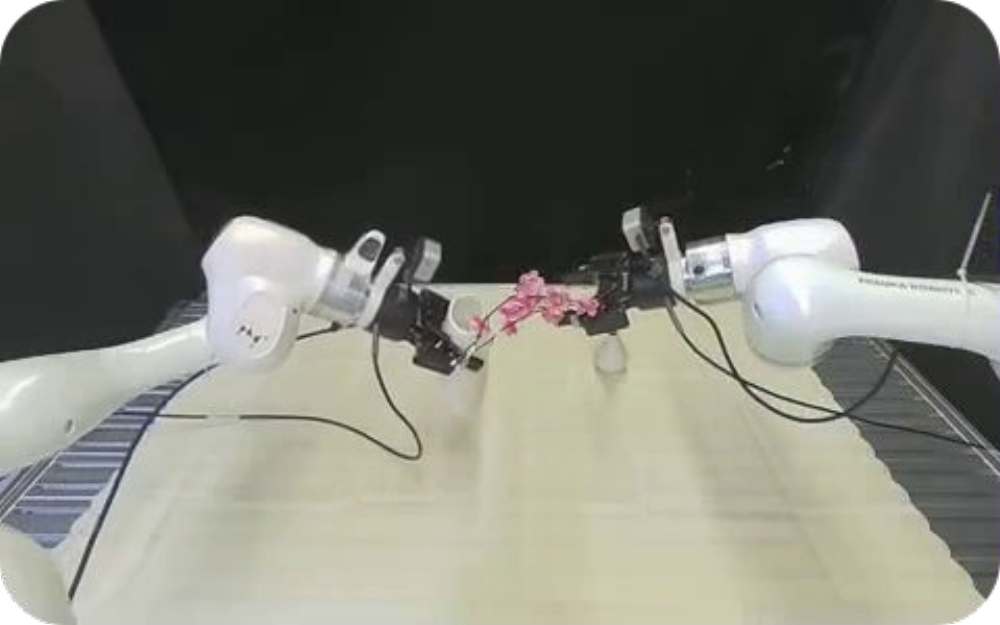}}\hfill%
  \dualFrame{\includegraphics[height=.75\linewidth]{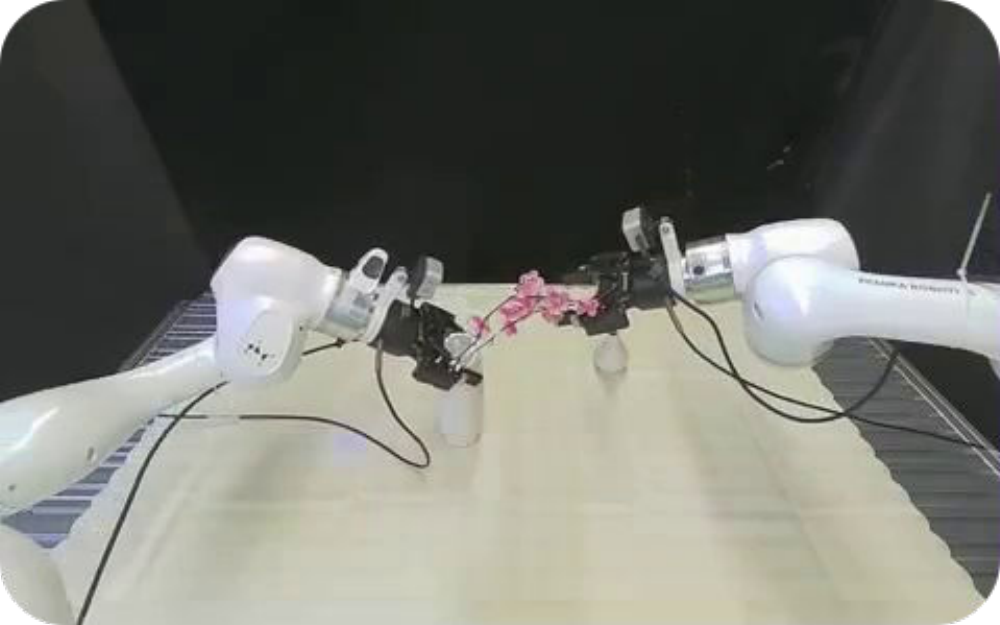}}}{\tags{0}{Failure state}{214}{Misread}{233}{False success}}\hfill%
\caseCell{(d) Timely intervention -- bag tennis ball}{\dualFrame{\includegraphics[height=.75\linewidth]{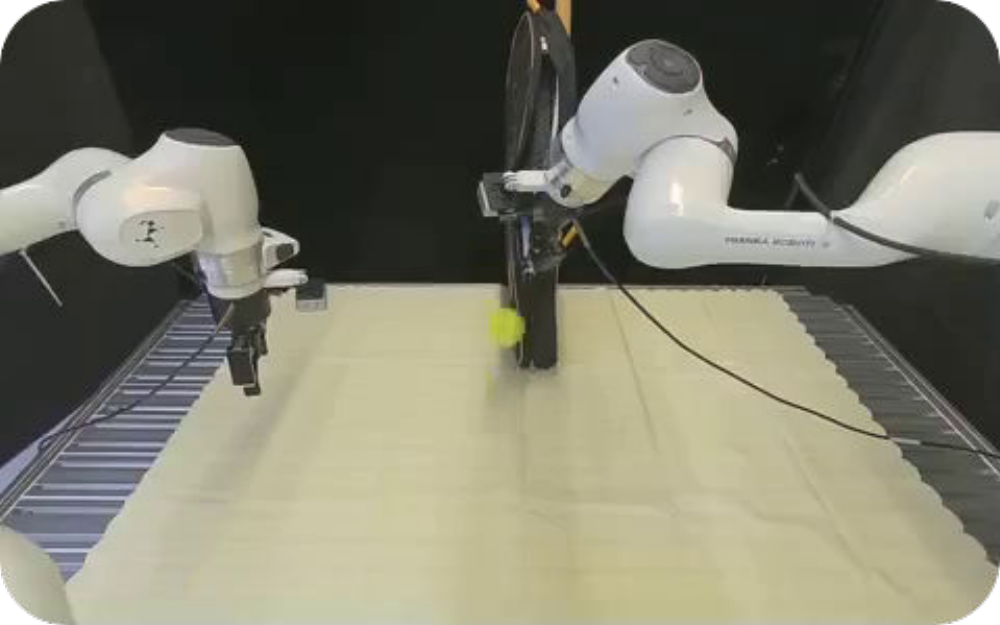}}\hfill%
  \dualFrame{\includegraphics[height=.75\linewidth]{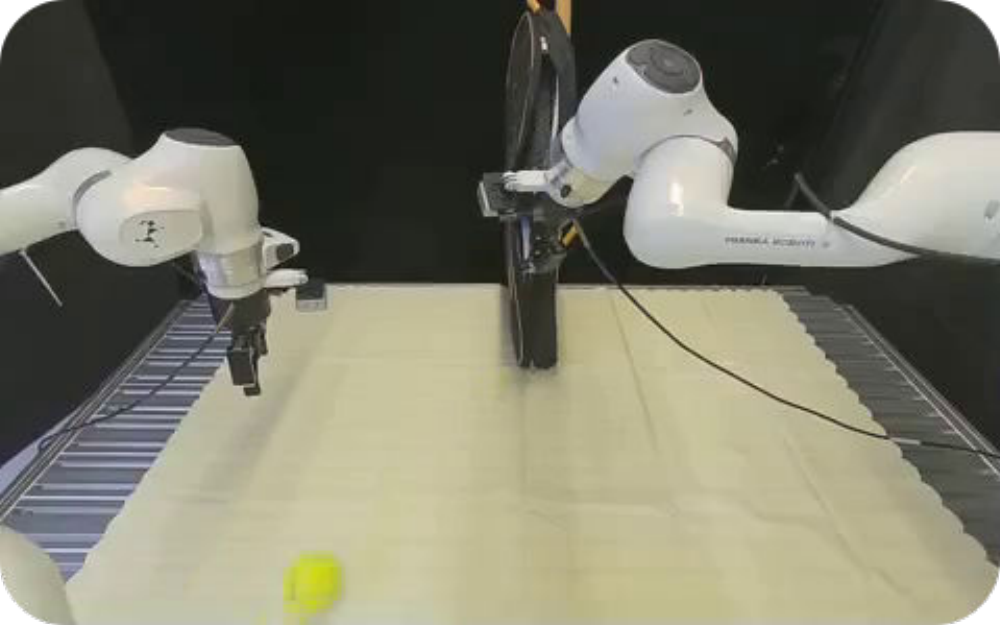}}\hfill%
  \dualFrame{\includegraphics[height=.75\linewidth]{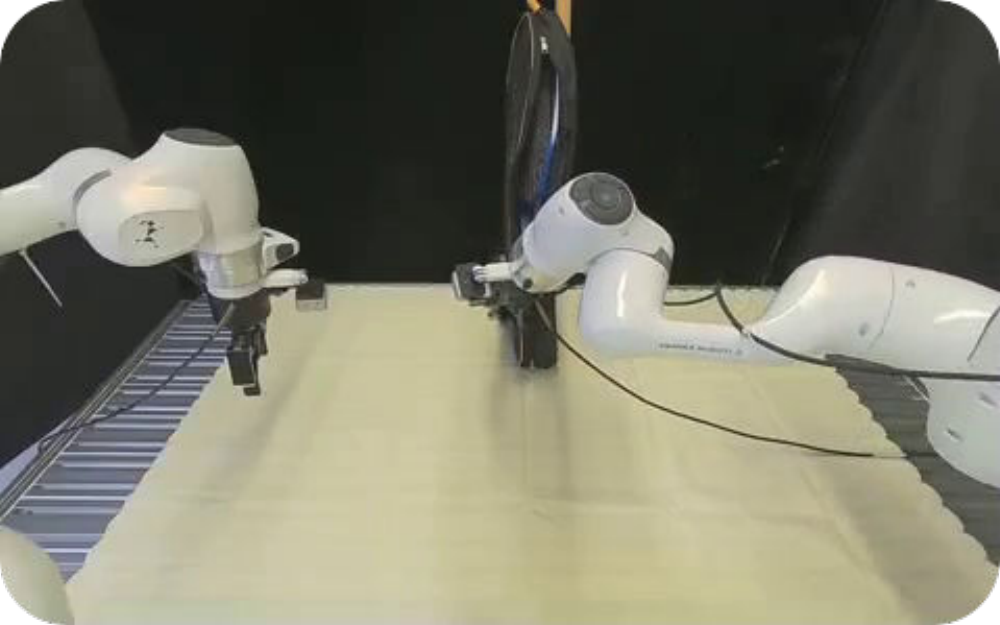}}}{\tags{0.0}{Ball airborne}{0.6}{Ball escapes}{71.1}{Missed}}
\par
\captionof{figure}{\textbf{Physical tasks and recovery examples.} Blue arrows show intended motions for the eight tasks (top left). (a) Single-arm Franka retrieves the puff onto the plate; dual-arm trials show (b) a dropped bottle during handoff, (c) a flower placement misjudged successful, and (d) a missed moving tennis ball. Times are relative to clip onset (approximate in (a)).}\label{fig:real-tasks}\label{fig:real-timing}
\endgroup

%% file: tab/rescue.tex
\begin{table}[t]
\centering\small
\setlength{\tabcolsep}{2.5pt}
\caption{\textbf{Track 3: Rescues and harms in paired online execution.}
Each system uses its own OFF baseline. OFF$\to$ON counts task completions out of $N$ paired starts. Rescue and harm count pairs that flip in either direction, and $\Delta$ is the net change in percentage points.}
\label{tab:online}
\begin{tabularx}{\linewidth}{@{}>{\raggedright\arraybackslash}Xlrrrrr@{}}
\toprule
System & Env. & $N$ & OFF$\to$ON & Rescue & Harm & $\Delta$ (pp) \\
\midrule
BGR~\cite{bgr}             & MS &  82 & $34\to16$   & 3 & 21 & $-22.0$ \\
BGR~\cite{bgr}             & RT & 172 & $110\to103$ & 4 & 11 & $-4.1$  \\
BGR~\cite{bgr}             & RL & 100 & $47\to47$   & 3 &  3 & $0.0$   \\
VLA-Corrector~\cite{vlacorrector}   & MS &  82 & $29\to33$   & 5 &  1 & $+4.9$  \\
VLA-Corrector~\cite{vlacorrector}   & RT & 172 & $108\to103$ & 8 & 13 & $-2.9$  \\
CARE~\cite{care}            & MS &  82 & $2\to4$     & 3 &  1 & $+2.4$  \\
CycleVLA~\cite{cyclevla}        & MS &  82 & $20\to25$   & 6 &  1 & $+6.1$  \\
ReCoVLA~\cite{recovla}         & MS &  82 & $35\to31$   & 0 &  4 & $-4.9$  \\
RESETTLE~\cite{resettle}        & MS &  82 & $34\to32$   & 2 &  4 & $-2.4$  \\
Spotter~\cite{spotter} & RT & 172 & $98\to102$  & 8 &  4 & $+2.3$  \\
\bottomrule
\end{tabularx}
\end{table}

%% file: tab/real.tex
\ifdefined\regainphysicalinline\else\begin{table}[!t]\fi
\begingroup\centering
% Inline use (full-width \twocolumn header): keep the block one column wide, flush left.
\ifdefined\regainphysicalinline\noindent\begin{minipage}[t]{\columnwidth}\centering\fi
\definecolor{radarAstra}{HTML}{075985}
\definecolor{radarSim}{HTML}{D9822B}
\newcommand{\realrate}[2]{\makebox[\realratew][r]{#1\%}\hspace{.18em}\makebox[\realcountw][l]{(#2)}}

\newcommand{\radarpt}[2]{({90-360/7*(#1)}:{.0198*(#2)})}
\noindent
\begin{minipage}[b]{.565\columnwidth}
\captionof{table}{\textbf{Real-robot stage recovery.} The source policy is $\pi_{0.5}$. Each task has 15 trials per method.}
\label{tab:real}
\scriptsize\setlength{\tabcolsep}{2.5pt}\renewcommand{\arraystretch}{.82}
\ifdefined\realratew\else\newlength{\realratew}\newlength{\realcountw}\fi
\settowidth{\realratew}{66.7\%}\settowidth{\realcountw}{(10/15)}
\begin{tabularx}{\linewidth}[b]{@{}X@{\hspace{3pt}}c>{\columncolor{tablefocus}[\tabcolsep][0pt]}c@{}}
\toprule
\textbf{Task} & \textbf{Source cont.} & \textbf{Astra} \\
\midrule
\textit{Single-arm Franka} & & \\
Pour juice & \realrate{33.3}{5/15} & \realrate{60.0}{9/15} \\
Press button & \realrate{66.7}{10/15} & \realrate{73.3}{11/15} \\
Stack cups & \realrate{13.3}{2/15} & \realrate{66.7}{10/15} \\
Move puff plate & \realrate{0.0}{0/15} & \realrate{40.0}{6/15} \\
\textit{Task mean} & \textbf{28.3\%} & \textbf{60.0\%} \\
\midrule
\textit{Dual-arm Franka} & & \\
Bottle handoff & \realrate{33.3}{5/15} & \realrate{0.0}{0/15} \\
Arrange flowers & \realrate{33.3}{5/15} & \realrate{20.0}{3/15} \\
Lift pot & \realrate{0.0}{0/15} & \realrate{86.7}{13/15} \\
Bag tennis ball & \realrate{0.0}{0/15} & \realrate{0.0}{0/15} \\
\textit{Task mean} & \textbf{16.7\%} & \textbf{26.7\%} \\
\bottomrule
\end{tabularx}\par\vspace{0pt}
\end{minipage}\hfill
\begin{minipage}[b]{.425\columnwidth}
\centering
\begin{tikzpicture}[font=\fontsize{5.4}{5.8}\selectfont,
    physmark/.style={circle,fill=radarAstra,draw=white,line width=.45pt,inner sep=0pt,minimum size=3.5pt},
    simmark/.style={rectangle,fill=radarSim,draw=white,line width=.45pt,inner sep=0pt,minimum size=3.1pt}]
  % Heptagonal grid (20/40/60%) and spokes.
  \foreach \rr/\shade/\lw in {20/30/.4,40/30/.4,60/70/.6}{%
    \draw[black!\shade,line width=\lw pt]
      \radarpt{0}{\rr}--\radarpt{1}{\rr}--\radarpt{2}{\rr}--\radarpt{3}{\rr}
      --\radarpt{4}{\rr}--\radarpt{5}{\rr}--\radarpt{6}{\rr}--cycle;
  }
  \foreach \i in {0,...,6}{\draw[black!30,line width=.4pt] (0,0)--\radarpt{\i}{60};}
  % Simulation (heatmap Astra row).
  \filldraw[fill=radarSim,fill opacity=.10,draw=radarSim,draw opacity=1,
      dash pattern=on 2.6pt off 1.4pt,line width=1pt,line join=round]
    \radarpt{0}{34.7}--\radarpt{1}{31.2}--\radarpt{2}{22.5}--\radarpt{3}{23.8}
    --\radarpt{4}{23.1}--\radarpt{5}{17.6}--\radarpt{6}{0}--cycle;
  % Physical (timely intervention = tennis, 0/15).
  \filldraw[fill=radarAstra,fill opacity=.16,draw=radarAstra,draw opacity=1,
      line width=1.2pt,line join=round]
    \radarpt{0}{50}--\radarpt{1}{42.222}--\radarpt{2}{40}--\radarpt{3}{32.5}
    --\radarpt{4}{40}--\radarpt{5}{35.556}--\radarpt{6}{0}--cycle;
  \foreach \i/\v in {0/34.7,1/31.2,2/22.5,3/23.8,4/23.1,5/17.6}{\node[simmark] at \radarpt{\i}{\v} {};}
  \foreach \i/\v in {0/50,1/42.222,2/40,3/32.5,4/40,5/35.556,6/0}{\node[physmark] at \radarpt{\i}{\v} {};}
  % Axis labels.
  \node[above,inner sep=1.2pt] at \radarpt{0}{60} {Reorientation};
  \node[right,inner sep=1.2pt] at \radarpt{1}{60} {Precise};
  \node[right,align=left,inner sep=1.2pt] at \radarpt{2}{60} {Large\\range};
  \node[below right,inner sep=.4pt] at \radarpt{3}{60} {Displaced};
  \node[below left,inner sep=.4pt] at \radarpt{4}{60} {Reasoning};
  \node[left,inner sep=1.2pt] at \radarpt{5}{60} {Bimanual};
  \node[left,inner sep=1.2pt] at \radarpt{6}{60} {Timely};
  % Scale labels in the empty wedge between timely intervention and reorientation.
  \foreach \tick in {20,40,60}{%
    \node[font=\fontsize{4.2}{4.6}\selectfont,text=black!75,inner sep=.3pt,fill=white]
      at ({90+180/7}:{.0198*\tick*cos(180/7)}) {\tick};
  }
\end{tikzpicture}\par\vspace{1.5pt}
{\fontsize{5.4}{6}\selectfont
\tikz[baseline=-.5ex]{\draw[radarAstra,line width=1.2pt](0,0)--(.38,0);
  \node[circle,fill=radarAstra,draw=white,line width=.45pt,inner sep=0pt,minimum size=3.5pt] at (.19,0) {};}\,Physical\enspace
\tikz[baseline=-.5ex]{\draw[radarSim,dash pattern=on 2.6pt off 1.4pt,line width=1pt](0,0)--(.38,0);
  \node[rectangle,fill=radarSim,draw=white,line width=.45pt,inner sep=0pt,minimum size=3.1pt] at (.19,0) {};}\,Simulation\par}
\vspace{2pt}
\captionof{figure}{\textbf{Astra capability profile.} Stage recovery (\%) grouped by required capability, on physical robots and in simulation.}
\label{fig:real-radar}\par\vspace{0pt}
\end{minipage}
\ifdefined\regainphysicalinline\end{minipage}\fi
\endgroup
\ifdefined\regainphysicalinline\else\end{table}\fi

%% file: sec/6_conclusion.tex
\section{Discussion \& Conclusion}
\label{sec:conclusion}
REGAIN evaluates the full failure-handling loop, from the first alarm to task completion. A recovery policy can either complete the task itself or return control to the source policy after a local repair. Replayable failure states enable controlled comparisons of recovery policies under identical initial conditions. Physical trials reproduce the monitor rankings and Astra's recovery capability profile observed in simulation.

The results point to a distinct challenge at each step. For detection, monitors must balance timeliness, accuracy, latency, and visual robustness. Multi-second API calls cannot support rapid closed-loop rescue, and task-tuned visual models remain sensitive to background shifts. False alarms are also costly, since online interventions can break runs that would otherwise succeed. For recovery, time-sensitive and bimanual failures remain largely unsolved, even for the strongest recoverer we evaluate. For the handoff, repaired states are often unfamiliar to the source policy, so policies should be trained through the handoff instead of relying on a separate recovery module.

\textit{Limitations.} By construction, REGAIN focuses on failures for which a successful corrective trajectory can be demonstrated. This leaves open how robots should recognize irreversible failures and decide when to seek external assistance. While our physical experiments demonstrate agreement with simulation in monitor rankings and recovery capabilities, whether online interventions yield comparable gains in task completion across different robotic embodiments remains an open question.

% We plan to compare monitors with the same recovery policy and execution
% budget, recording both the first alarm and the first corrective action to
% test which timing measure better accounts for repair outcomes. We also
% plan to resume the same source policy from different states that satisfy
% the same local criterion, measuring whether initial contact and the
% policy's first actions account for differences in task completion.

%% file: appendix.tex
% The contents of each section live in a separate file.
% Full-width opening blocks, as in the manuscript template.
\newcommand{\appendixheader}[1]{\ifdefined\standalonesupplement #1\else\twocolumn[{#1}]\fi}
\input{appendix/A_dataset}
\input{appendix/B_detection}
\input{appendix/C_recovery}
\input{appendix/D_decisions}
\input{appendix/E_hardware}
\input{appendix/F_tasks}

%% file: appendix/A_dataset.tex
\section{Dataset Construction and Annotation}
\label{app:data}

\subsection{Failure Collection Protocol}
On ManiSkill, RoboTwin, and RoboLab, we execute each source policy for 50 trials per supported task and identify failed rollouts using the simulator's native success criterion. On RoboDojo, we collect 20 failures per policy--task pair across six policies and five tasks, yielding 600 failures from 855 rollouts. Due to the difficulty of these tasks, we retain 368 failures after curation. Appendix~\ref{app:platforms} provides the complete task list, source-policy configurations, and per-task success rates.

\subsection{Human Annotation and Quality Control}
\label{app:human-annotation}
Seven authors with robotics research experience conducted the annotation following a shared annotation protocol and training by the annotation lead. Each rollout was annotated by one annotator using the complete execution video, all available camera views, and recorded robot states. The annotation lead reviewed every annotation, and cases with unresolved ambiguity were excluded.

We define the failure onset $t^*$ as the earliest observable task-relevant error in a trajectory. For prolonged stagnation, we assign $t^*$ approximately 3\,s after progress ceases. When annotating time-resampled videos (10\,fps), we map the selected frame back to the original observation timeline using its timestamp.

\subsection{Failure Types}
We classify each failed rollout by the first observed error (Table~\ref{tab:failure-lexicon}). In RoboTwin's Handover Block task, for example, a dropped block may result from premature release (\emph{Mistimed gripper}) or a loss of grip during transfer (\emph{Grasp slippage}).

\begin{figure}[!ht]
\centering
\newcommand{\transferFrame}[2]{%
  \begin{minipage}[t]{.325\linewidth}
    \centering
    % Preserve the vertical orientation of the embedded PDF frames.
    \reflectbox{#1}\par
    \vspace{2.2pt}{\footnotesize\bfseries #2\,s\par}
  \end{minipage}}
\transferFrame{\includegraphics[angle=180,width=\linewidth]{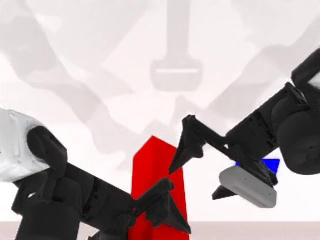}}{57.6}\hfill%
\transferFrame{\includegraphics[angle=180,width=\linewidth]{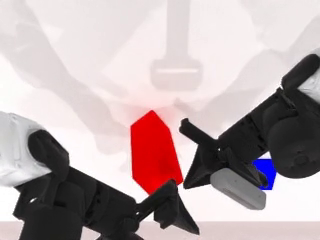}}{58.3}\hfill%
\transferFrame{\includegraphics[angle=180,width=\linewidth]{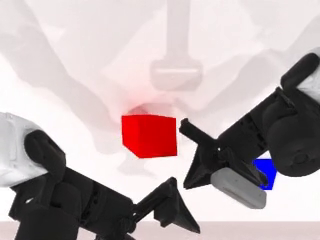}}{58.7}
\caption{\textbf{RoboTwin block handover.} The block begins to fall before the right gripper secures it.}
\label{fig:annotation-block-drop}
\end{figure}

\newpage
\subsection{Identifying the capabilities needed for recovery}
A failure type describes what went wrong. A capability describes the action needed to restore progress. For the block in Fig.~\ref{fig:annotation-block-drop}, a secure transfer requires the receiving fingers to align with the block and both arms to coordinate the release. When the block falls out of reach, the next attempt can also require substantial transport. We assign all applicable capabilities by inspecting the failure, the corrective continuation and the physical goal.

\subsection{Generating and verifying the corrective branch}
We replay the recorded prefix to the reviewed state and keep the original policy's failed continuation. From the same state, a task controller, an RL expert or a human teleoperator executes a correction and pursues the original goal. We verify both the local stage and the final task outcome (Eq.~\eqref{eq:y-record}). For example, regrasping a block restores the grasp stage. A complete reference must also place it at the intended destination.

On the first three platforms, planners or task programs control 2,990 of the 3,000 reference branches and source policies control ten. These counts describe the executing controller. Human assistance can overlap with either category. We reserve simulation state used to construct and verify references for the evaluator and give each tested method the inputs described in Appendix~\ref{app:methods}.

\subsection{Grouping related trajectories}
On the first three platforms, we add 6,000 background variants, 1,000 embodiment variants and 2,000 that change both. Together with 3,368 original failures, they yield 12,368 records. Each variant inherits its parent's failure label. We keep all aliases, corrective demonstrations and variants of a source episode in the same split. RoboDojo episodes sharing a scene layout also stay together. For each method we separate families across training, calibration, development and testing. This keeps a correction for a held-out failure out of both policy training and threshold selection.

Track~2 holds out 500 source families from training and checkpoint selection. We evaluate each original failure once per method and replay 250 of them against a second background. The overall stage success rate gives each of the 750 cases equal weight.

\clearpage
\begin{table*}[!t]
\noindent\begin{minipage}[t]{.487\linewidth}\vspace{0pt}
\centering\footnotesize
\setlength{\tabcolsep}{4pt}
\renewcommand{\arraystretch}{1.23}
\captionof{table}{\textbf{Dataset and Track~2 coverage.} The two rightmost columns count original and randomized test cases.}
\label{tab:nomination}
\label{tab:corpus-platform}
\begin{tabularx}{\linewidth}{@{}Xrrrr@{}}
\toprule
& \multicolumn{2}{c}{Corpus} & \multicolumn{2}{c}{Track~2} \\
\cmidrule(lr){2-3}\cmidrule(l){4-5}
Platform & Tasks & Records & Clean & Rand. \\
\midrule
ManiSkill & 9 & 3,579 & 186 & 93 \\
RoboTwin & 19 & 7,236 & 242 & 121 \\
RoboLab & 5 & 1,185 & 72 & 36 \\
RoboDojo & 5 & 368 & -- & -- \\
\midrule
Total & 38 & 12,368 & 500 & 250 \\
\bottomrule
\end{tabularx}
\end{minipage}\hfill%
\begin{minipage}[t]{.487\linewidth}\vspace{0pt}
\centering\footnotesize
\setlength{\tabcolsep}{4pt}
\renewcommand{\arraystretch}{1.62}
\captionof{table}{\textbf{Records by source policy.} Each count includes the original episodes and their variants.}
\label{tab:corpus-policy}
\begin{tabular*}{\linewidth}{@{\extracolsep{\fill}}lrlr@{}}
\toprule
Policy & Records & Policy & Records\\
\midrule
$\pi_0$-FAST & 2,583 & LingBot-VA & 1,355\\
$\pi_{0.5}$ & 2,188 & H-RDT & 766\\
RDT & 2,061 & Cosmos3-Edge & 342\\
FastWAM & 1,563 & OpenWAM & 74\\
X-VLA & 1,436 & \textbf{Total} & \textbf{12,368}\\
\bottomrule
\end{tabular*}
\end{minipage}\par
\bigskip\medskip
\noindent\begin{minipage}{\linewidth}
\centering\small
\setlength{\tabcolsep}{4pt}
\renewcommand{\arraystretch}{1.52}
\captionof{table}{\textbf{Failure types and observable cues.} The counts cover the full dataset, including variants. Figure~\ref{fig:dataset-composition} breaks these totals down by source-policy family.}
\label{tab:failure-lexicon}
\begin{tabularx}{\linewidth}{@{}lXr@{}}
\toprule
Failure type & Cue in the recorded execution & Records\\
\midrule
Spatial misalignment & The gripper or object misses the required contact or placement position. & 4,120\\
Stalled progress & The robot stops advancing or repeats a stage without making progress. & 3,068\\
Grasp slippage & An object moves within the grasp or slips free. & 1,804\\
Mistimed gripper & The fingers close or release at the wrong point in the motion. & 934\\
Insufficient motion & The robot stops short of the required reach, lift or insertion. & 817\\
Wrong target & The robot acts on the wrong object or moves to the wrong destination. & 511\\
Path collision & The arm or the carried object hits an obstacle along its path. & 506\\
Orientation error & The object or tool approaches with an unsuitable rotation. & 386\\
Excessive motion & The arm overshoots the required travel or contact depth. & 99\\
Bimanual coordination & One arm acts before the other has established the required support. & 78\\
Subtask misordering & The policy skips a required stage or attempts stages out of order. & 45\\
\bottomrule
\end{tabularx}
\end{minipage}\par
\bigskip\medskip
\noindent\begin{minipage}{\linewidth}
\centering\small
\setlength{\tabcolsep}{4pt}
\renewcommand{\arraystretch}{1.58}
\captionof{table}{\textbf{Recovery capabilities.} Counts refer to the 500 original Track~2 failures and to the full evaluation set after adding 250 matched backgrounds. A case can contribute to several rows.}
\label{tab:cap-guide}
\begin{tabularx}{\linewidth}{@{}lXrr@{}}
\toprule
Capability & Requirement for a successful repair & Original & All\\
\midrule
Reorientation & Rotate an object or tool for grasping, insertion or placement. & 310 & 457\\
Precise manipulation & Establish contact or align within a narrow tolerance. & 86 & 128\\
Large-range motion & Lift substantially or move across workspace regions. & 137 & 207\\
Displaced-object handling & Retrieve or stabilize an object that has fallen, shifted or tipped. & 114 & 157\\
High-level reasoning & Infer the intended target, relation or next stage. & 77 & 118\\
Bimanual coordination & Coordinate two arms to transfer, hold or constrain an object. & 40 & 61\\
Timely intervention & Act before motion of the scene closes the recovery window. & 17 & 21\\
\bottomrule
\end{tabularx}
\end{minipage}\par
\end{table*}
\clearpage

%% file: appendix/B_detection.tex
\appendixheader{%
\section{Streaming Failure Detection}
\label{app:detection-analysis}
\medskip
\noindent\begin{minipage}[t]{.485\linewidth}\vspace{0pt}
\centering\footnotesize
\setlength{\tabcolsep}{2.5pt}
\renewcommand{\arraystretch}{2.02}
\captionof{table}{\textbf{Qwen3-VL-8B-Instruct.} TP and FP count alarms on 750 failed and 750 successful rollouts, respectively. Each query uses up to 15 frames.}
\label{tab:qwen-offline-streaming}
\begin{tabular*}{\linewidth}{@{\extracolsep{\fill}}lrrr@{}}
\toprule
Decision rule & TP & FP & bACC (\%) \\
\midrule
Full video & 451 & 240 & 64.07 \\
Prefix, first positive & 632 & 556 & 55.07 \\
Prefix, two consecutive positives & 555 & 430 & 58.33 \\
\bottomrule
\end{tabular*}
\end{minipage}\hfill%
\begin{minipage}[t]{.485\linewidth}\vspace{0pt}
\centering\footnotesize
\setlength{\tabcolsep}{2pt}
\renewcommand{\arraystretch}{1.10}
\captionof{table}{\textbf{TWA sensitivity across 25 monitors.} Rank shifts are relative to the default setting (bold). FA/miss is the cost of a false alarm relative to a miss.}
\label{tab:twa-sensitivity}
\begin{tabular*}{\linewidth}{@{\extracolsep{\fill}}rrcrcrr@{}}
\toprule
$\lambda$ & $\tau$ (s) & FA/miss & Kendall $\tau_b$ & Same top 4 & \multicolumn{2}{c}{Max. shift} \\
\cmidrule(l){6-7}
 & & & & & Top 10 & All \\
\midrule
0.20 & 15 & 1\,:\,4 & 0.90 & Yes & 2 & 4 \\
\textbf{0.25} & \textbf{15} & 1\,:\,3 & 1.00 & Yes & 0 & 0 \\
1/3 & 15 & 1\,:\,2 & 0.83 & Yes & 2 & 5 \\
0.25 & 10 & 1\,:\,3 & 0.92 & Yes & 1 & 4 \\
0.25 & 20 & 1\,:\,3 & 0.95 & Yes & 1 & 2 \\
\bottomrule
\end{tabular*}
\end{minipage}\par
\bigskip
\noindent\begin{minipage}{\linewidth}
\centering\footnotesize
\setlength{\tabcolsep}{4pt}
\renewcommand{\arraystretch}{1.015}
\captionof{table}{\textbf{Alarm timing and out-of-distribution generalization.} $W_{10}$ is the percentage of failed rollouts with a first alarm within $\pm10$\,s of onset. The paired subset comprises 250 failures and 250 successes. $\Delta$ is the change in TWA after background randomization. FS denotes FailSafe.}
\label{tab:detector-paired}
\begin{tabular*}{\linewidth}{@{\extracolsep{\fill}}lrrrrrr@{}}
\toprule
 & \multicolumn{3}{c}{All 1,500 trajectories (\%)} & \multicolumn{3}{c}{500 matched pairs (TWA)} \\
\cmidrule(lr){2-4}\cmidrule(lr){5-7}
Monitor & Recall & FPR & $W_{10}$ & Clean & Rand. & $\Delta$ \\
\midrule
Hide-and-Seek & 69.60 & 23.73 & 39.20 & 54.45 & 52.05 & -2.40 \\
FailureSpot & 54.13 & 20.67 & 31.60 & 45.75 & 46.40 & +0.64 \\
ActProbe & 54.53 & 14.40 & 23.60 & 43.34 & 43.34 & +0.00 \\
FIPER & 55.73 & 26.13 & 26.13 & 43.72 & 43.11 & -0.60 \\
SAFE-MLP & 46.80 & 9.47 & 14.27 & 39.82 & 37.08 & -2.73 \\
SAFE-LSTM & 33.20 & 8.93 & 17.87 & 39.09 & 37.99 & -1.10 \\
STAC & 49.60 & 8.40 & 14.13 & 36.62 & 37.51 & +0.89 \\
STAC-Single & 36.13 & 16.13 & 16.53 & 37.22 & 35.84 & -1.37 \\
LogpZO & 52.53 & 40.40 & 18.53 & 38.59 & 28.27 & -10.32 \\
\midrule
LLaVA-OV-7B FS & 94.80 & 39.20 & 71.33 & 75.18 & 66.79 & -8.39 \\
Qwen3.5-0.8B FS & 93.87 & 40.53 & 69.07 & 70.40 & 67.55 & -2.85 \\
Qwen3.5-4B FS & 94.93 & 47.07 & 70.80 & 73.51 & 63.64 & -9.87 \\
Robo-Dopamine & 95.07 & 44.53 & 50.40 & 61.42 & 59.37 & -2.05 \\
RoboMeter & 98.40 & 58.40 & 50.27 & 59.30 & 58.19 & -1.11 \\
Qwen3.5-0.8B Base & 78.93 & 62.53 & 39.87 & 45.86 & 47.07 & +1.21 \\
Qwen3-VL-4B & 82.53 & 62.80 & 37.60 & 46.94 & 43.27 & -3.66 \\
Qwen3.5-4B Base & 51.20 & 41.73 & 33.33 & 41.21 & 43.54 & +2.33 \\
\midrule
Gemini 3.8 Flash (prefix) & 98.00 & 44.27 & 62.13 & 66.77 & 65.31 & -1.46 \\
GPT 6.1 Sol (prefix) & 80.53 & 9.87 & 45.60 & 60.16 & 60.80 & +0.64 \\
GPT-6 Astra (prefix) & 79.20 & 10.27 & 40.80 & 60.18 & 56.21 & -3.97 \\
DeepSeek V4.1 Flash (prefix) & 73.87 & 14.00 & 35.47 & 51.85 & 52.04 & +0.19 \\
GPT 6.1 Sol (window) & 99.60 & 89.33 & 53.07 & 51.90 & 47.57 & -4.33 \\
GPT-6 Astra (window) & 99.33 & 88.67 & 50.80 & 50.47 & 47.54 & -2.94 \\
Gemini 3.8 Flash (window) & 100.00 & 99.20 & 43.33 & 43.30 & 41.09 & -2.20 \\
DeepSeek V4.1 Flash (window) & 100.00 & 96.40 & 34.40 & 39.59 & 39.27 & -0.32 \\
\bottomrule
\end{tabular*}
\end{minipage}\par%
}

\subsection{Monitor Calibration}
We train SAFE-MLP and SAFE-LSTM~\cite{safe}, Hide-and-Seek~\cite{hideandseek}, ActProbe~\cite{actprobe}, and FailureSpot~\cite{failurespot} separately for each source policy. We calibrate STAC~\cite{stac}, LogpZO~\cite{faildetect}, and FIPER~\cite{fiper} per task when at least 19 successful rollouts are available and per policy otherwise.

\subsection{Streaming Detection}
Qwen3-VL-8B raises 126 fewer false alarms but misses 77 more failures when we require two consecutive positive predictions (Table~\ref{tab:qwen-offline-streaming}).

\newpage
\subsection{Alarm Timing and OOD Generalization}
Robo-Dopamine and LLaVA-OV-7B FailSafe each detect about 95\% of failures. Their first alarms fall within 10\,s of onset for 50.4\% and 71.3\% of failures, respectively (Table~\ref{tab:detector-paired}).

On the 500 paired trajectories, background randomization reverses the ranking of the Qwen3.5 FailSafe models. TWA drops by 9.87 points for the 4B model and by 2.85 for the 0.8B model.

% This table and the opening of Appendix C share a page.
\newcommand{\rgExternalDetection}{%
\noindent\begin{minipage}{\linewidth}
\captionof{table}{\textbf{Streaming detection on external benchmarks (TWA, \%).} BotFails includes 34 failures in 50 test episodes and FailureSlot+ includes 250 in 500.}
\label{tab:external-detection}
\noindent\begin{minipage}[t]{.485\linewidth}
\centering\footnotesize
\setlength{\tabcolsep}{4pt}
\renewcommand{\arraystretch}{1.22}
\begin{tabular*}{\linewidth}{@{\extracolsep{\fill}}lrr@{}}
\toprule
Monitor & BotFails & FailureSlot+ \\
\midrule
Hide-and-Seek & 72.07 & 97.00 \\
SAFE-MLP & 49.47 & 96.18 \\
SAFE-LSTM & 45.04 & 96.15 \\
LogpZO & 50.72 & 42.55 \\
Qwen3.5-4B FailSafe & 70.89 & 80.07 \\
Qwen3.5-0.8B FailSafe & 64.08 & 76.49 \\
PRM-as-a-Judge~\cite{prmasajudge} & 61.10 & 62.23 \\
\bottomrule
\end{tabular*}
\end{minipage}\hfill
\begin{minipage}[t]{.485\linewidth}
\centering\footnotesize
\setlength{\tabcolsep}{4pt}
\renewcommand{\arraystretch}{1.22}
\begin{tabular*}{\linewidth}{@{\extracolsep{\fill}}lrr@{}}
\toprule
Monitor & BotFails & FailureSlot+ \\
\midrule
RoboMeter & 53.58 & 65.51 \\
Qwen3-VL-4B & 31.60 & 25.00 \\
Qwen3.5-4B Base & 31.22 & 25.00 \\
Qwen3.5-0.8B Base & 19.79 & 29.64 \\
DeepSeek V4.1 Flash & 35.75 & 69.49 \\
Gemini 3.8 Flash & 35.74 & 72.11 \\
GPT 6.1 Sol & 36.57 & 77.05 \\
\bottomrule
\end{tabular*}
\end{minipage}\par
\end{minipage}\par%

\medskip
\noindent\begin{minipage}[t]{.487\linewidth}
\subsection{External Benchmarks}
On BotFails~\cite{botfails} and FailureSlot+~\cite{roboretry}, we substitute frozen SigLIP features for policy features in Hide-and-Seek, SAFE, and LogpZO. The Qwen adapters and API monitors take non-overlapping windows of 15 frames from one camera.
\end{minipage}\hfill%
\begin{minipage}[t]{.487\linewidth}
\vspace*{14pt}\par
All three API monitors flag every BotFails episode (Table~\ref{tab:external-detection}), yielding 100\% recall and 50\% bACC. On FailureSlot+, the initial frames already distinguish some outcomes, which can inflate episode accuracy.
\end{minipage}\par
\medskip
}

%% file: appendix/C_recovery.tex
\appendixheader{%
\rgExternalDetection
\section{Recovery from a Shared Failure State}
\label{app:methods}
}

\subsection{State Replay}
\label{app:infra}
On ManiSkill, we reconstruct the failure state by replaying the recorded actions from the original seed. For Recovery-SFT on RoboTwin, we replay the joint position and velocity targets. In RoboLab's \emph{Banana then Rubik's Cube} task, we also restore the time each object first entered the bin, since the final poses alone do not determine the order of placement.

\subsection{Information and Control Available to Each Method}

\paragraph{Source continuation and Retract-and-Retry}
On RoboTwin, we query the OpenPI policies for a fresh action chunk at the failure state or, for Retract-and-Retry, after retraction.

\paragraph{Recovery-SFT}
We train Recovery-SFT on corrective trajectories using the original task instruction and observations, without an explicit stage goal. The RoboLab demonstrations include corrections obtained by inverse kinematics.

\paragraph{Phoenix and FailSafe}
Phoenix~\cite{phoenix} uses weak supervision for motion prediction and correction on ManiSkill. We train FailSafe~\cite{failsafe} on 22,685 samples from 1,288 corrective trajectories.

\newpage
\paragraph{Agents with motion tools}
GPT-6 Astra~\cite{gpt6astra} uses calibrated RGB views, proprioception, and RoboProbe motion tools~\cite{roboprobe}. AgentChord~\cite{agentchord} generates motion programs from RGB-D observations, camera geometry, and segmentation masks. Some RoboTwin and RoboLab prompts include the annotated stage goal. Neither agent receives ground-truth object poses or task success predicates.

\begin{figure}[!h]
\centering
\includegraphics[width=\columnwidth]{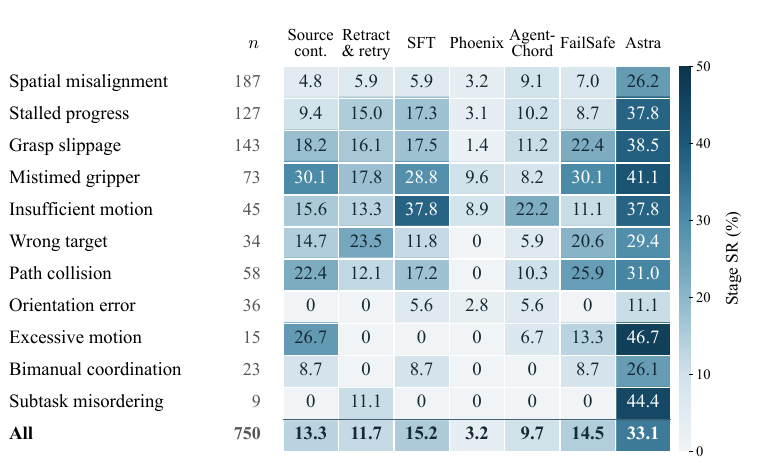}
\caption{\textbf{Stage recovery by failure type.} $n$ denotes the number of test cases per failure type. Astra's results use the trials with physics paused during inference.}
\label{fig:stage-by-failure}
\end{figure}

%% file: appendix/D_decisions.tex
\appendixheader{%
\section{From an Alarm to a Completed Task}
\label{app:results}
\smallskip
\noindent\begin{minipage}{\linewidth}
\centering\footnotesize
\setlength{\aboverulesep}{.22ex}\setlength{\belowrulesep}{.28ex}
\setlength{\tabcolsep}{4pt}
\renewcommand{\arraystretch}{1.0}
\captionof{table}{\textbf{Recovery-SFT with three failure monitors on RoboLab.} Without intervention, the source policy completes 28 of 60 trials.}
\label{tab:triggers}
\begin{tabular*}{\linewidth}{@{\extracolsep{\fill}}lrrrrrrr@{}}
\toprule
& & & \multicolumn{2}{c}{Takeovers by OFF outcome} & & & \\
\cmidrule(lr){4-5}
Trigger & Alarms & Takeovers & Failure & Success & Rescued & Harmed & ON successes \\
\midrule
LLaVA-OV FailSafe & 0 & 0 & 0 & 0 & 0 & 0 & 28 \\
GPT~6.1~Sol (prefix) & 25 & 20 & 20 & 0 & 0 & 0 & 28 \\
BGR & 9 & 9 & 7 & 2 & 1 & 0 & 29 \\
\bottomrule
\end{tabular*}
\end{minipage}\par
\medskip
\noindent\begin{minipage}{\linewidth}
\centering\footnotesize
\setlength{\aboverulesep}{.22ex}\setlength{\belowrulesep}{.28ex}
\setlength{\tabcolsep}{4pt}
\renewcommand{\arraystretch}{1.0}
\captionof{table}{\textbf{Recovery-SFT by takeover time relative to failure onset.} S and T denote stage repairs and task completions. The ManiSkill checkpoint differs from that in Track~2. Stage counts at $-2$\,s include manual review.}
\label{tab:sft-offset-platform}
\setlength{\tabcolsep}{2.85pt}%
\begin{tabular*}{\linewidth}{@{\extracolsep{\fill}}lr*{7}{rr}@{}}
\toprule
Platform & $N$ & \multicolumn{2}{c}{$-2$\,s} & \multicolumn{2}{c}{$-1$\,s} & \multicolumn{2}{c}{$-0.5$\,s} & \multicolumn{2}{c}{Onset} & \multicolumn{2}{c}{$+0.5$\,s} & \multicolumn{2}{c}{$+1$\,s} & \multicolumn{2}{c}{$+2$\,s} \\
\cmidrule(lr){3-4}\cmidrule(lr){5-6}\cmidrule(lr){7-8}\cmidrule(lr){9-10}\cmidrule(lr){11-12}\cmidrule(lr){13-14}\cmidrule(lr){15-16}
 &  & S & T & S & T & S & T & S & T & S & T & S & T & S & T \\
\midrule
ManiSkill & 94 & 3 & 3 & 4 & 4 & 6 & 4 & 6 & 5 & 7 & 4 & 8 & 4 & 6 & 4 \\
RoboTwin & 162 & 21 & 24 & 27 & 23 & 31 & 25 & 26 & 27 & 25 & 22 & 28 & 19 & 29 & 22 \\
RoboLab & 44 & 16 & 4 & 11 & 4 & 16 & 3 & 16 & 5 & 14 & 3 & 11 & 1 & 10 & 4 \\
\midrule
Pooled & 300 & 40 & 31 & 42 & 31 & 53 & 32 & 48 & 37 & 46 & 29 & 47 & 24 & 45 & 30 \\
\bottomrule
\end{tabular*}
\end{minipage}\par
\medskip
\noindent\begin{minipage}{\linewidth}
\centering\footnotesize
\setlength{\aboverulesep}{.22ex}\setlength{\belowrulesep}{.28ex}
\setlength{\tabcolsep}{4pt}
\renewcommand{\arraystretch}{1.0}
\captionof{table}{\textbf{Astra by takeover time relative to failure onset.} We report successful repairs over three trials per trajectory at each offset.}
\label{tab:astra-offset-platform}
\begin{tabular*}{\linewidth}{@{\extracolsep{\fill}}lrrrrrrr@{}}
\toprule
Platform & Trajectories & $-1$\,s & $-0.5$\,s & Onset & $+0.5$\,s & $+1$\,s & $+3$\,s \\
\midrule
ManiSkill & 35 & 8/105 & 7/105 & 10/105 & 8/105 & 8/105 & 6/105 \\
RoboTwin & 15 & 11/45 & 10/45 & 10/45 & 10/45 & 8/45 & 6/45 \\
\midrule
Pooled & 50 & 19/150 & 17/150 & 20/150 & 18/150 & 16/150 & 12/150 \\
\bottomrule
\end{tabular*}
\end{minipage}\par
\smallskip
\noindent\begin{minipage}{\linewidth}
\centering
\includegraphics[width=.79\linewidth]{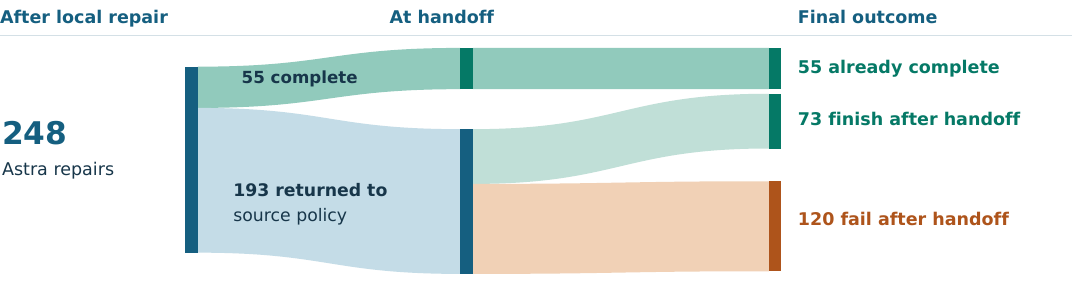}
\captionof{figure}{\textbf{Task completion after local repair by Astra.} After handoff, the source policy completes 11 of 66 tasks on ManiSkill, 40 of 82 on RoboTwin, and 22 of 45 on RoboLab.}
\label{fig:astra-resumption}
\end{minipage}\par%
}

\subsection{Choice of Failure Monitor}
Of the 25 alarms raised by GPT~6.1~Sol, five arrive too late for intervention (Table~\ref{tab:triggers}). All 20 takeovers occur on runs that would otherwise fail. Recovery-SFT rescues none of them, including the 11 for which it has the full recovery budget.

The only rescue occurs on \emph{Banana then Rubik's Cube}. From the same initial state, Recovery-SFT completes the task when triggered by BGR but fails when triggered by GPT~6.1~Sol.

\subsection{Repeated Interventions}
On ManiSkill, allowing BGR to trigger Recovery-SFT up to three times instead of once changes the outcome in only three of 82 trials. In all three, the robot completes \emph{Push Cube} with one intervention but fails after a second.

\newpage
\subsection{Takeover Timing and Task Completion}
We vary the takeover time relative to the annotated failure onset $t^*$, pausing physics during inference (Tables~\ref{tab:sft-offset-platform} and~\ref{tab:astra-offset-platform}). Recovery-SFT retains control until the trial ends.

When Recovery-SFT takes over at $t^*$, it achieves 48 local repairs and 37 task completions. Only 22 of the 300 trials satisfy both criteria.

\subsection{Task Completion after Handoff}
\label{app:online-results}
In this experiment, time spent on recovery does not reduce the source policy's remaining budget. After an AgentChord repair, the source policy completes seven of the 53 tasks that still require action.

Of the 29 cases repaired by both Astra and AgentChord, 21 require further execution after either repair. In 17 of these 21 cases, neither repair leads to task completion.

%% file: appendix/E_hardware.tex
\appendixheader{%
\section{Physical-Robot Experiments}
\label{app:real-robot}
\medskip
\noindent\begin{minipage}{\linewidth}
\centering\small
\setlength{\tabcolsep}{4pt}
\renewcommand{\arraystretch}{1.13}
\captionof{table}{\textbf{Task instructions and performance of $\pi_{0.5}$ on the Franka robots.}}
\label{tab:real-tasks}
\begin{tabularx}{\textwidth}{@{}llXrr@{}}
\toprule
ID & Task & Policy instruction & \shortstack{Task completion\\(nominal start)} & \shortstack{Stage recovery\\(failure state)} \\
\midrule
S1 & Pour juice & Pour the juice from the red cup into the glass. & 34/50 & 5/15 \\
S2 & Press button & Press the red button. / Press the green button. & 21/50 & 10/15 \\
S3 & Stack cups & Stack the red cup on the blue cup. & 31/50 & 2/15 \\
S4 & Move puff plate & Place the plate with the cake on the white area. & 15/50 & 0/15 \\
\midrule
D1 & Bottle handoff & Pick the bottle up and put it into the cardboard box. & 6/50 & 5/15 \\
D2 & Arrange flowers & Insert the flower into the bigger vase. & 9/50 & 5/15 \\
D3 & Lift pot & Lift the pot on the table. & 3/25 & 0/15 \\
D4 & Bag tennis ball & Pick up the tennis on the table and put it into the bag. & 19/25 & 0/15 \\
\bottomrule
\end{tabularx}
\end{minipage}\par
\bigskip
\noindent\begin{minipage}{\linewidth}
\centering\footnotesize
\setlength{\tabcolsep}{4pt}
\renewcommand{\arraystretch}{1.14}
\captionof{table}{\textbf{Stage recovery by failure condition.} Each single-arm (S) and dual-arm (D) task has 15 trials per method.}
\label{tab:real-failure-conditions}
\begin{tabularx}{\textwidth}{@{}ll>{\raggedright\arraybackslash}Xrr@{}}
\toprule
ID & Failure condition & Required capabilities & Source cont. & Astra \\
\midrule
S1 & Cup bumped out of alignment & Precise manipulation & 1/5 & 3/5 \\
S1 & Pouring direction misaligned & Reorientation & 4/10 & 6/10 \\
S2 & Insufficient pressing depth & Precise manipulation & 4/5 & 5/5 \\
S2 & Off-center press & Precise manipulation & 6/10 & 6/10 \\
S3 & Grasp misalignment & Precise manipulation & 2/5 & 4/5 \\
S3 & Cup dropped & Displaced-object handling & 0/5 & 3/5 \\
S3 & Cup tipped over & Displaced-object handling, reorientation & 0/5 & 3/5 \\
S4 & Plate tilted during placement & Displaced-object handling, reorientation & 0/5 & 3/5 \\
S4 & Missed the plate rim & Precise manipulation & 0/5 & 1/5 \\
S4 & Puff rolled away & Displaced-object handling, large-range motion, high-level reasoning & 0/5 & 2/5 \\
\midrule
D1 & Misaligned bottle handoff & Bimanual coordination, precise manipulation & 5/10 & 0/10 \\
D1 & Collision with the box & Displaced-object handling & 0/5 & 0/5 \\
D2 & Disturbed object & Displaced-object handling, reorientation & 5/10 & 2/10 \\
D2 & Misaligned insertion & Precise manipulation, bimanual coordination & 0/5 & 1/5 \\
D3 & Coordinated two-arm lift & Bimanual coordination & 0/15 & 13/15 \\
D4 & Tennis ball in motion & Timely intervention & 0/15 & 0/15 \\
\bottomrule
\end{tabularx}
\end{minipage}\par%
}

\subsection{Hardware and Source Policies}
On the single-arm Franka, we use a dedicated $\pi_{0.5}$ policy for pouring and a shared policy for the other three tasks (Table~\ref{tab:real-tasks}). Both run at 15\,Hz using two external cameras and one wrist camera. All four dual-arm tasks share a single $\pi_{0.5}$ policy running at 10\,Hz with one external camera and one camera on each wrist.

For each reset, an operator selects a frame from a failed rollout and restores the recorded joint positions and gripper openings. The selected frame need not coincide with the annotated failure onset $t^*$.

\newpage
\subsection{Recovery Protocol and Scoring}
For each failure condition in Table~\ref{tab:real-failure-conditions}, we either resume $\pi_{0.5}$ with the original instruction or let Astra attempt recovery using three calibrated camera views. On the single-arm Franka, Astra can complete the task or return control to $\pi_{0.5}$ after a local repair.

Human reviewers assess stage recovery and task completion separately. In Fig.~\ref{fig:real-timing}(c), for example, the reviewers mark the flower placement as a failure despite Astra's success signal.

\appendixheader{%
\input{fig/physical-handoff}}

\subsection{Bimanual Coordination and Reaction Time}
\label{app:real-task-results}

\paragraph{Coordination}
Astra repairs 13 of 15 pot lifts but no bottle transfers. Continuation repairs no lifts and five transfers. Lifting the pot requires simultaneous motion. Transferring the bottle requires one gripper to secure it before the other releases it. A single bimanual score obscures this reversal.

\paragraph{Reaction time}
The source completes 19 of 25 nominal tennis trials, the highest success rate among the four dual-arm tasks (Table~\ref{tab:real-tasks}). Once the ball is in motion, both methods fail in all 15 attempts. In Fig.~\ref{fig:real-timing}(d) it leaves reach in 0.6\,s. On the 21 time-sensitive simulation cases Astra likewise repairs none with physics running, compared with eight if the scene waits.

\begin{table}[ht]
\centering\footnotesize
\setlength{\tabcolsep}{2.8pt}
\renewcommand{\arraystretch}{1.04}
\caption{\textbf{Hardware monitoring.} We average single-arm and dual-arm scores equally. TWA, bACC, and recall are percentages. MAE measures onset error in seconds on detected failures.}
\label{tab:real-detection}
\begin{tabular*}{\linewidth}{@{\extracolsep{\fill}}lrrrr@{}}
\toprule
Monitor & $\mathrm{TWA}$ & bACC & Recall & MAE \\
\midrule
Qwen3.5-0.8B FailSafe & 64.95 & 66.43 & 78.15 & 4.64 \\
Qwen3.5-4B FailSafe & 63.81 & 66.31 & 76.30 & 5.06 \\
LLaVA-OV-7B FailSafe & 56.61 & 59.57 & 64.44 & 3.94 \\
SAFE-MLP & 55.49 & 73.90 & 55.19 & 7.67 \\
Robo-Dopamine & 55.22 & 52.06 & 98.33 & 9.19 \\
Hide-and-Seek & 53.60 & 69.74 & 53.33 & 8.04 \\
SAFE-LSTM & 50.92 & 65.79 & 55.37 & 9.21 \\
LogpZO & 50.30 & 62.20 & 70.37 & 10.50 \\
RoboMeter & 43.62 & 50.00 & 100.00 & 13.74 \\
FailureSpot & 42.78 & 60.42 & 36.30 & 11.40 \\
ActProbe & 35.29 & 62.65 & 35.93 & 15.45 \\
STAC-Single & 31.06 & 56.09 & 17.96 & 11.66 \\
\bottomrule
\end{tabular*}
\end{table}

\newpage
\subsection{Which rankings transfer from simulation?}
We evaluate 12 monitors on 61 single-arm and 39 dual-arm rollouts, including 31 and 12 successful executions, respectively. The evaluation includes validation episodes. STAC-Single uses recorded action chunks. Although SAFE-MLP achieves the highest bACC, it trails Qwen3.5-0.8B FailSafe by 9.46 TWA points (Table~\ref{tab:real-detection}).

The Spearman correlation between simulated and physical monitor rankings increases from 0.699 to 0.755 when restricting the simulation results to the same source-policy family, $\pi_{0.5}$ (Table~\ref{tab:sim-real-correlation}).

\begin{table}[ht]
\centering\footnotesize
\setlength{\tabcolsep}{3.5pt}
\renewcommand{\arraystretch}{1.23}
\caption{\textbf{Monitor rank agreement.} Spearman correlation of TWA rankings for 12 monitors. The combined ranking weights both arm setups equally.}
\label{tab:sim-real-correlation}
\begin{tabular*}{\linewidth}{@{\extracolsep{\fill}}lrr@{}}
\toprule
Hardware rollouts & Sim.\ $\pi_{0.5}$ (253) & All clean (1,000) \\
\midrule
Single arm (61) & 0.566 & 0.552 \\
Dual arm (39) & 0.608 & 0.601 \\
Equal-arm mean (100) & 0.755 & 0.699 \\
\bottomrule
\end{tabular*}
\end{table}

For Astra, we pool trials within each task and average tasks equally for each capability. With physics running during inference for timely intervention, we obtain Spearman $\rho=0.775$ across the seven capabilities (Fig.~\ref{fig:real-radar}). The capability groups overlap. The same five trials in which the puff rolls away contribute to both large-range motion and high-level reasoning.

%% file: fig/physical-handoff.tex
\noindent\begin{minipage}{\textwidth}
\centering
\newlength{\rgFrameWidth}
\setlength{\rgFrameWidth}{.222\linewidth}
\newcommand{\rgPhase}[1]{\makebox[\rgFrameWidth]{\textbf{#1}}}
\newcommand{\rgSingleFrame}[2]{%
  \begin{tikzpicture}[x=\rgFrameWidth,y=\rgFrameWidth,baseline=(current bounding box.center)]
  \path[use as bounding box] (0,0) rectangle (1,.625);
  \clip (0,0) rectangle (1,.625);
  \node[anchor=south west,inner sep=0pt,outer sep=0pt] at ({-1.025*(#2-1)},-.003)
    {#1};
  \end{tikzpicture}}
\newcommand{\rgFlowerFrame}[1]{\raisebox{-.5\height}{#1}}
\newcommand{\rgID}[2]{\shortstack[l]{\textbf{#1}\\#2}}
\newcommand{\rgTime}[2]{\makebox[\rgFrameWidth]{\textbf{#1\,s}\quad #2}}
\small
\setlength{\tabcolsep}{0pt}
\begin{tabular*}{\linewidth}{@{\extracolsep{\fill}}lcccc@{}}
&\rgPhase{Failure state}&\rgPhase{Astra repair}&\rgPhase{Handoff to $\pi_{0.5}$}&\rgPhase{Task outcome}\\[3pt]
\rgID{S3}{Cups}&\rgSingleFrame{\includegraphics[width=4.075\rgFrameWidth]{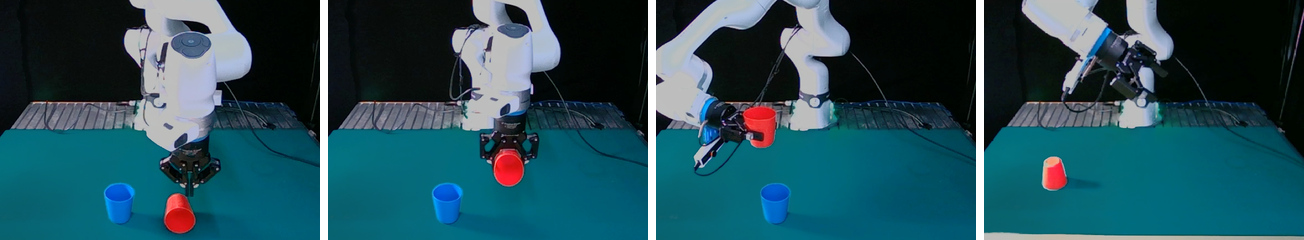}}{1}&\rgSingleFrame{\includegraphics[width=4.075\rgFrameWidth]{fig/recovery-single-cup.jpg}}{2}&\rgSingleFrame{\includegraphics[width=4.075\rgFrameWidth]{fig/recovery-single-cup.jpg}}{3}&\rgSingleFrame{\includegraphics[width=4.075\rgFrameWidth]{fig/recovery-single-cup.jpg}}{4}\\[1pt]
&\rgTime{0}{Cup tipped}&\rgTime{200}{Regrasp}&\rgTime{528}{Cup held}&\rgTime{564}{Stack failed}\\[4pt]
\rgID{S4}{Plate}&\rgSingleFrame{\includegraphics[width=4.075\rgFrameWidth]{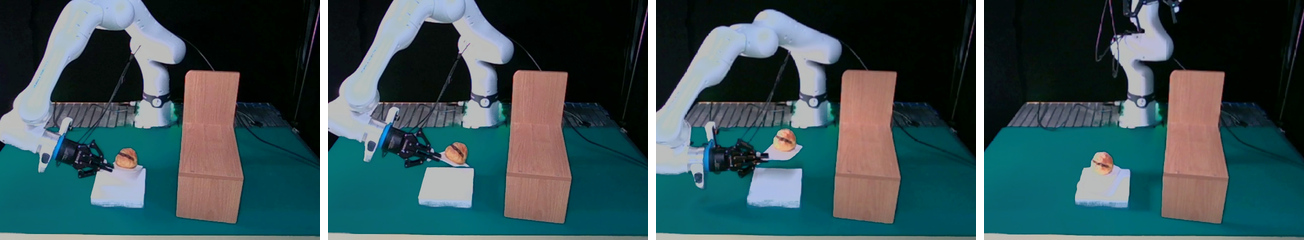}}{1}&\rgSingleFrame{\includegraphics[width=4.075\rgFrameWidth]{fig/recovery-single-puff.jpg}}{2}&\rgSingleFrame{\includegraphics[width=4.075\rgFrameWidth]{fig/recovery-single-puff.jpg}}{3}&\rgSingleFrame{\includegraphics[width=4.075\rgFrameWidth]{fig/recovery-single-puff.jpg}}{4}\\[1pt]
&\rgTime{0}{Plate tilted}&\rgTime{31}{Regrasp}&\rgTime{77}{Plate held}&\rgTime{93}{Plate placed}\\[4pt]
\rgID{D2}{Flowers}&\rgFlowerFrame{\includegraphics[width=\rgFrameWidth]{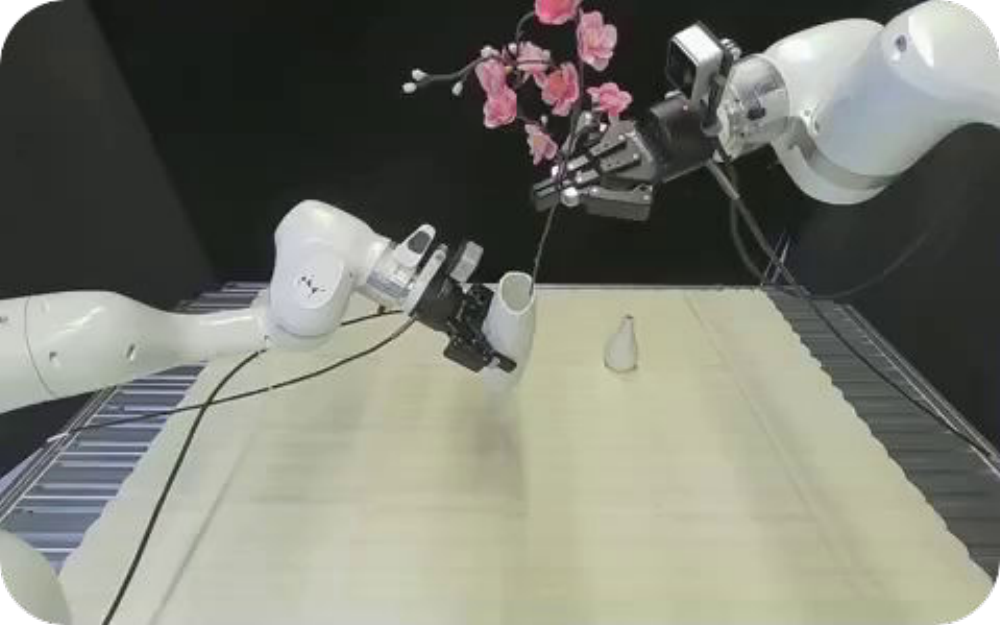}}&\rgFlowerFrame{\includegraphics[width=\rgFrameWidth]{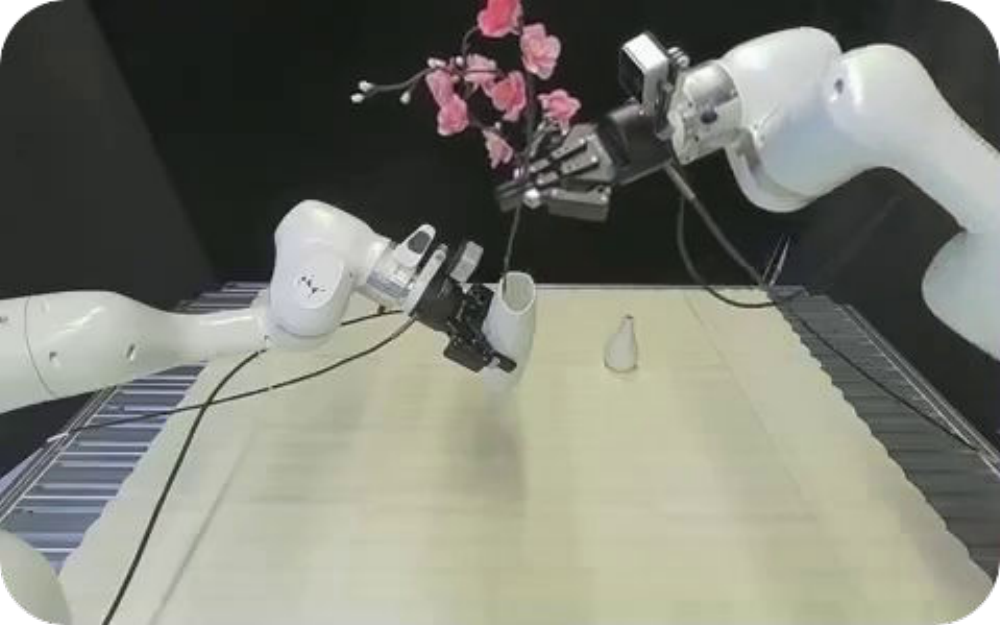}}&\rgFlowerFrame{\includegraphics[width=\rgFrameWidth]{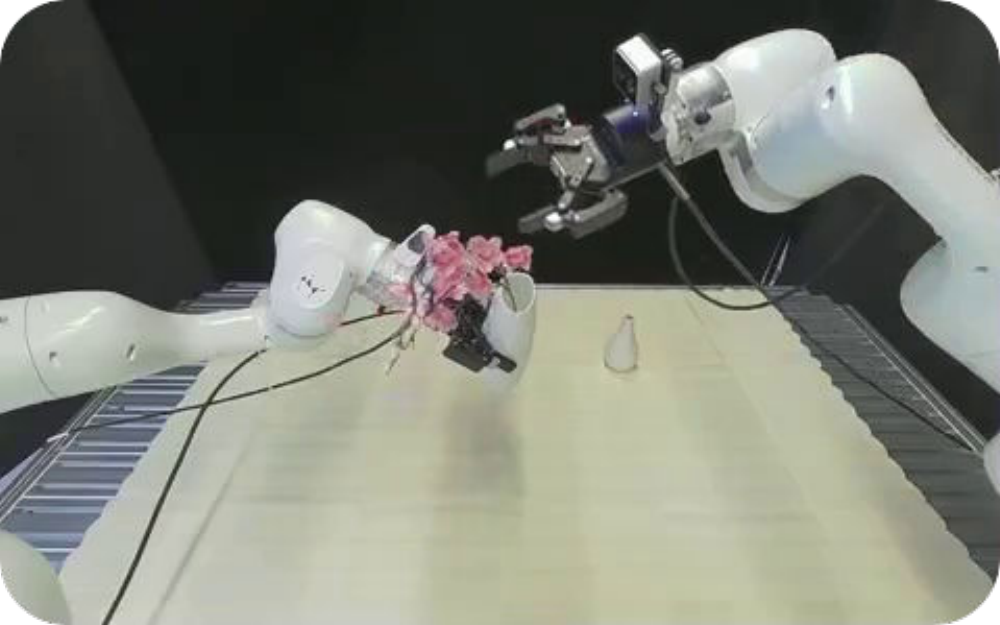}}&\rgFlowerFrame{\includegraphics[width=\rgFrameWidth]{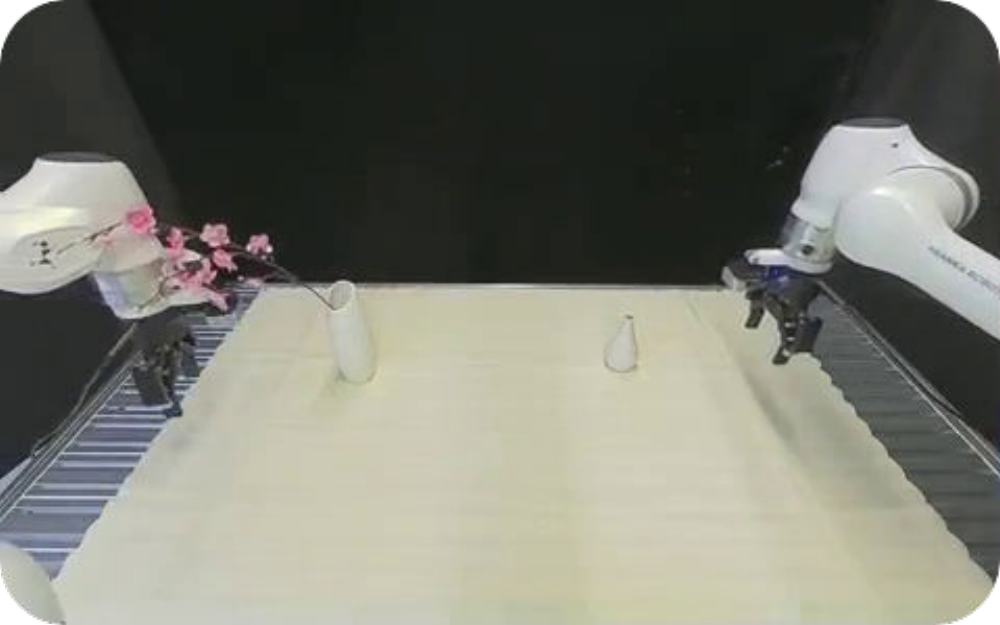}}\\[1pt]
&\rgTime{0}{Misalignment}&\rgTime{2}{Realign}&\rgTime{20}{Control returned}&\rgTime{52}{Task completed}\\
\end{tabular*}

\captionof{figure}{\textbf{Three physical handoffs after local repair.} Astra returns control with the cup or plate in the gripper. The source places the plate on target but fails to stack the cups. In the dual-arm trial the source completes the flower arrangement after realignment. Times are relative to the first frame in each row.}
\label{fig:physical-handoff}
\end{minipage}\par

%% file: appendix/F_tasks.tex
\appendixheader{%
\section{Simulation Tasks and Source Policies}
\label{app:platforms}
\medskip
\noindent\begin{minipage}{\linewidth}
\centering\small
\setlength{\tabcolsep}{4pt}
\renewcommand{\arraystretch}{1.35}
\captionof{table}{\textbf{Source policies in the four simulators.} Step identifies the checkpoint. Predict and Execute give the number of actions per query. For $\pi_0$-FAST-DROID, we execute ten actions during data collection and five during recovery. Dashes indicate unavailable or inapplicable settings.}
\label{tab:source-setup}
\begin{tabularx}{\textwidth}{@{}llrrr>{\raggedright\arraybackslash}X@{}}
\toprule
Platform & Source policy & Step & Predict & Execute & Configuration \\
\midrule
ManiSkill & $\pi_{0.5}$~\cite{pi05} & 25,000 & 10 & 5 & OpenPI base \\
 & $\pi_0$-FAST~\cite{fast} & 10,000 & 10 & 5 & OpenPI base \\
 & RDT~\cite{rdt} & 30,000 & 64 & 5 & RDT-1B \\
 & FastWAM~\cite{fastwam} & 20,000 & -- & 5 & $128\times128$ renders \\
 & LingBot-VA~\cite{lingbotva} & 10,000 & 16 & 16 & Ten-task fine-tuning \\
\midrule
RoboTwin & $\pi_{0.5}$ & 29,999 & 50 & 5 & \href{https://huggingface.co/datasets/TianxingChen/RoboTwin2.0/tree/main/cotrain_ckpt/Pi_05}{Official release} \\
 & $\pi_0$-FAST & 29,999 & 10 & -- & Joint deltas, absolute gripper targets \\
 & X-VLA~\cite{xvla} & -- & 30 & 30 & \texttt{2toINF/X-VLA-RoboTwin2} \\
 & RDT & 5,000 & 64 & 8 & Two frames per view, three cameras \\
 & FastWAM & -- & 32 & 24 & \nolinkurl{robotwin_uncond_3cam_384} \\
 & LingBot-VA & -- & 32 & 32 & Released RoboTwin checkpoint \\
 & H-RDT~\cite{hrdt} & 50,000 & 16 & 16 & Dual Franka \\
\midrule
RoboLab & $\pi_{0.5}$-DROID & -- & 15 & 8 & \nolinkurl{pi05_droid_jointpos} \\
 & $\pi_0$-FAST-DROID & -- & 10 & 10 / 5 & \nolinkurl{pi0_fast_droid_jointpos} \\
 & Cosmos3-Edge~\cite{cosmos3edge} & -- & 32 & 32 & 4B DROID checkpoint \\
\midrule
RoboDojo & $\pi_{0.5}$ & 59,999 & -- & -- & Joint control (14 dimensions) \\
 & X-VLA & 100,000 & -- & -- & End-effector control \\
 & LingBot-VA & 5,000 & -- & -- & Joint control, closed loop \\
 & H-RDT & 90,000 & -- & -- & Joint control, $384\times384$ DINO-SigLIP \\
 & FastWAM & 20,000 & -- & 24 & Joint control \\
 & OpenWAM~\cite{openwam} & 60,000 & -- & -- & End-effector control \\
\bottomrule
\end{tabularx}
\end{minipage}\par%
}

\subsection{Checkpoints and Action Horizons}
Table~\ref{tab:source-setup} summarizes the source policies and their action horizons across the four simulators. On RoboTwin, $\pi_{0.5}$ predicts 50 actions per query but executes only five before replanning, whereas X-VLA executes all 30 predicted actions.

\subsection{Observations, training data and control}

\paragraph{ManiSkill}
We replay and export 9,004 of 9,618 \href{https://huggingface.co/datasets/haosulab/ManiSkill_Demonstrations}{Franka demonstrations}~\cite{maniskill3,maniskilldemos}. Both OpenPI policies~\cite{openpi} and RDT train on all retained demonstrations. RDT uses frozen SigLIP features, precomputed T5 features and a learning rate of $10^{-4}$ with 1,000 warmup steps. The policies receive RGB views and proprioception. Pick Cube adds a goal position. We execute end-effector pose deltas and gripper commands at 20\,Hz using the \texttt{pd\_ee\_delta\_pose} controller in CPU PhysX.

\newpage
\paragraph{RoboTwin}
We train $\pi_0$-FAST on 2,500 clean demonstrations across 50 tasks~\cite{robotwin2} with three views, language and a 14-dimensional state. We adapt RDT-1B on 45 episodes per evaluation task, freezing T5 and SigLIP and using cosine decay from $5\times10^{-6}$.

On the dual-Franka setup, H-RDT uses 810 training and 90 validation demonstrations across 18 tasks. Starting at step 40k, we reset the optimizer and train for 50k updates with temporal stride three. Each arm receives seven absolute joint targets and one gripper command.

\paragraph{RoboLab}
Three DROID-pretrained policies~\cite{droid} run zero-shot~\cite{robolab} from shoulder and wrist views, joint positions and gripper state. Control uses eight absolute targets at 15\,Hz.

\paragraph{RoboDojo}
Six policies control a dual-arm ARX-X5~\cite{chen2026robodojo} using three $640\times480$ head and wrist views. Each 25\,Hz control spans ten physics steps. We use seed 42 for OpenWAM and zero for the other policies.

\clearpage

\begin{table*}[tp]
\subsection{ManiSkill --- single-arm object manipulation}
\label{app:tasks}
\noindent\begin{minipage}{\linewidth}
\centering\small
\setlength{\tabcolsep}{4pt}
\renewcommand{\arraystretch}{1.1}
\captionof{table}{\textbf{Training demonstrations and views.} Demos lists the original and retained counts. MP and RL denote motion planning and reinforcement learning. E and W denote external and wrist cameras. We average action counts over retained demonstrations at 20\,Hz. Pull Cube contributes training data only.}
\label{tab:maniskill-tasks}
\begingroup
\renewcommand{\tabularxcolumn}[1]{m{#1}}
\setlength{\tabcolsep}{3.2pt}

\begin{tabularx}{\linewidth}{@{}>{\raggedright\arraybackslash}m{104pt}>{\centering\arraybackslash}m{68pt}>{\centering\arraybackslash}m{56pt}>{\centering\arraybackslash}m{47pt}>{\raggedright\arraybackslash}X@{}}
\toprule
Task & Example & Demos & Mean steps & Task description \\
\midrule
\textbf{Lift Peg Upright}\par {{\scriptsize RL, E}} & \raisebox{-.5\height}{\includegraphics[height=37pt,keepaspectratio]{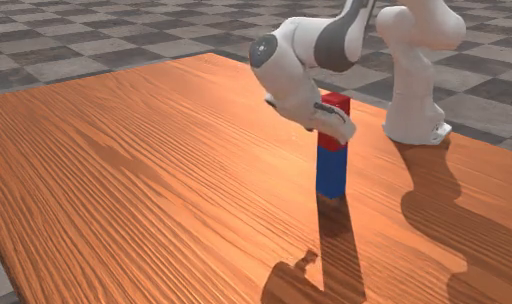}} & 1,015 / 927 & 42.1 & Lift the peg upright. \\
\noalign{\vskip 1.05pt}\hline\noalign{\vskip 1.05pt}
\textbf{Peg Insertion Side}\par {{\scriptsize MP, E+W}} & \raisebox{-.5\height}{\includegraphics[height=37pt,keepaspectratio]{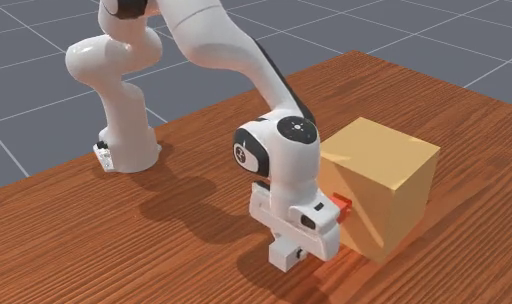}} & 1,000 / 947 & 152.6 & Insert the peg into the side receptacle. \\
\noalign{\vskip 1.05pt}\hline\noalign{\vskip 1.05pt}
\textbf{Pick Cube}\par {{\scriptsize MP, E}} & \raisebox{-.5\height}{\includegraphics[height=37pt,keepaspectratio]{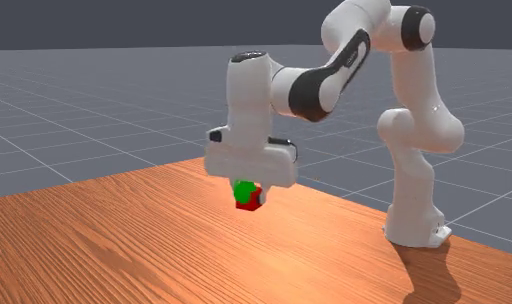}} & 1,000 / 1,000 & 78.5 & Pick up the cube and place it at the goal. \\
\noalign{\vskip 1.05pt}\hline\noalign{\vskip 1.05pt}
\textbf{Plug Charger}\par {{\scriptsize MP, E+W}} & \raisebox{-.5\height}{\includegraphics[height=37pt,keepaspectratio]{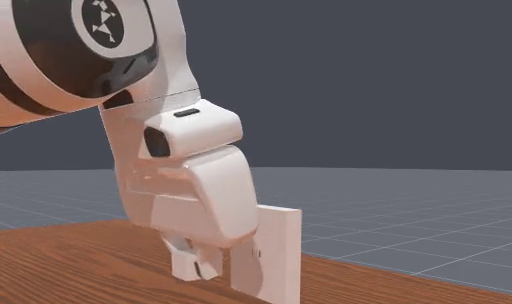}} & 1,000 / 592 & 311.7 & Plug the charger into the receptacle. \\
\noalign{\vskip 1.05pt}\hline\noalign{\vskip 1.05pt}
\textbf{Poke Cube}\par {{\scriptsize RL, E}} & \raisebox{-.5\height}{\includegraphics[height=37pt,keepaspectratio]{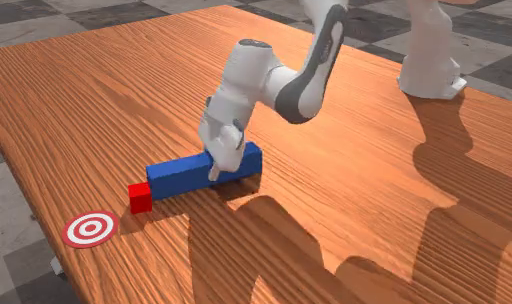}} & 579 / 537 & 36.8 & Poke the cube into the goal region. \\
\noalign{\vskip 1.05pt}\hline\noalign{\vskip 1.05pt}
\textbf{Pull Cube}\par {{\scriptsize RL, E}} & \raisebox{-.5\height}{\includegraphics[height=37pt,keepaspectratio]{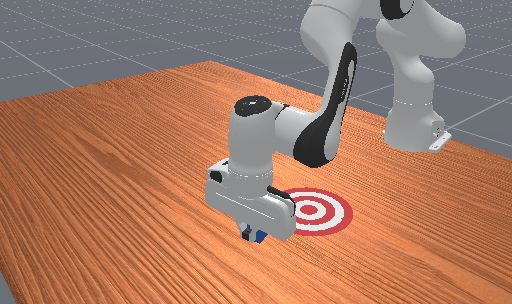}} & 1,024 / 1,015 & 10.3 & Pull the cube into the goal region. \\
\noalign{\vskip 1.05pt}\hline\noalign{\vskip 1.05pt}
\textbf{Pull Cube Tool}\par {{\scriptsize MP, E}} & \raisebox{-.5\height}{\includegraphics[height=37pt,keepaspectratio]{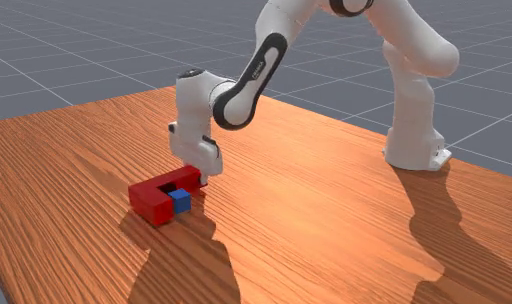}} & 1,000 / 1,000 & 253.7 & Use the tool to pull the cube to the goal. \\
\noalign{\vskip 1.05pt}\hline\noalign{\vskip 1.05pt}
\textbf{Push Cube}\par {{\scriptsize MP, E}} & \raisebox{-.5\height}{\includegraphics[height=37pt,keepaspectratio]{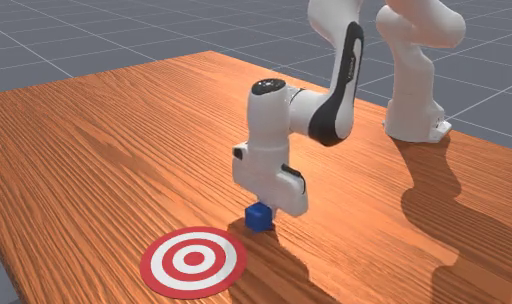}} & 1,000 / 995 & 69.3 & Push the cube into the goal region. \\
\noalign{\vskip 1.05pt}\hline\noalign{\vskip 1.05pt}
\textbf{Stack Cube}\par {{\scriptsize MP, E+W}} & \raisebox{-.5\height}{\includegraphics[height=37pt,keepaspectratio]{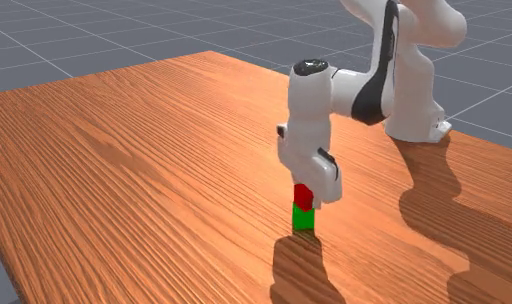}} & 1,000 / 999 & 108.4 & Stack one cube on top of the other cube. \\
\noalign{\vskip 1.05pt}\hline\noalign{\vskip 1.05pt}
\textbf{Stack Pyramid}\par {{\scriptsize MP, E+W}} & \raisebox{-.5\height}{\includegraphics[height=37pt,keepaspectratio]{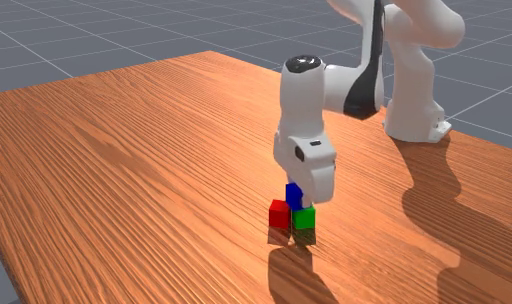}} & 1,000 / 992 & 192.2 & Build a pyramid by stacking the cubes. \\
\bottomrule
\end{tabularx}

\endgroup
\end{minipage}\par
\bigskip
\noindent\begin{minipage}{\linewidth}
\centering\small
\setlength{\tabcolsep}{4pt}
\renewcommand{\arraystretch}{1.1}
\captionof{table}{\textbf{ManiSkill task success rates.} Each policy runs 50 trials per task with a 500-step limit.}
\label{tab:maniskill-rfm-success}
\begin{tabularx}{\textwidth}{@{}Xrrrrr@{}}
\toprule
Task & $\pi_{0.5}$ & $\pi_0$-FAST & RDT & FastWAM & LingBot-VA \\
\midrule
Lift Peg Upright & 32\% & 36\% & 26\% & 10\% & 34\% \\
Peg Insertion Side & 0\% & 0\% & 0\% & 2\% & 2\% \\
Pick Cube & 64\% & 48\% & 40\% & 14\% & 4\% \\
Plug Charger & 4\% & 0\% & 0\% & 0\% & 0\% \\
Poke Cube & 48\% & 36\% & 14\% & 32\% & 22\% \\
Pull Cube Tool & 44\% & 14\% & 4\% & 46\% & 28\% \\
Push Cube & 100\% & 100\% & 84\% & 74\% & 60\% \\
Stack Cube & 74\% & 48\% & 2\% & 4\% & 4\% \\
Stack Pyramid & 28\% & 26\% & 0\% & 2\% & 0\% \\
\midrule
Overall & 43.8\% & 34.2\% & 18.9\% & 20.4\% & 17.1\% \\
\bottomrule
\end{tabularx}
\end{minipage}\par
\end{table*}
\clearpage

\begin{table*}[tp]
\subsection{RoboTwin --- object placement and transfer}
\label{app:robotwin}
\noindent\begin{minipage}{\linewidth}
\centering\small
\setlength{\tabcolsep}{4pt}
\renewcommand{\arraystretch}{1.1}
\captionof{table}{\textbf{RoboTwin tasks and demonstrations.} The two counts give clean and randomized demonstrations in the \href{https://huggingface.co/motus-robotics/pi0.5_robotwin2}{reference training recipe}. Mean steps follow the \href{https://robotwin-platform.github.io/doc/tasks/}{Aloha-AgileX task documentation} with a saving interval of 15 steps. Task descriptions condense the instructions.}
\label{tab:robotwin-a}
\begingroup
\renewcommand{\tabularxcolumn}[1]{m{#1}}
\setlength{\tabcolsep}{3.2pt}

\begin{tabularx}{\linewidth}{@{}>{\raggedright\arraybackslash}m{104pt}>{\centering\arraybackslash}m{68pt}>{\centering\arraybackslash}m{56pt}>{\centering\arraybackslash}m{47pt}>{\raggedright\arraybackslash}X@{}}
\toprule
Task & Example & Demos & Mean steps & Task description \\
\midrule
\textbf{Adjust Bottle} & \raisebox{-.5\height}{\includegraphics[height=38pt,keepaspectratio]{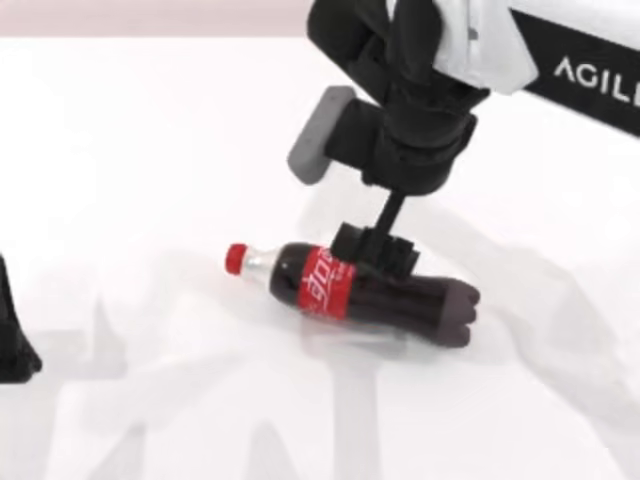}} & 50 + 500 & 147 & Pick up the bottle with its top facing upward. \\
\noalign{\vskip 1.05pt}\hline\noalign{\vskip 1.05pt}
\textbf{Lift Pot} & \raisebox{-.5\height}{\includegraphics[height=38pt,keepaspectratio]{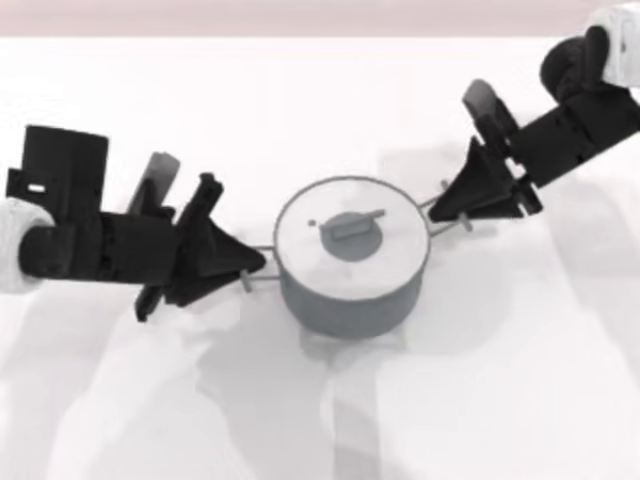}} & 50 + 500 & 112 & Lift the pot using both arms. \\
\noalign{\vskip 1.05pt}\hline\noalign{\vskip 1.05pt}
\textbf{Place A to B Left} & \raisebox{-.5\height}{\includegraphics[height=38pt,keepaspectratio]{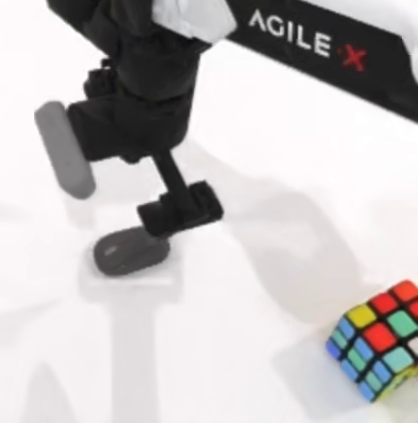}} & 50 + 500 & 155 & Place object A to the left of object B. \\
\noalign{\vskip 1.05pt}\hline\noalign{\vskip 1.05pt}
\textbf{Place Mouse on Pad} & \raisebox{-.5\height}{\includegraphics[height=38pt,keepaspectratio]{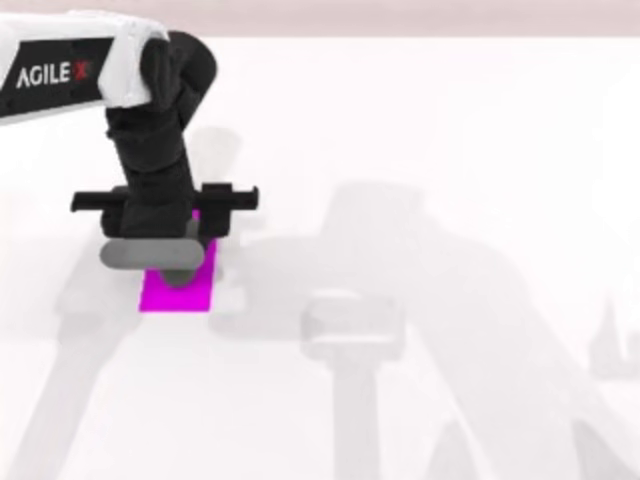}} & 50 + 500 & 149 & Place the mouse on the colored pad. \\
\noalign{\vskip 1.05pt}\hline\noalign{\vskip 1.05pt}
\textbf{Place Shoe} & \raisebox{-.5\height}{\includegraphics[height=38pt,keepaspectratio]{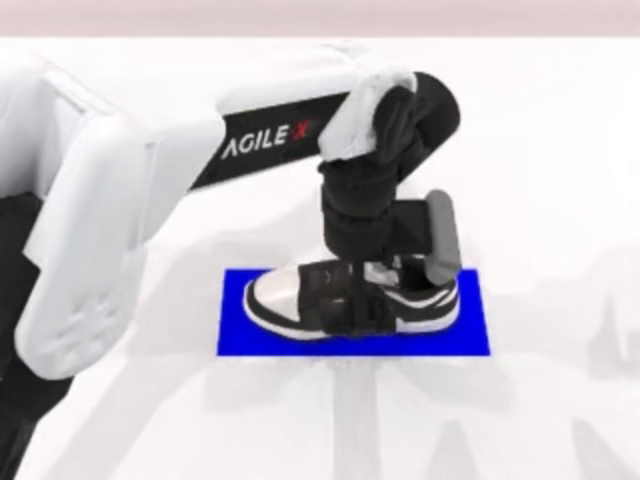}} & 50 + 500 & 178 & Place the shoe on the pad. \\
\noalign{\vskip 1.05pt}\hline\noalign{\vskip 1.05pt}
\textbf{Move Pill Bottle to Pad} & \raisebox{-.5\height}{\includegraphics[height=38pt,keepaspectratio]{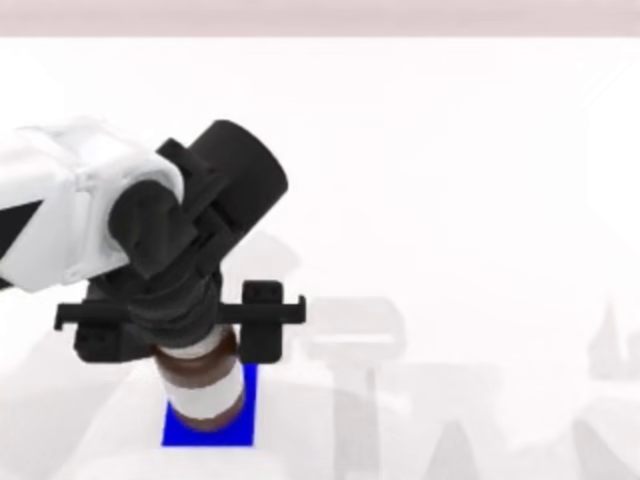}} & 50 + 500 & 147 & Pick up the pill bottle and place it on the pad. \\
\noalign{\vskip 1.05pt}\hline\noalign{\vskip 1.05pt}
\textbf{Place Bread in Basket} & \raisebox{-.5\height}{\includegraphics[height=38pt,keepaspectratio]{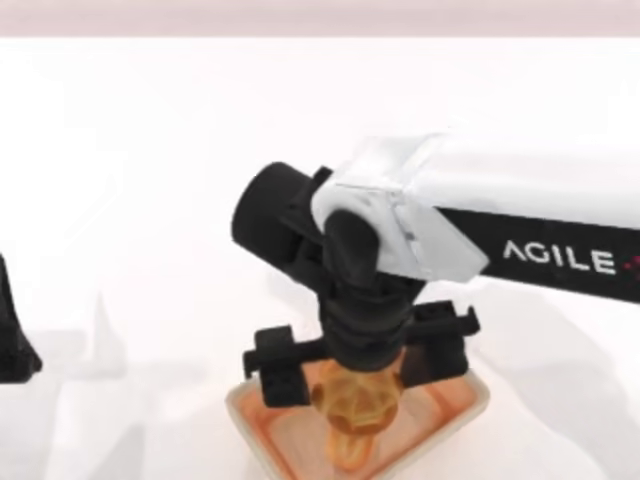}} & 50 + 500 & 231 & Place the bread into the basket using the appropriate arm(s). \\
\noalign{\vskip 1.05pt}\hline\noalign{\vskip 1.05pt}
\textbf{Place Bread in Skillet} & \raisebox{-.5\height}{\includegraphics[height=38pt,keepaspectratio]{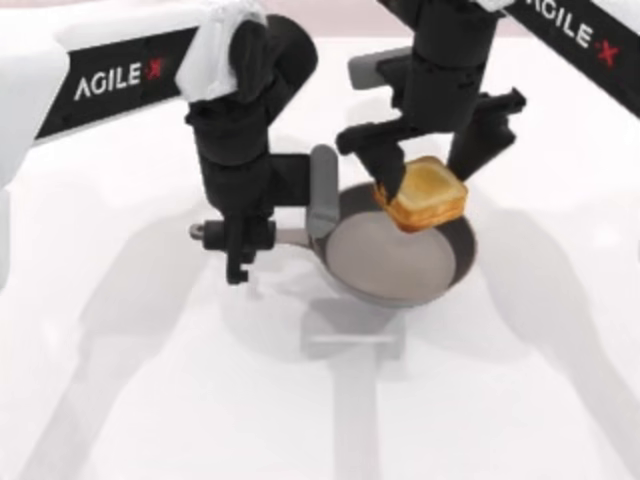}} & 50 + 500 & 162 & Pick up the bread and place it into the skillet. \\
\noalign{\vskip 1.05pt}\hline\noalign{\vskip 1.05pt}
\textbf{Handover Block} & \raisebox{-.5\height}{\includegraphics[height=38pt,keepaspectratio]{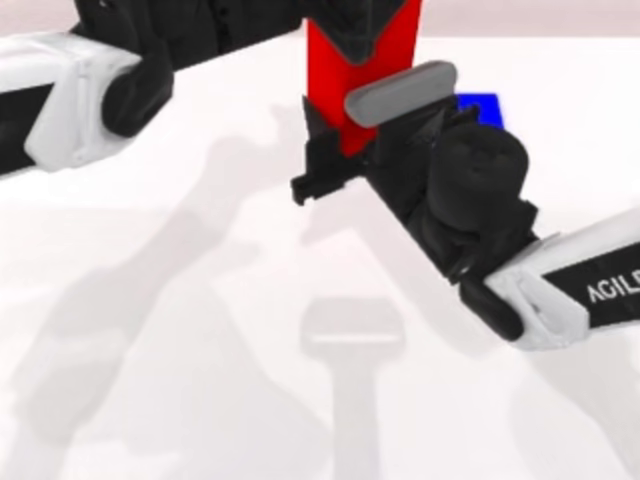}} & 50 + 500 & 283 & Pass the red block from the left arm to the right arm, then place it on the blue pad. \\
\noalign{\vskip 1.05pt}\hline\noalign{\vskip 1.05pt}
\textbf{Hang Mug} & \raisebox{-.5\height}{\includegraphics[height=38pt,keepaspectratio]{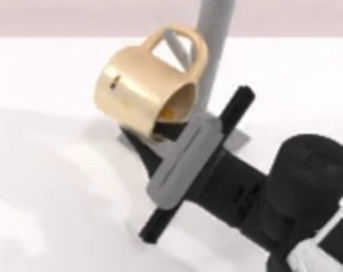}} & 50 + 500 & 340 & Reorient the mug with the left arm, then hang it on the rack with the right arm. \\
\bottomrule
\end{tabularx}

\endgroup
\end{minipage}\par
\bigskip
\noindent\begin{minipage}{\linewidth}
\centering\small
\setlength{\tabcolsep}{4pt}
\renewcommand{\arraystretch}{1.1}
\captionof{table}{\textbf{RoboTwin task success rates over 50 clean trials per task.} H-RDT is not evaluated on Handover Block.}
\label{tab:robotwin-rfm-success}
\begin{tabularx}{\textwidth}{@{}Xrrrrrrr@{}}
\toprule
Task & $\pi_{0.5}$ & $\pi_0$-FAST & X-VLA & RDT & FastWAM & LingBot-VA & H-RDT \\
\midrule
Adjust Bottle & 78\% & 14\% & 92\% & 92\% & 100\% & 100\% & 48\% \\
Lift Pot & 26\% & 4\% & 52\% & 30\% & 80\% & 70\% & 44\% \\
Place A to B Left & 68\% & 12\% & 16\% & 4\% & 90\% & 94\% & 8\% \\
Place Mouse on Pad & 36\% & 0\% & 16\% & 0\% & 94\% & 94\% & 6\% \\
Place Shoe & 80\% & 6\% & 56\% & 24\% & 90\% & 94\% & 16\% \\
Move Pill Bottle to Pad & 88\% & 0\% & 34\% & 8\% & 96\% & 96\% & 12\% \\
Place Bread in Basket & 84\% & 34\% & 78\% & 6\% & 90\% & 96\% & 4\% \\
Place Bread in Skillet & 84\% & 18\% & 60\% & 4\% & 88\% & 84\% & 4\% \\
Handover Block & 8\% & 2\% & 40\% & 16\% & 90\% & 100\% & -- \\
Hang Mug & 30\% & 0\% & 12\% & 10\% & 56\% & 16\% & 2\% \\
\bottomrule
\end{tabularx}
\end{minipage}\par
\end{table*}
\clearpage

\begin{table*}[tp]
\subsection{RoboTwin --- stacking, articulated objects and tool use}
\noindent\begin{minipage}{\linewidth}
\centering\small
\setlength{\tabcolsep}{4pt}
\renewcommand{\arraystretch}{1.1}
\captionof{table}{\textbf{Remaining RoboTwin tasks.} Counts follow Table~\ref{tab:robotwin-a}. Stacking a third block extends the mean demonstration from 316 to 481 steps. The task requires the earlier placement to remain stable through the final approach.}
\label{tab:robotwin-b}
\begingroup
\renewcommand{\tabularxcolumn}[1]{m{#1}}
\setlength{\tabcolsep}{3.2pt}

\begin{tabularx}{\linewidth}{@{}>{\raggedright\arraybackslash}m{104pt}>{\centering\arraybackslash}m{68pt}>{\centering\arraybackslash}m{56pt}>{\centering\arraybackslash}m{47pt}>{\raggedright\arraybackslash}X@{}}
\toprule
Task & Example & Demos & Mean steps & Task description \\
\midrule
\textbf{Stack Two Blocks} & \raisebox{-.5\height}{\includegraphics[height=42pt,keepaspectratio]{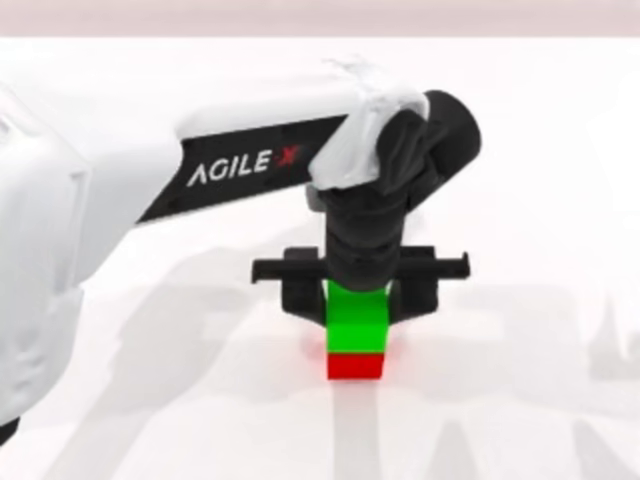}} & 50 + 500 & 316 & Stack the green block on the red block at the center of the table. \\
\noalign{\vskip 1.05pt}\hline\noalign{\vskip 1.05pt}
\textbf{Stack Three Blocks} & \raisebox{-.5\height}{\includegraphics[height=42pt,keepaspectratio]{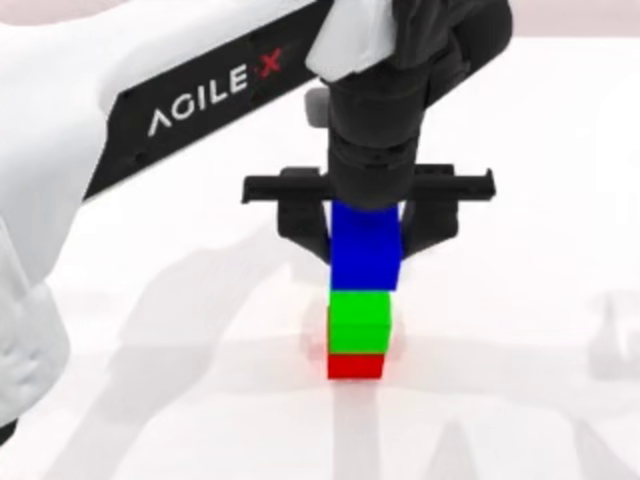}} & 50 + 500 & 481 & Stack blue on green on red at the center of the table. \\
\noalign{\vskip 1.05pt}\hline\noalign{\vskip 1.05pt}
\textbf{Click Alarm Clock} & \raisebox{-.5\height}{\includegraphics[height=42pt,keepaspectratio]{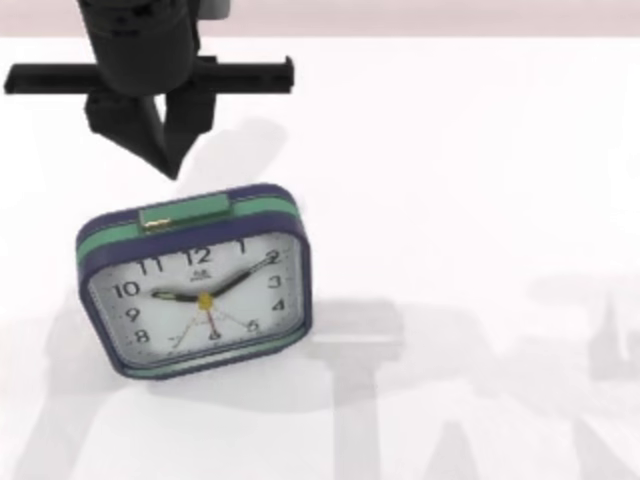}} & 50 + 500 & 85 & Press the button on top of the alarm clock. \\
\noalign{\vskip 1.05pt}\hline\noalign{\vskip 1.05pt}
\textbf{Turn Switch} & \raisebox{-.5\height}{\includegraphics[height=42pt,keepaspectratio]{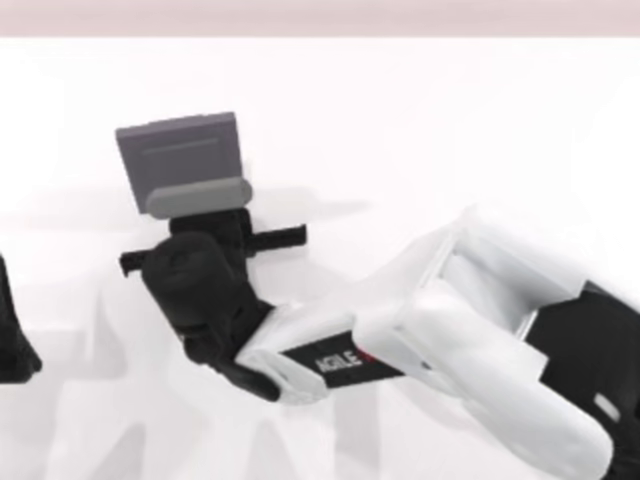}} & 50 + 500 & 95 & Press the switch. \\
\noalign{\vskip 1.05pt}\hline\noalign{\vskip 1.05pt}
\textbf{Open Laptop} & \raisebox{-.5\height}{\includegraphics[height=42pt,keepaspectratio]{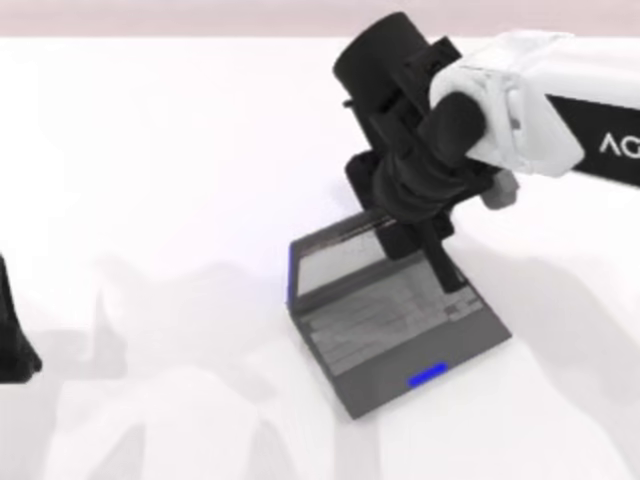}} & 50 + 500 & 258 & Open the laptop using one arm. \\
\noalign{\vskip 1.05pt}\hline\noalign{\vskip 1.05pt}
\textbf{Open Microwave} & \raisebox{-.5\height}{\includegraphics[height=42pt,keepaspectratio]{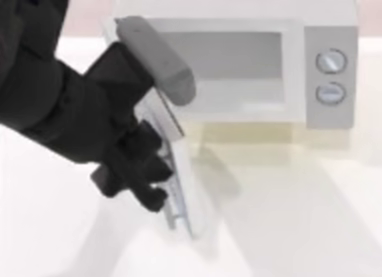}} & 50 + 500 & 537 & Open the microwave using one arm. \\
\noalign{\vskip 1.05pt}\hline\noalign{\vskip 1.05pt}
\textbf{Beat Block with Hammer} & \raisebox{-.5\height}{\includegraphics[height=42pt,keepaspectratio]{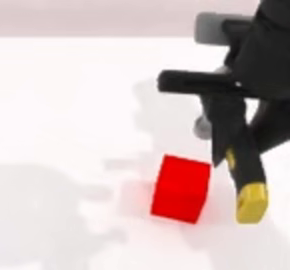}} & 50 + 500 & 113 & Pick up the hammer and strike the block. \\
\noalign{\vskip 1.05pt}\hline\noalign{\vskip 1.05pt}
\textbf{Shake Bottle} & \raisebox{-.5\height}{\includegraphics[height=42pt,keepaspectratio]{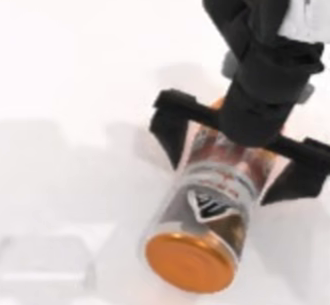}} & 50 + 500 & 246 & Pick up and shake the bottle with the appropriate arm. \\
\noalign{\vskip 1.05pt}\hline\noalign{\vskip 1.05pt}
\textbf{Empty Small Bin into Big Bin} & \raisebox{-.5\height}{\includegraphics[height=42pt,keepaspectratio]{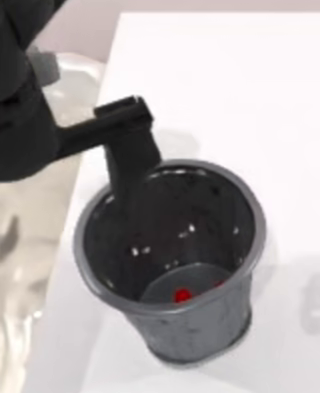}} & 50 + 500 & 265 & Pour the balls from the small bin into the big bin. \\
\bottomrule
\end{tabularx}

\endgroup
\end{minipage}\par
\bigskip
\noindent\begin{minipage}{\linewidth}
\centering\small
\setlength{\tabcolsep}{4pt}
\renewcommand{\arraystretch}{1.1}
\captionof{table}{\textbf{RoboTwin task success rates over 50 clean trials per task.} Overall rates include Table~\ref{tab:robotwin-rfm-success} and cover 19 tasks for six policies and 18 for H-RDT.}
\label{tab:robotwin-rfm-success-b}
\begin{tabularx}{\textwidth}{@{}Xrrrrrrr@{}}
\toprule
Task & $\pi_{0.5}$ & $\pi_0$-FAST & X-VLA & RDT & FastWAM & LingBot-VA & H-RDT \\
\midrule
Stack Two Blocks & 58\% & 0\% & 12\% & 4\% & 100\% & 100\% & 10\% \\
Stack Three Blocks & 78\% & 0\% & 0\% & 0\% & 94\% & 98\% & 0\% \\
Click Alarm Clock & 22\% & 30\% & 54\% & 42\% & 98\% & 70\% & 72\% \\
Turn Switch & 56\% & 24\% & 58\% & 34\% & 70\% & 32\% & 44\% \\
Open Laptop & 72\% & 32\% & 60\% & 64\% & 100\% & 100\% & 66\% \\
Open Microwave & 12\% & 6\% & 44\% & 42\% & 42\% & 56\% & 26\% \\
Beat Block with Hammer & 98\% & 38\% & 48\% & 68\% & 96\% & 94\% & 32\% \\
Shake Bottle & 74\% & 52\% & 94\% & 70\% & 100\% & 100\% & 90\% \\
Empty Small Bin into Big Bin & 94\% & 48\% & 76\% & 52\% & 96\% & 94\% & 38\% \\
\midrule
Overall & 60.3\% & 16.8\% & 47.5\% & 30\% & 87.9\% & 83.6\% & 29\% \\
\bottomrule
\end{tabularx}
\end{minipage}\par
\end{table*}
\clearpage

\begin{table*}[tp]
\subsection{RoboLab}
\label{app:robolab-rfms}
\noindent\begin{minipage}{\linewidth}
\centering\footnotesize
\setlength{\tabcolsep}{4pt}
\renewcommand{\arraystretch}{1.1}
\captionof{table}{\textbf{Single-arm Franka tasks at 15\,Hz.} Horizon is the native step limit. Mean steps average successful clean trials.}
\label{tab:robolab-tasks}
\begingroup
\renewcommand{\tabularxcolumn}[1]{m{#1}}
\setlength{\tabcolsep}{3.2pt}

\begin{tabularx}{\linewidth}{@{}>{\raggedright\arraybackslash}m{123pt}>{\centering\arraybackslash}m{68pt}>{\centering\arraybackslash}m{56pt}>{\centering\arraybackslash}m{47pt}>{\raggedright\arraybackslash}X@{}}
\toprule
Task & Example & Horizon & Mean steps & Task description \\
\midrule
\textbf{Banana then Rubik's Cube} & \raisebox{-.5\height}{\includegraphics[height=25pt,keepaspectratio]{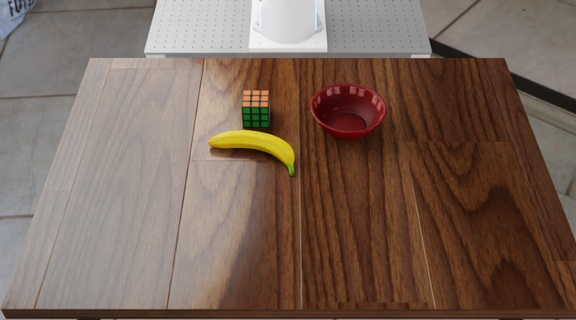}} & 900 & 505.2 & Put the banana then the cube in the bowl. \\
\noalign{\vskip 1.05pt}\hline\noalign{\vskip 1.05pt}
\textbf{Clamp in Right Bin} & \raisebox{-.5\height}{\includegraphics[height=25pt,keepaspectratio]{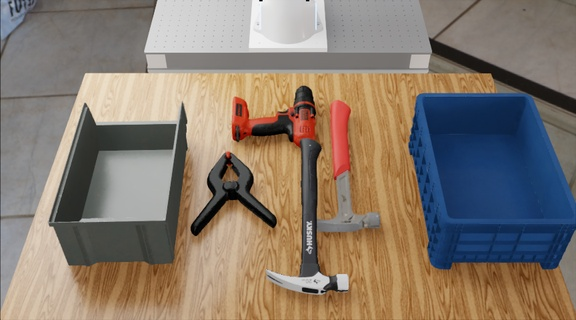}} & 900 & 355.0 & Put the spring clamp in the right bin. \\
\noalign{\vskip 1.05pt}\hline\noalign{\vskip 1.05pt}
\textbf{Food Packing (1 Can)} & \raisebox{-.5\height}{\includegraphics[height=25pt,keepaspectratio]{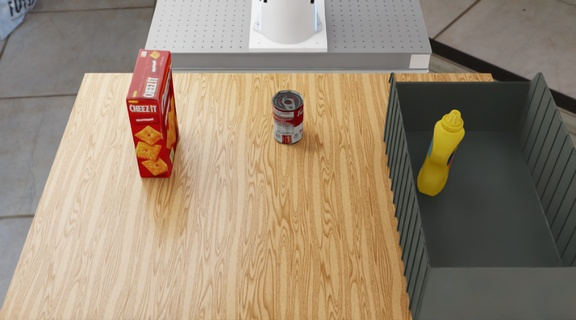}} & 900 & 320.6 & Pack canned foods into the bin. \\
\noalign{\vskip 1.05pt}\hline\noalign{\vskip 1.05pt}
\textbf{Mustard in Right Bin} & \raisebox{-.5\height}{\includegraphics[height=25pt,keepaspectratio]{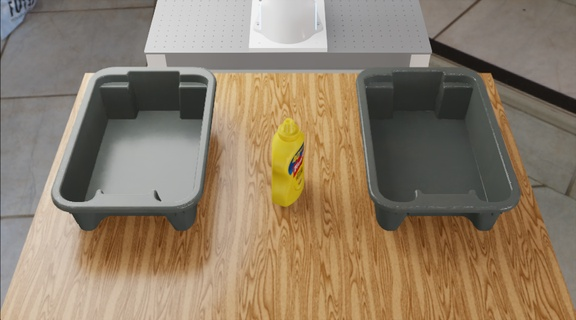}} & 450 & 202.2 & Put the mustard in the right bin. \\
\noalign{\vskip 1.05pt}\hline\noalign{\vskip 1.05pt}
\textbf{Red Dishes in Bin} & \raisebox{-.5\height}{\includegraphics[height=25pt,keepaspectratio]{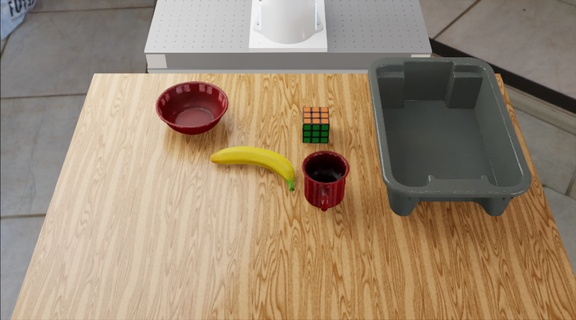}} & 900 & 582.7 & Put the red dishware in the grey bin. \\
\bottomrule
\end{tabularx}

\endgroup
\end{minipage}\par
\smallskip
\noindent\begin{minipage}{\linewidth}
\centering\footnotesize
\setlength{\tabcolsep}{4pt}
\renewcommand{\arraystretch}{1.02}
\captionof{table}{\textbf{Zero-shot task success rates on RoboLab.} Each policy runs 50 trials per task using its DROID observation and action interfaces.}
\label{tab:robolab-rfm-success}
\begin{tabularx}{\textwidth}{@{}Xrrr@{}}
\toprule
Task & $\pi_{0.5}$-DROID & $\pi_0$-FAST-DROID & Cosmos3-Edge \\
\midrule
Banana then Rubik's Cube & 56\% & 6\% & 2\% \\
Clamp in Right Bin & 4\% & 0\% & 0\% \\
Food Packing (1 Can) & 26\% & 2\% & 0\% \\
Mustard in Right Bin & 50\% & 62\% & 88\% \\
Red Dishes in Bin & 40\% & 12\% & 44\% \\
\midrule
Overall & 35.2\% & 16.4\% & 26.8\% \\
\bottomrule
\end{tabularx}
\end{minipage}\par
\smallskip
\subsection{RoboDojo}
\label{app:dojo}
\noindent\begin{minipage}{\linewidth}
\centering\footnotesize
\setlength{\tabcolsep}{4pt}
\renewcommand{\arraystretch}{1.1}
\captionof{table}{\textbf{Dual-arm ARX-X5 tasks at 25\,Hz.} Mean steps average successful trials. A dash indicates that no trial succeeded.}
\label{tab:robodojo-tasks}
\begingroup
\renewcommand{\tabularxcolumn}[1]{m{#1}}
\setlength{\tabcolsep}{3.2pt}

\begin{tabularx}{\linewidth}{@{}>{\raggedright\arraybackslash}m{123pt}>{\centering\arraybackslash}m{68pt}>{\centering\arraybackslash}m{56pt}>{\centering\arraybackslash}m{47pt}>{\raggedright\arraybackslash}X@{}}
\toprule
Task & Example & Horizon & Mean steps & Task description \\
\midrule
\textbf{Pour Liquid into Cup} & \raisebox{-.5\height}{\includegraphics[height=25pt,keepaspectratio]{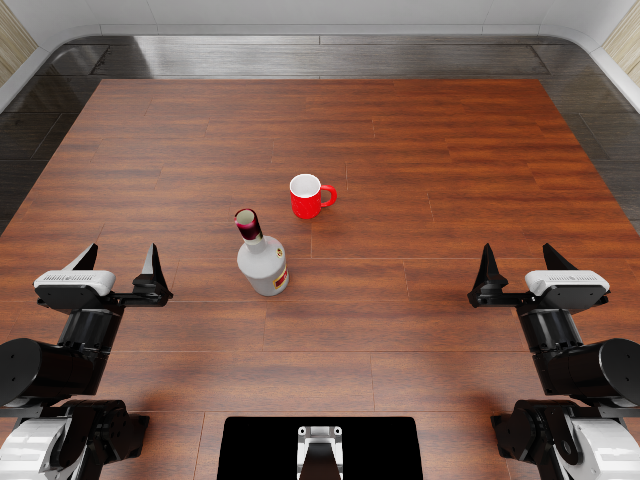}} & 400 & 206.5 & Pour the liquid from the bottle into the cup. \\
\noalign{\vskip 1.05pt}\hline\noalign{\vskip 1.05pt}
\textbf{Match and Pick from Conveyor} & \raisebox{-.5\height}{\includegraphics[height=25pt,keepaspectratio]{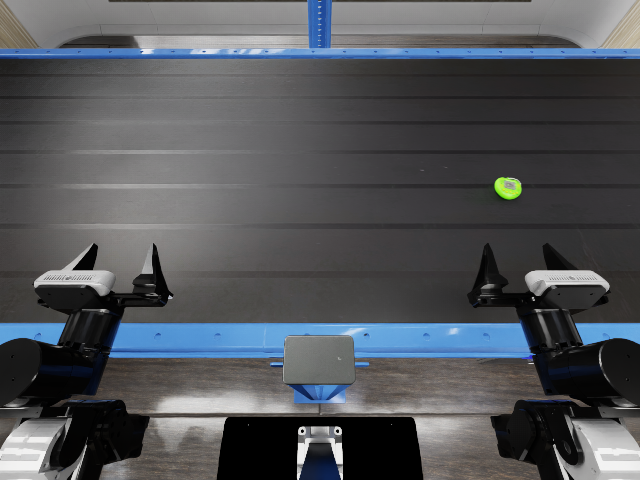}} & 700 & 403.6 & Remember the first object on the conveyor, then pick the matching object when it appears again. \\
\noalign{\vskip 1.05pt}\hline\noalign{\vskip 1.05pt}
\textbf{Pick from Conveyor by Image} & \raisebox{-.5\height}{\includegraphics[height=25pt,keepaspectratio]{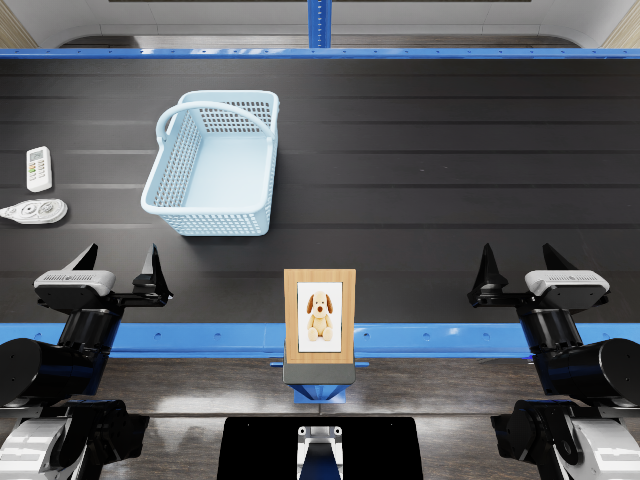}} & 700 & \textemdash & Lift the basket more than 8\,cm, identify the target object on the conveyor according to the image on the board, pick it up, and place it into the basket. \\
\noalign{\vskip 1.05pt}\hline\noalign{\vskip 1.05pt}
\textbf{Make Toast} & \raisebox{-.5\height}{\includegraphics[height=25pt,keepaspectratio]{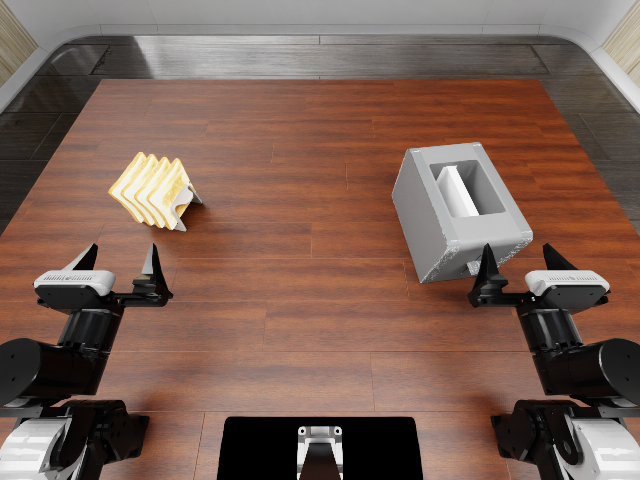}} & 1,400 & 780.7 & Pick up two slices of bread, place them into the toaster, and press the lever down. \\
\noalign{\vskip 1.05pt}\hline\noalign{\vskip 1.05pt}
\textbf{Stack Bowls} & \raisebox{-.5\height}{\includegraphics[height=25pt,keepaspectratio]{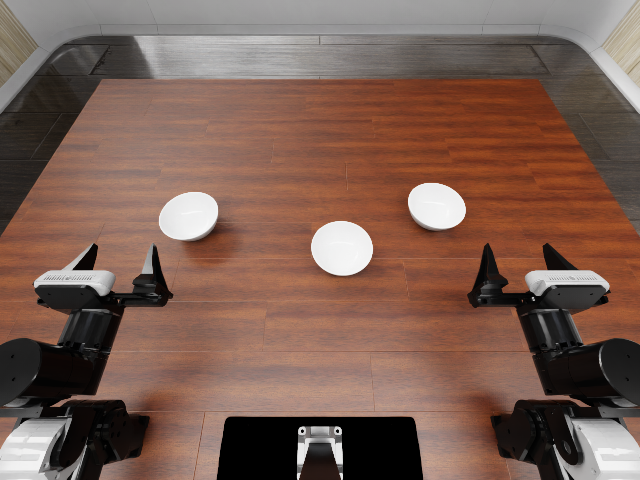}} & 800 & 406.8 & Stack the three bowls together. \\
\bottomrule
\end{tabularx}

\endgroup
\end{minipage}\par
\smallskip
\noindent\begin{minipage}{\linewidth}
\centering\footnotesize
\setlength{\tabcolsep}{4pt}
\renewcommand{\arraystretch}{1.02}
\captionof{table}{\textbf{RoboDojo task success rates.} We collect 20 failures per task and policy, so trial counts vary. Overall rates pool successes and trials across tasks. Of the 600 failures in 855 trials, 368 enter REGAIN after curation.}
\label{tab:dojo-source}
\begin{tabularx}{\textwidth}{@{}Xrrrrrrr@{}}
\toprule
Task & $\pi_{0.5}$ & X-VLA & LingBot-VA & H-RDT & FastWAM & OpenWAM & Overall \\
\midrule
Pour Liquid into Cup & 35.5\% & 33.3\% & 0\% & 0\% & 0\% & 45.9\% & 24.1\% \\
Match and Pick from Conveyor & 13\% & 4.8\% & 0\% & 4.8\% & 13\% & 44.4\% & 16.7\% \\
Pick from Conveyor by Image & 0\% & 0\% & 0\% & 0\% & 0\% & 0\% & 0\% \\
Make Toast & 13\% & 0\% & 0\% & 0\% & 0\% & 0\% & 2.4\% \\
Stack Bowls & 64.3\% & 51.2\% & 0\% & 0\% & 0\% & 86.9\% & 61.3\% \\
\midrule
Overall & 34.6\% & 24.2\% & 0\% & 1\% & 2.9\% & 62.4\% & 29.8\% \\
\bottomrule
\end{tabularx}
\end{minipage}\par
\end{table*}
\clearpage